%% file: main.tex
\documentclass[10pt,twocolumn,letterpaper]{article}

\usepackage[pagenumbers]{cvpr} %

\input{preamble}

\definecolor{cvprblue}{rgb}{0.21,0.49,0.74}
\usepackage[pagebackref,breaklinks,colorlinks,allcolors=cvprblue]{hyperref}
\usepackage{scrextend} %
\makeatletter
\patchcmd{\@maketitle}{\vskip .375in}{\vskip .16in}{}{}
\patchcmd{\@maketitle}{\vspace*{24pt}}{\vspace*{14pt}}{}{}
\patchcmd{\@maketitle}{\vspace*{12pt}}{\vspace*{2pt}}{}{}
\patchcmd{\endabstract}{\vspace*{12pt}}{\vspace{12pt}}{}{}
\makeatother
\def\confName{CVPR}
\def\confYear{2027}

\title{\ourmethod: Long-Horizon Multi-Turn Image Editing via Sequential Resampling}

\author{ 
    Dahye Kim\textsuperscript{1,2$\ast$}\quad
    Ding Liu\textsuperscript{1}\quad
    Yilin Wang\textsuperscript{1}\quad
    Xiaohang Zhan\textsuperscript{1}\quad
    Eli Shechtman\textsuperscript{1}\\[3pt]
    Zhe Lin\textsuperscript{1}\quad
    Sohrab Amirghodsi\textsuperscript{1}\quad
    Deepti Ghadiyaram\textsuperscript{2}\quad
    Connelly Barnes\textsuperscript{1}\\[5pt]
    \textsuperscript{1}Adobe\qquad
    \textsuperscript{2}Boston University
}

\begin{document}
\maketitle

\input{fig_latex/teaser}
\begingroup
\renewcommand{\thefootnote}{\fnsymbol{footnote}}
\footnotetext[1]{Work done during internship at Adobe.}
\endgroup
\enlargethispage{10pt}

\input{sec/0_abstract}

\input{sec/1_intro_v2}

\input{sec/2_related}
\input{sec/3_dataset}

\input{sec/4_method_v2}
\input{sec/5_0_experiments}
\input{sec/6_conclusion}

{
    \small
    \bibliographystyle{ieeenat_fullname}
    \bibliography{main}
}
\clearpage
\input{sec/X_suppl}

\end{document}

%% file: preamble.tex
\newcommand{\posresult}[1]{{\textcolor{ForestGreen}{\textbf{#1}}}}

\newcommand{\ourmethod}{ReCAST}
\usepackage{multirow}
\usepackage{cuted}
\usepackage{caption}
\usepackage[table]{xcolor}
\usepackage{amssymb}
\usepackage{xcolor}
\usepackage{pifont}
\usepackage{colortbl}
\usepackage{soul}
\usepackage{xurl}
\definecolor{checkgreen}{RGB}{0,200,0}
\definecolor{crossred}{RGB}{230,0,0}
\usepackage{titletoc}
\newcommand{\greencheck}{\textcolor{checkgreen}{\ding{51}}}
\newcommand{\redcross}{\textcolor{crossred}{\ding{55}}}
\usepackage{makecell}
\usepackage[table,dvipsnames]{xcolor}
\usepackage{tabularx}
\usepackage{placeins}
\usepackage{lineno}

\usepackage{tikz}
\usetikzlibrary{arrows.meta,positioning,calc}

\usepackage{tcolorbox}
\tcbuselibrary{breakable,skins}

\newtcolorbox{promptbox}[2][]{
    enhanced,
    breakable,
    colback=gray!3,
    colframe=gray!45,
    colbacktitle=gray!12,
    coltitle=black,
    fonttitle=\bfseries\small,
    fontupper=\small,
    boxrule=0.5pt,
    arc=1mm,
    left=6pt,
    right=6pt,
    top=6pt,
    bottom=6pt,
    title={#2},
    before skip=8pt,
    after skip=8pt,
    #1
}

%% file: fig_latex/teaser.tex
\begin{strip}
    \centering\vspace{-0.5in}
    \includegraphics[width=\textwidth]{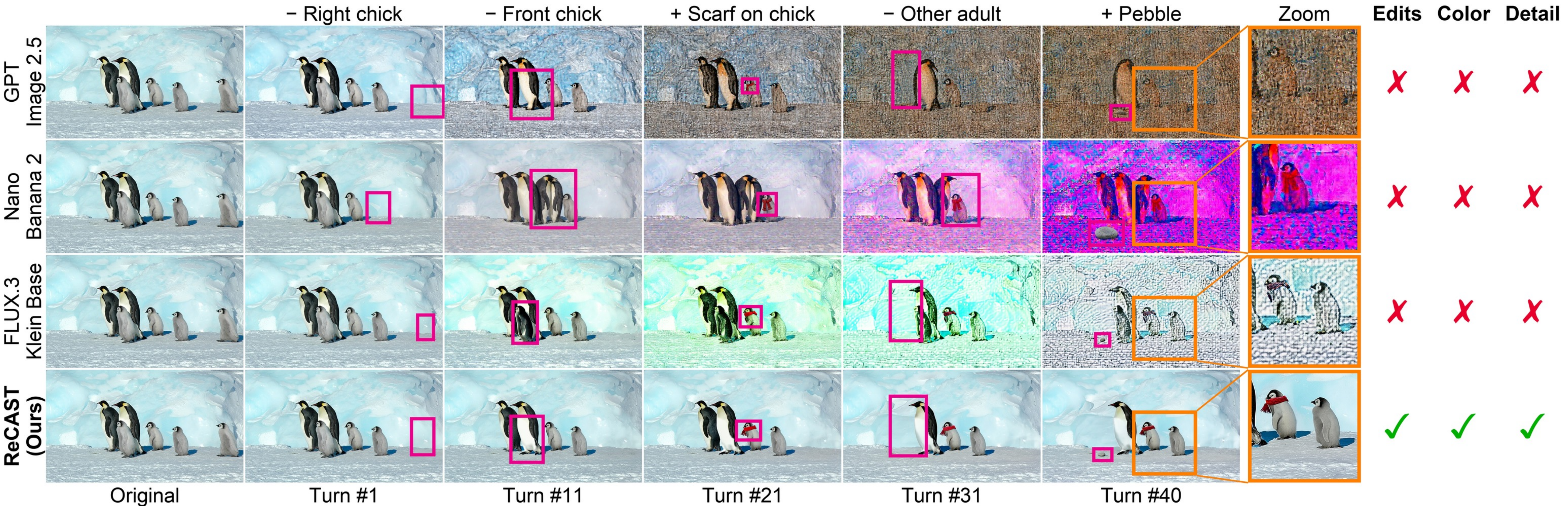}\vspace{-0.1in}
    \captionsetup{hypcap=false}
    \captionof{figure}{\footnotesize
    \textbf{Accurate editing and visual consistency over 40 turns.}
    Qualitative comparison of GPT Image 2.5~\cite{openai2026gptimage25}, Nano Banana 2~\cite{google2026nanobanana2}, FLUX.3 Klein Base~\cite{bfl2026flux3klein}, and \ourmethod\ (Ours) over the same 40-turn editing sequence.
    Editing instructions are applied at the indicated turns, while intermediate turns request no changes (``Keep the image unchanged'').
    While existing models accumulate severe color drift and structural distortions, \ourmethod{} preserves visual consistency and fine-grained details while accurately following successive editing instructions. \textcolor{magenta}{Pink boxes} indicate edited regions, \textcolor{orange}{orange boxes} highlight enlarged details, and checkmarks and crosses summarize edit accuracy, color stability, and detail preservation.
    }
    \label{fig:teaser}
\end{strip}

%% file: sec/0_abstract.tex
\begin{abstract}
Multi-turn image editing requires each new edit to follow its instruction while preserving earlier modifications and unrelated image content. However, unintended changes can accumulate as models repeatedly edit their own outputs, leading to progressive visual drift over long editing sequences.
We introduce \textbf{\ourmethod}, which combines high-fidelity multi-turn editing trajectories with sequential resampling to address this challenge.
We construct a dataset of up to 10-turn editing trajectories from \textup{real-world images}, combining pixel-preserving local edits with quality-verified global transformations across general-purpose and goal-oriented tasks to provide reliable reference supervision. 
We then propose a supervised training strategy that sequentially resamples reference latents, conditioned on the original image, previously resampled state, and the corresponding editing instruction, exposing the model to accumulated generation imperfections \textup{while keeping training states anchored to verified references.}
On EdiVal-Bench, \ourmethod{} achieves an Overall score of \posresult{76.8\%}, outperforming leading closed-source models, including Nano Banana 2 (75.6\%). Over 20 editing turns, \ourmethod{} improves instruction following from 46.8\% to \posresult{79.4\%} while reducing background LPIPS by 47.3\% compared with pretrained FLUX.3 Klein Base. 
\end{abstract}

%% file: sec/1_intro_v2.tex
\section{Introduction}
\label{sec:introduction}
Recent advances in instruction-based image editing have enabled generative models to perform diverse visual transformations, ranging from localized object modifications to complex semantic and stylistic changes~\cite{brooks2023instructpix2pix,yu2025anyedit,labs2025fluxkontext}.
In practice, image editing is often an iterative process in which users progressively refine the same image through a sequence of instructions.
Unlike single-turn editing, multi-turn editing requires each new edit to preserve previously established modifications while avoiding unintended changes to unrelated image content.
A fundamental challenge is \textbf{accumulated visual drift}, \ie, small unintended changes to object appearance, textures, or background regions can compound as each edited image becomes the input to subsequent turns. Consequently, this leads to progressively degrading visual fidelity and cross-turn consistency~\cite{liao2026freqedit,zhao2026mtopsd,dorfman2026acedit}. Surprisingly, notice in Fig.~\ref{fig:teaser} how such a drift can occur between turns 1 and 11, even though all nine intermediate turns explicitly request no changes!

Mitigating accumulated visual drift presents two key challenges. The first is the \textbf{lack of high-fidelity reference trajectories} that preserve visual consistency across extended editing sequences.
Existing synthetic datasets often construct multi-turn trajectories by repeatedly applying image editing models to their own outputs.
However, this sequential generation process can introduce cumulative visual drift, degrading the fidelity of reference trajectories over successive editing turns~\cite{tang2026banana100,zhao2026mtopsd,wang2026vaelfa}.
Despite the use of powerful proprietary editors and quality filtering, existing datasets such as Pico-Banana-400K~\cite{qian2025picobanana} can still exhibit unintended visual changes across editing turns, as illustrated in Fig.~\ref{fig:picobanana_preservation}.
Moreover, many existing datasets contain relatively short editing sequences~\cite{qian2025picobanana}, providing limited supervision for maintaining consistency over extended editing histories.
These limitations in the existing datasets highlight the need for multi-turn editing trajectories that faithfully preserve the intended sequence of modifications while supporting longer and more diverse editing tasks.

The second challenge is \textbf{exposure bias}~\cite{huang2025selfforcing,zhao2026mtopsd} arising from the discrepancy between training and inference.
Conventional supervised fine-tuning (SFT) conditions on clean previous-turn reference images, whereas inference relies on imperfect model-generated outputs.
This training--inference mismatch allows generation errors to propagate across successive edits.
Recent approaches incorporate self-generated editing states during training to mitigate this mismatch~\cite{zhao2026mtopsd,dorfman2026acedit,chen2026mtforcing}.
However, unrestricted self-generated trajectories can drift away from their intended references, making direct supervision with clean reference targets challenging.
Effective long-horizon training must therefore balance exposure to accumulated generation imperfections with reliable supervision for the intended editing trajectory.

To address these challenges, we introduce \textbf{\ourmethod}, a framework that combines high-fidelity multi-turn editing trajectories with sequential resampling for long-horizon consistency. The first critical part of our framework is a high-fidelity multi-turn image editing dataset that we construct to explicitly prioritize visual preservation throughout the editing trajectory. Our dataset combines mask-based editing for local modifications with mask-free editing for global transformations.
For local edits, mask-based editing ensures exact pixel preservation outside the edited region, maintaining visual consistency across successive turns. For global edits, we apply quality verification to retain generations that satisfy the editing instruction while maintaining scene content and structural consistency. Built from diverse real-world images, our dataset covers both general-purpose editing sequences and goal-oriented trajectories that progressively fulfill realistic user requests, such as preparing a photograph for a dating-app profile. These trajectories span up to 10 editing turns, providing reliable reference supervision for long-horizon image editing.
\input{fig_latex/concept}

Building on these verified trajectories and recent advances in autoregressive video generation~\cite{huang2025selfforcing,guo2025resamplingforcing,wang2026cleanforcing}, we introduce sequential resampling for multi-turn image editing. 
Unlike conventional SFT that relies on clean reference histories or self-rollout methods that generate entire histories from scratch, our approach constructs model-generated editing histories anchored to verified references (Fig.~\ref{fig:resampling_intuition}).
To train the model at turn $t$, we sequentially resample reference states from turns $1$ to $t\!-\!1$, while keeping the current-turn reference as the supervision target. At each preceding turn, we add noise to the corresponding reference latent and partially denoise it using the editing model, conditioned on the original image, the previously resampled state, and the corresponding instruction. 
\ourmethod{} offers two crucial advantages. (a) \textbf{Exposure to past errors:}
By conditioning each resampling step on the previously resampled state, model-generated deviations propagate across turns, exposing the model to history-dependent errors that are absent from standard SFT training. 
(b) \textbf{Anchoring each resampled state:} By resampling each state from its corresponding reference, we limit deviations from the intended trajectory.
We train the model using standard flow-matching supervision~\cite{lipman2023flowmatching}, replacing the clean previous-turn reference with its sequentially resampled counterpart while using the verified current-turn reference as the supervision target, without auxiliary teacher-student distillation objectives.

Our experiments demonstrate the effectiveness of \ourmethod{} across four image-editing backbones. On EdiVal-Bench~\cite{chen2025edival}, applying \ourmethod{} to FLUX.3 Klein Base improves its Overall score by \posresult{18.1 percentage points!} (52.5\% to 70.6\%), and achieves an Overall score of 76.8\% with its built-in prompt upsampler, \textbf{outperforming leading closed-source models, including Nano Banana 2 (75.6\%).} Furthermore, at turn 20, \ourmethod{} improves per-turn instruction following by \posresult{32.6 percentage points} (46.8\% to 79.4\%) while reducing background LPIPS by \posresult{47.3\%} (0.423 to 0.223) compared with pretrained FLUX.3 Klein Base. Notably, in a 100-turn evaluation where all instructions request no changes, \ourmethod{} reduces median LPIPS by \posresult{97.4\%} compared with the pretrained model, demonstrating robustness far beyond the training trajectory length.

Our contributions are summarized as follows:
\begin{itemize}
    \item We construct a \textbf{high-fidelity multi-turn editing dataset} with over 120K edits, combining pixel-preserving local edits with quality-verified global transformations across editing trajectories of up to 10 turns.
    \item We introduce \textbf{\ourmethod}, a simple supervised training strategy that mitigates exposure bias through sequential resampling, exposing models to accumulated generation errors while retaining ground-truth supervision.
    \item \ourmethod{} generalizes across four image-editing backbones and outperforms Nano Banana 2 on EdiVal-Bench. 
    \item \ourmethod{} demonstrates strong long-horizon editing beyond the training trajectory length, reducing background LPIPS by 47.3\% while improving per-turn instruction following by 32.6 percentage points after 20 editing turns.
\end{itemize}

%% file: fig_latex/concept.tex
\begin{figure}[t]
    \centering
    \includegraphics[width=0.95\columnwidth]{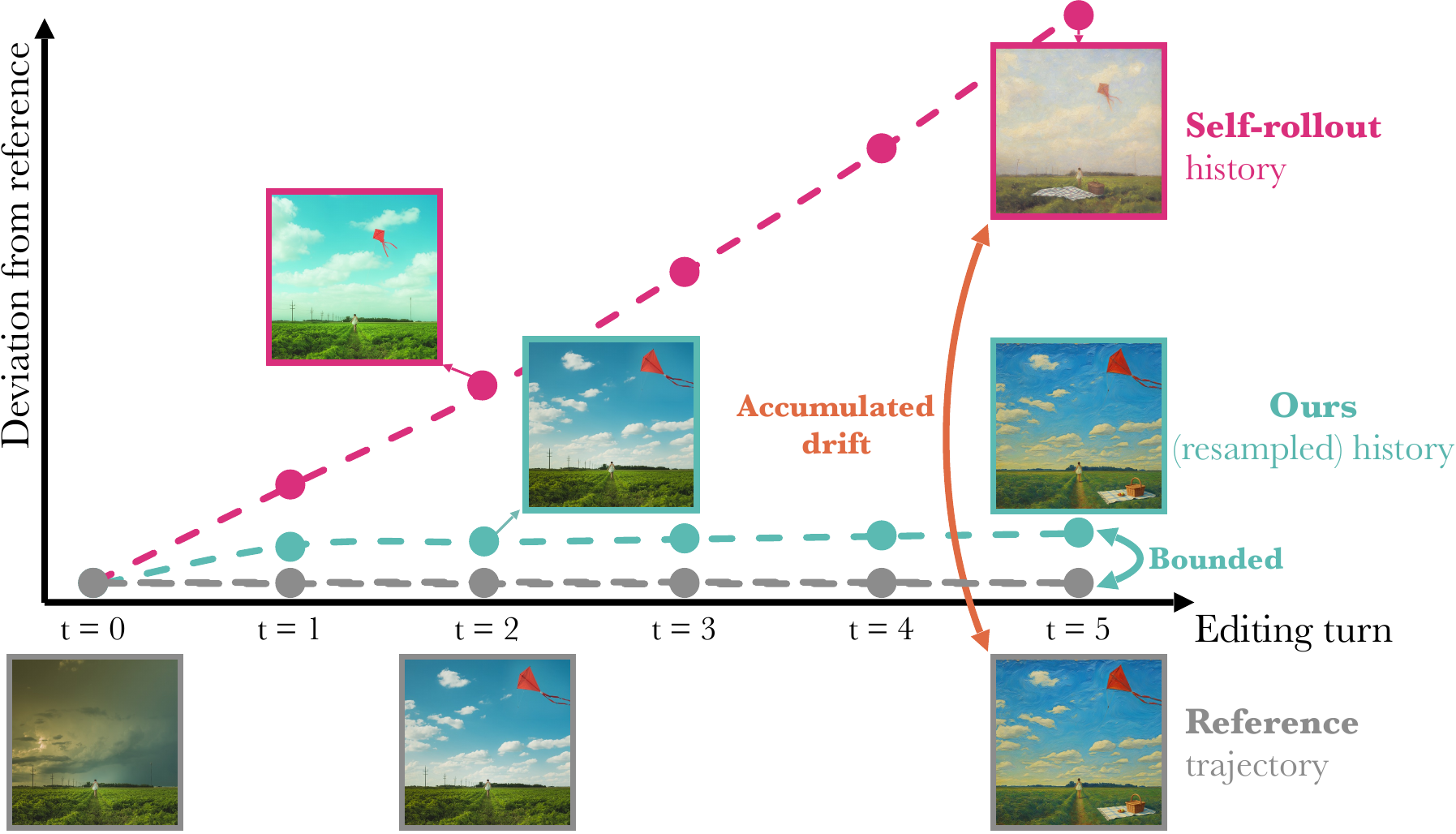}\vspace{-0.1in}
    \caption{\footnotesize
    \textbf{Comparison of training strategies for multi-turn image editing.}
    \textcolor{gray}{Standard SFT} trains each editing turn independently using clean reference histories, without accounting for accumulated generation errors.
    \textcolor{RubineRed}{Self-rollout training} incorporates model-generated histories but can drift substantially from the intended reference trajectory.
    In contrast, \ourmethod{} adopts a \textcolor{JungleGreen}{sequential resampling strategy} that captures accumulated generation errors while keeping resampled states close to their corresponding references. This enables reliable supervision for subsequent edits. 
    }\vspace{-0.1in}
    \label{fig:resampling_intuition}
\end{figure}

%% file: sec/2_related.tex
\section{Related Work}
\label{sec:related_work}

\noindent\textbf{Multi-Turn Image Editing}
requires models to follow successive instructions while preserving content established in previous turns. 
Inference-time methods use flow inversion and sampling guidance~\cite{zhou2025multiturnconsistent}, high-frequency feature preservation~\cite{liao2026freqedit},  low-frequency latent alignment~\cite{wang2026vaelfa}, and activation reuse across editing rounds~\cite{yu2026cacheedit}. Agent-based approaches manage editing history through constraint-aware planning and reflection~\cite{shen2026imagagent}, structured memory and layer-based editing~\cite{ye2026agentbanana}, iterative visual feedback~\cite{zeng2026mira,ma2026talk2image}, and cost-aware tool selection~\cite{gupta2026costa}. Learning-based methods improve multi-turn editing through video-derived supervision~\cite{qu2026vincie}, causal autoregressive training~\cite{xu2026anchoredit}, reinforcement learning with multi-turn objectives~\cite{huang2026mteditflow,ye2026editr2}, and on-policy preservation corrections in concurrent work~\cite{li2026tailsteer}.
In this work, we address accumulated visual drift by combining high-fidelity reference trajectories with supervised training on imperfect, model-generated editing histories. 

\noindent\textbf{Multi-Turn Image Editing Datasets.}
Early datasets such as MagicBrush~\cite{zhang2023magicbrush} and SEED-Data-Edit~\cite{ge2024seeddataedit} provide human-annotated multi-turn editing sequences. ImgEdit~\cite{ye2025imgedit} constructs context-aware editing sequences through automated, task-specific inpainting pipelines, but limits multi-turn interactions to three turns. Pico-Banana-400K~\cite{qian2025picobanana} scales multi-turn data generation through sequential editing with automated quality assessment. However, these datasets are limited to at most six editing turns (Tab.~\ref{tab:dataset_comparison}), providing limited supervision for long-horizon editing. More recently, the concurrent work MTEdit~\cite{chen2026mtedit} constructs longer trajectories through packed generation and geometric alignment, with up to 8 turns and an average of 5.38 turns. 
Our dataset prioritizes visual consistency through pixel-preserving local edits and quality-verified global transformations, providing reliable supervision across editing trajectories of up to 10 turns.
\input{fig_latex/pico_preservation}

\noindent\textbf{Training for Long-Horizon Consistency.}
Long-horizon generation has motivated training methods that account for errors in model-generated histories. In autoregressive video diffusion, Self Forcing~\cite{huang2025selfforcing} trains on self-generated rollouts using distribution matching, while Rolling Forcing~\cite{liu2025rollingforcing} employs joint denoising and window-based distillation to reduce error accumulation. Resampling Forcing~\cite{guo2025resamplingforcing} instead partially resamples reference histories using the online model, introducing model-generated imperfections while retaining clean targets for direct diffusion training. 
Motivated by advances in autoregressive video diffusion, concurrent multi-turn image editing methods have explored self-rollout training with distillation-based supervision.
MT-OPSD~\cite{zhao2026mtopsd} distills clean-conditioned teacher predictions onto identity self-rollouts, while ACEdit~\cite{dorfman2026acedit} uses an original-image-anchored teacher to supervise sequential editing rollouts.
MT Forcing~\cite{chen2026mtforcing} combines distribution matching distillation with reference-trajectory guidance for cross-turn consistency.
Unlike distillation-based multi-turn editing methods, our approach extends sequential resampling to instruction-conditioned editing trajectories, retaining direct flow-matching supervision on verified reference targets without auxiliary distillation objectives.

%% file: fig_latex/pico_preservation.tex
\begin{figure}[t]
    \centering
    \includegraphics[width=0.8\columnwidth]{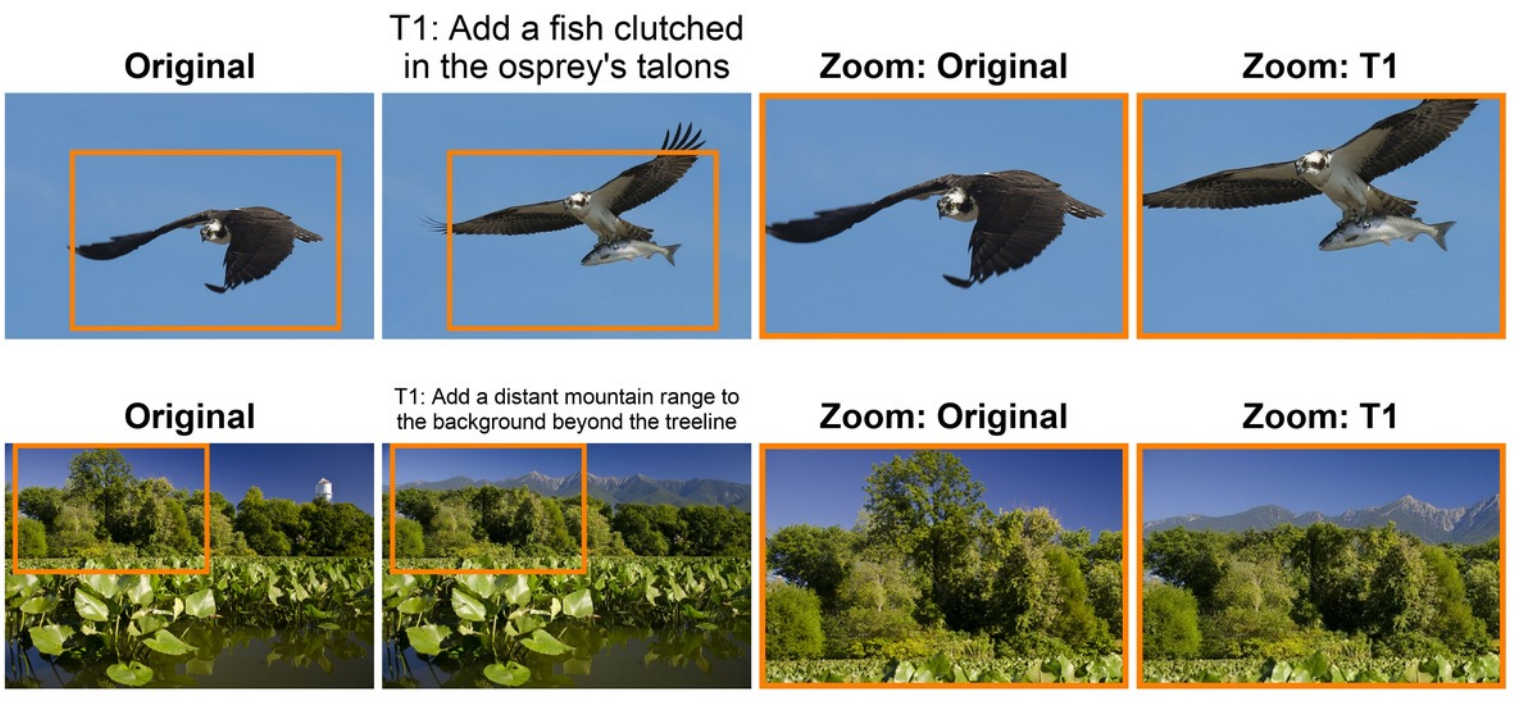}\vspace{-0.1in}
    \caption{\footnotesize
    \textbf{Unintended content changes in Pico-Banana-400K~\cite{qian2025picobanana}.}
    Adding a fish to an osprey's talons alters the bird's pose and wing structure (top), while adding distant mountains changes the appearance of an existing tree (bottom).
    In both cases, unrelated content is modified despite not being targeted by the editing instructions.
    \textcolor{orange}{Orange boxes} highlight the affected regions, with enlarged comparisons shown on the right.} 
    \label{fig:picobanana_preservation}
\end{figure}

%% file: sec/3_dataset.tex
\section{High-Fidelity Multi-Turn Editing Dataset}
\label{sec:dataset}

We construct high-fidelity trajectories for multi-turn image editing through goal-oriented trajectory planning, hybrid local and global editing, and multi-stage quality verification.
Throughout the pipeline, we employ Qwen3.8-Flash-Next~\cite{qwen3.8flashnext} as our vision-language model (VLM) for generating editing instructions, localizing edit masks, and 
performing initial quality verification.

\subsection{Image Curation and Trajectory Planning}
\label{sec:data_planning}

\noindent\textbf{Source Images.}
We curate diverse source images from publicly available collections, including Wikimedia Commons~\cite{wikimediaCommons}, Open Images~\cite{krasin2017openimages}, PD12M~\cite{meyer2024publicdomain12mhighly}, photography platforms~\cite{nappy,inaturalist,shopifyBurst}, and museum open-access collections~\cite{articOpenAccess,smithsonianOpenAccess,metOpenAccess}. We retain images with a shorter side of at least 1024 pixels, filter low-quality images, and select images identified as CC0, public domain, or CC BY licensed. \\
\noindent\textbf{Trajectory Planning.}
To reflect realistic multi-turn editing workflows, we adopt goal-oriented trajectory planning. For each source image, we use a VLM to plan a trajectory-level editing goal and an ordered sequence of operations. These goals cover practical use cases, such as preparing a profile photo for a dating app or creating product images for an online store, as well as general-purpose photo editing. At each turn, we formulate an editing instruction based on the current image and the trajectory plan. Following existing image editing taxonomies~\cite{yu2025anyedit,ye2025imgedit,qian2025picobanana}, we categorize the resulting edits into 20 types spanning object-level, attribute-level, and scene-level transformations (Fig.~\ref{fig:dataset_edit_types}).

\input{fig_latex/dataset_distribution}

\subsection{Hybrid Edit Generation}
\label{sec:hybrid_editing}

To achieve high visual fidelity while supporting diverse editing operations, we combine mask-based local editing with mask-free global editing using Adobe Firefly Image Model 5~\cite{adobe2026firefly5}, a publicly available image editing model that supports masks and offers superior identity preservation.
Approximately 63\% of editing turns use mask-based editing, while the remaining 37\% use mask-free editing. \\
\noindent\textbf{Local Editing.}
Unintended changes to preserved content can accumulate across editing turns~\cite{zhou2025multiturnconsistent,chen2026mtforcing}. To minimize such changes, we use a mask-based editing model for localized transformations, such as object addition, removal, replacement, and recoloring, preserving pixels outside the edit mask exactly.
We construct edit-specific masks by using a VLM to localize the target objects and SAM 3~\cite{carion2025sam3segmentconcepts} to segment them. For object relocation, the mask includes both the original object location and its destination. Before editing, the VLM verifies that the mask covers the intended edit while excluding content that should remain unchanged. \\
\noindent\textbf{Global Editing.}
For transformations that cannot be confined to localized regions, such as relighting, style transfer, viewpoint changes, and scene extension, we use a mask-free editing model. Since mask-free editing does not guarantee pixel-level preservation, we verify the consistency of content that should remain unchanged, as described in Sec.~\ref{sec:data_verification}.

\input{tab_latex/dataset_comparison}
\subsection{Quality Verification}
\label{sec:data_verification}

For each edit, we generate four candidates to balance the likelihood of high-quality results against computational cost. We then evaluate the candidates based on instruction following, visual quality, and content preservation, and select the best candidate among those that pass verification. \\
\noindent\textbf{Instruction Following and Visual Quality.}
We first use EditReward~\cite{wu2025editreward}, a human preference-aligned reward model that assesses instruction following, content preservation, and visual quality, to filter out low-quality candidates with scores below 1.0.
We then use a VLM to evaluate each candidate against a turn-specific checklist of requested changes and content to preserve. The VLM checks whether the requested edits are correctly applied, verifies the consistency of preserved content, and identifies visual artifacts.  \\
\noindent\textbf{Spatial Consistency.}
For edits that should preserve the scene layout, we use bidirectional RAFT optical flow~\cite{teed2020raft} to detect unintended displacement of preserved objects and background regions. For geometric transformations, such as scene extension, reframing, and camera movements, we use SIFT~\cite{lowe2004distinctive} feature matching with RANSAC~\cite{fischler1981random} to estimate geometric transformations and verify the preservation of existing content or the intended camera movement.  \\
\noindent\textbf{Edit Instruction Re-alignment.} 
While the initial verification filters out low-quality edits, subtle mismatches between editing instructions and actual image changes may remain undetected. To address this, we employ proprietary VLMs (Claude Opus 5.5 and Sonnet 5.5~\cite{anthropic2026opus55,anthropic2026sonnet55}) to examine the image pairs that pass the initial filtering. These models describe the observed modifications, which are compared with the original instructions. When a substantial semantic discrepancy is detected, we replace the original instruction with the re-aligned description to improve instruction-image alignment and the reliability of training supervision. 

\subsection{Dataset Analysis}
\label{sec:data_statistics}
\noindent\textbf{Dataset Statistics.}
Our dataset comprises $13{,}708$ editing trajectories and $120{,}110$ editing turns, with an average of $8.76$ turns per trajectory, a maximum of $10$ turns, and images at approximately $2$K resolution.
\Cref{fig:dataset_edit_types} shows the distribution of editing types, while Tab.~\ref{tab:dataset_comparison} compares our dataset with existing multi-turn editing datasets.
Additional details on dataset construction and quality verification procedures are provided in the supplementary material.
\input{tab_latex/dataset_local_preservation}

\noindent\textbf{Cumulative Background Preservation.}
We compare our dataset with GPT Image 2.5~\cite{openai2026gptimage25} over five local editing turns on 100 randomly sampled trajectories using identical source images and instructions.
We report median PSNR, mean SSIM~\cite{wang2004image}, and LPIPS~\cite{zhang2018unreasonable} against the original image outside independently identified edit bounding boxes.
As shown in Tab.~\ref{tab:local_preservation}, GPT Image 2.5 exhibits increasing background drift, with LPIPS rising from $0.169$ to $0.279$ and PSNR dropping from $25.85$ to $19.61$ dB, whereas our dataset maintains infinite median PSNR, SSIM above $0.99$, and LPIPS at most $0.005$ across all turns.

%% file: fig_latex/dataset_distribution.tex
\begin{figure}[t]
    \centering
    \includegraphics[width=0.9\columnwidth]{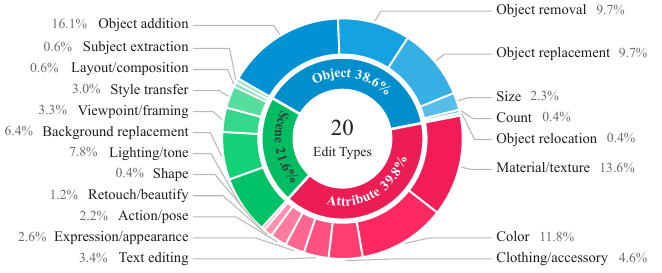}\vspace{-0.1in}
    \caption{\footnotesize
    \textbf{Distribution of edit types in our dataset.}
    Inner and outer rings represent broad editing categories and individual edit types, respectively.
    }
    \label{fig:dataset_edit_types}\vspace{-0.1in}
\end{figure}

%% file: tab_latex/dataset_comparison.tex
\begin{table}[t]
\centering
\caption{\footnotesize
\textbf{Comparison of multi-turn image editing datasets.}
Our dataset provides substantially longer editing trajectories ($8.76$ turns on average, $10$ maximum), supporting high-resolution, mask-based local editing and goal-oriented trajectory planning. $^{\dagger}$ Statistics from the original paper.
}\vspace{-0.1in}
\label{tab:dataset_comparison}
\small
\setlength{\tabcolsep}{2.5pt}
\renewcommand{\arraystretch}{1.1}
\resizebox{0.8\columnwidth}{!}{%
\begin{tabular}{lrrrrcc}
\toprule
\multicolumn{1}{c}{\makecell[c]{Dataset}}
& \multicolumn{1}{c}{\makecell[c]{\# Edits}}
& \multicolumn{1}{c}{\makecell[c]{Avg. T}}
& \multicolumn{1}{c}{\makecell[c]{Max. T}}
& \multicolumn{1}{c}{\makecell[c]{Resolution}}
& \makecell[c]{Mask-\\based}
& \makecell[c]{Goal-\\oriented} \\
\midrule

MagicBrush~\cite{zhang2023magicbrush}
& 7K & 2.58 & 3
& 1K & \greencheck & \redcross \\

SEED-Data-Edit~\cite{ge2024seeddataedit}
& 81K & 3.83 & 6
& 768 px & \redcross & \redcross \\

ImgEdit~\cite{ye2025imgedit}
& 314K & 2.73 & 3
& 1.3K & \greencheck & \redcross \\

Pico-Banana-400K~\cite{qian2025picobanana}
& 306K & 3.97 & 6
& 0.5--1K & \redcross & \redcross \\

MTEdit~\cite{chen2026mtedit}$^{\dagger}$
& 2.69M & 5.38 & 8
& $\sim$2K & \redcross & \redcross \\

\midrule
\rowcolor{black!8}
\textbf{Ours}
& 120K & \textbf{8.76} & \textbf{10}
& $\sim$\textbf{2K} & \greencheck & \greencheck \\

\bottomrule
\end{tabular}%
}\vspace{-0.1in}
\end{table}

%% file: tab_latex/dataset_local_preservation.tex
\begin{table}[t]
\centering
\caption{\footnotesize
\textbf{Background preservation across local editing turns (T1--T5).}
We report median PSNR and mean SSIM~\cite{wang2004image} and LPIPS~\cite{zhang2018unreasonable} over 100 randomly sampled trajectories, using identical source images and instructions for GPT Image 2.5 Sunburst~\cite{openai2026gptimage25} and Ours.
Background regions are defined outside bounding boxes identified by the Qwen3.8-Flash-Next~\cite{qwen3.8flashnext} model and expanded by 20\%, \textit{without using our editing masks}.
}
\label{tab:local_preservation}
\vspace{-0.1in}
\setlength{\tabcolsep}{2pt}
\renewcommand{\arraystretch}{0.9}
\scriptsize
\resizebox{0.7\columnwidth}{!}{%
\begin{tabular}{llccccc}
\toprule
Metric & Method & T1 & T2 & T3 & T4 & T5 \\
\midrule
\multirow{2}{*}{PSNR $\uparrow$}
& GPT Image 2.5
    & 25.85 & 24.60 & 21.40 & 19.67 & 19.61 \\
& \textbf{Ours}
    & $\infty$ & $\infty$ & $\infty$ & $\infty$ & $\infty$ \\
\midrule
\multirow{2}{*}{SSIM $\uparrow$}
& GPT Image 2.5
    & 0.713 & 0.698 & 0.671 & 0.635 & 0.627 \\
& \textbf{Ours}
    & \textbf{0.999} & \textbf{0.996} & \textbf{0.996}
    & \textbf{0.996} & \textbf{0.995} \\
\midrule
\multirow{2}{*}{LPIPS $\downarrow$}
& GPT Image 2.5
    & 0.169 & 0.188 & 0.211 & 0.253 & 0.279 \\
& \textbf{Ours}
    & \textbf{0.001} & \textbf{0.004} & \textbf{0.004}
    & \textbf{0.004} & \textbf{0.005} \\
\bottomrule
\end{tabular}%
}\vspace{-0.1in}
\end{table}

%% file: sec/4_method_v2.tex
\section{Method}
\label{sec:method}

We propose \textbf{\ourmethod}, a simple yet effective supervised training strategy for multi-turn image editing that mitigates error accumulation across successive edits. By sequentially resampling reference editing trajectories, our approach exposes the model to imperfect previous-turn states while retaining ground-truth supervision for the next edit (Fig.~\ref{fig:method_overview}).

\subsection{Preliminaries: Supervised Fine-Tuning}
\label{sec:preliminaries}
\input{fig_latex/method_overview}

Consider a ground-truth editing trajectory $\{I_0,\allowbreak (c_1,I_1),\allowbreak \dots,\allowbreak (c_T,I_T)\}$ with $T$ turns, where $I_0$ is the original image, $c_t$ is the editing instruction at turn $t$, and $I_t$ is the corresponding ground-truth edited image. We obtain latent representations $z_t=E(I_t)$ using a pretrained VAE encoder $E$~\cite{rombach2022highresolution}.

For a target latent $z_t$ and conditioning inputs $h$, the flow-matching loss~\cite{lipman2023flowmatching} is defined by sampling a timestep $r\sim\mathcal{U}(0,1)$ and Gaussian noise $\epsilon_t\sim\mathcal{N}(0,\mathbf{I})$. Given the interpolated latent $x_{r,t}=(1-r)z_t+r\epsilon_t$, the velocity predictor $v_\theta$ is trained to match $\epsilon_t-z_t$:
{\small \begin{equation}
\mathcal{L}_{\mathrm{FM}}(z_t\mid h)
= \mathbb{E}_{r,\epsilon_t}\Big[
\big\|v_\theta(x_{r,t},r\mid h)-(\epsilon_t-z_t)\big\|_2^2
\Big].
\label{eq:fm}
\end{equation}}
In standard supervised fine-tuning (SFT), the model learns to predict the next edited image conditioned on the ground-truth previous-turn image, the original image, and the current instruction. For $t\!\geq\!2$, the objective is
$\mathcal{L}_{\mathrm{SFT}}=\mathcal{L}_{\mathrm{FM}}(z_t\mid z_{t-1},z_0,c_t)$.
At inference, however, each generated image becomes the input to the next editing turn. Errors introduced in earlier turns therefore affect subsequent edits and may accumulate over the editing sequence. Since standard SFT conditions exclusively on ground-truth previous-turn images, the model is never trained to handle such accumulated errors, making further degradation increasingly likely as editing progresses.

\subsection{Sequential Resampling of Editing States}
\label{sec:self_resampling}

To address this mismatch, we construct imperfect editing states that reflect the model's own generation errors while preserving ground-truth supervision. We achieve this by sequentially resampling the ground-truth editing trajectory. 
At each turn, the ground-truth latent is partially noised and denoised using the current model, with subsequent turns conditioned on the previously resampled state.
In this way, each state is initialized from the intended edit, while its reconstruction depends on imperfect states from earlier turns.

Specifically, for a training turn $t\geq2$, we resample the preceding latents $z_1,\dots,z_{t-1}$. Let $\mathcal{R}_{\theta}^{(N)}$ denote a resampling operator that adds noise at level $\tau\in(0,1)$ and performs $N$ Euler denoising steps. 
Resampling uses the same online velocity predictor ($v_\theta$) being optimized during training, rather than a separate frozen model. 
As training progresses, the updated model is used to recursively construct subsequent resampled states:
{\small
\begin{equation}
\begin{aligned}
\widetilde{z}_1
&= \mathcal{R}_{\theta}^{(N)}
(z_1\mid z_0,c_1;\tau),\\
\widetilde{z}_j
&= \mathcal{R}_{\theta}^{(N)}
(z_j\mid\widetilde{z}_{j-1},z_0,c_j;\tau),
\quad j=2,\ldots,t-1.
\end{aligned}
\label{eq:resampling}
\end{equation}
}
For each preceding turn $j$, we independently sample $\epsilon_j$ and initialize resampling from $x_{\tau,j}$. We then integrate the learned velocity field from $\tau$ to $0$ using $N$ uniform Euler steps of size $-\tau/N$, with conditioning defined in \cref{eq:resampling}. All resampling operations are performed in latent space without gradient tracking or intermediate VAE round trips.

The noise level $\tau$ controls the degree of deviation from the ground-truth trajectory. Smaller values keep the resampled states closer to their ground-truth counterparts, whereas larger values introduce stronger model-dependent variations. We sample a shared $\tau$ for each resampling sequence from a shifted logit-normal distribution~\cite{esser2024scaling,guo2025resamplingforcing,li2026triangularresampling}:
$\tau=s\,\sigma(u)/(1+(s-1)\sigma(u))$,
where $u\sim\mathcal{N}(0,1)$, $\sigma$ denotes the sigmoid function, and $s>0$ is the shift parameter.

\subsection{Training Objective}
\label{sec:gt_grounded_training}

We train the model to predict the ground-truth target $z_t$ conditioned on the resampled previous-turn latent $\widetilde{z}_{t-1}$, the original latent $z_0$, and the current instruction $c_t$.
The training objective remains the standard flow-matching loss:
{\small
\begin{equation}
\mathcal{L}_{\mathrm{ours}} =
\mathcal{L}_{\mathrm{FM}}
\left(z_t \mid \widetilde{z}_{t-1}, z_0, c_t\right).
\label{eq:training}
\end{equation}}
By retaining ground-truth targets while exposing the model to imperfect previous states, our approach trains the model to perform subsequent edits despite errors introduced in earlier turns, without requiring additional loss terms. For the first turn, we use $\mathcal{L}_{\mathrm{FM}}(z_1\mid z_0,c_1)$ without resampling. At inference, the model conditions on the original image, its own previous output, and the current instruction, without resampling.
As also explored in concurrent work~\cite{li2026tailsteer}, we directly propagate the generated latent state between editing turns, avoiding intermediate VAE decoding and re-encoding for subsequent conditioning. Each generated latent is decoded separately to obtain the corresponding RGB output.

%% file: fig_latex/method_overview.tex
\begin{figure}[t]
    \centering
    \includegraphics[width=0.85\columnwidth]{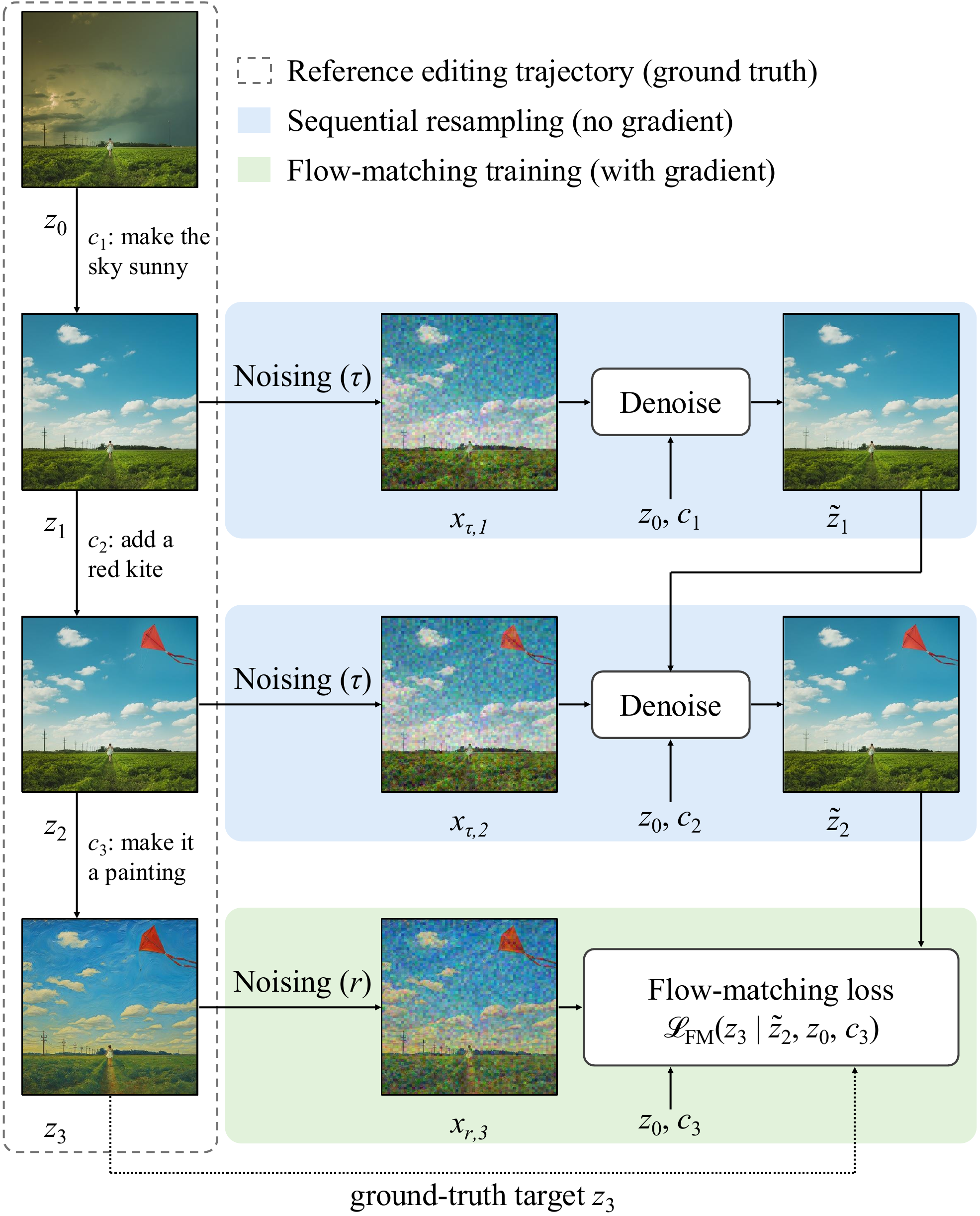}\vspace{-0.1in}
    \caption{\footnotesize \textbf{Overview of ReCAST.} Given a verified multi-turn editing trajectory, we sequentially resample preceding reference states by partially noising and denoising each state conditioned on the previously resampled state. The resulting imperfect states are used to condition the current editing turn, while the ground-truth target is retained for standard flow-matching supervision. Resampling is performed in latent space without gradient propagation. RGB images are shown for visualization purposes.}\vspace{-0.05in}
    \label{fig:method_overview}
\end{figure}

%% file: sec/5_0_experiments.tex
\section{Experiments}

\input{sec/5_1_Setup}

\input{tab_latex/results_main}

\input{sec/5_2_main}

\input{sec/5_analysis}

%% file: sec/5_1_Setup.tex
\subsection{Setup}
\label{sec:exp_setup}
\noindent\textbf{Models and Baselines.}
We primarily conduct our experiments using FLUX.3 Klein Base~\cite{bfl2026flux3klein}. To assess the generalizability of our approach, we further apply it to FLUX.2 Klein 9B~\cite{bfl2025flux2}, Qwen-Image-Edit-2511~\cite{qwen2025imageedit2511}, and Qwen-Image-2.1~\cite{qwen2026qwenimage21}.
We compare against a wide range of open-source and proprietary image editing models, as well as existing multi-turn editing methods (Tab.~\ref{tab:edival_main}).
For direct comparisons on FLUX.2 Klein 9B, we evaluate MT-OPSD~\cite{zhao2026mtopsd}, VAE-LFA~\cite{wang2026vaelfa}, FreqEdit~\cite{liao2026freqedit}, TailSteer~\cite{li2026tailsteer}, and sequential edit thresholding from Emu Edit~\cite{sheynin2024emuedit}, following their official implementations and default settings.
We additionally evaluate TailSteer on Qwen-Image-2.1, and compare standard SFT and self-rollout training on FLUX.3 Klein Base.
For Emu Edit thresholding, we use the implementation released by MT-OPSD~\cite{zhao2026mtopsd}.

\noindent\textbf{Evaluation.}
We evaluate multi-turn image editing on EdiVal-Bench~\cite{chen2025edival}, consisting of 572 three-turn editing sequences constructed from GEdit-Bench~\cite{liu2025step1xedit}. Following the original evaluation protocol, we report instruction following (EdiVal-IF), measured as the cumulative success rate across turns, content consistency (EdiVal-CC), and overall performance (EdiVal-O). We use the more recent Qwen3.8-Flash-Next~\cite{qwen3.8flashnext} as the main evaluator instead of the original Qwen2.5-VL-7B-Instruct~\cite{bai2025qwen25vl}, and report results using the original evaluator in the supplementary material.
For long-horizon evaluation, we extend EdiVal-Bench to 20 turns following the benchmark construction procedure of ACEdit~\cite{dorfman2026acedit}. Our benchmark, \textbf{EdiVal-20}, consists of 252 editing sequences constructed from GEdit-Bench images with a minimum shorter-side resolution of 768 pixels. Images are resized to approximately one megapixel while preserving their aspect ratios. We generate 20-turn editing instructions using EdiVal's instruction generator with the same Qwen model, restricting the operations to object-level edits. 
We report per-turn instruction following (IF) and cumulative IF ($k{\!}={\!}2$), defined as the proportion of trajectories with at most $k$ failed instructions up to turn $t$. To measure accumulated drift, we compute LPIPS and SSIM between the edited image at turn $t$ and the original image outside the union of edit bounding boxes identified by the evaluator from turns $1$ through $t$. 
We assess image quality using the Drift Robustness Score (DRS)~\cite{chen2026mtedit}, the average of VisualQuality-R1~\cite{wu2025visualquality} and RALI~\cite{zhao2026reasoning} scores. 
Finally, following~\cite{dorfman2026acedit,wang2026vaelfa}, we evaluate no-operation (no-op) drift by repeating ``Keep the image unchanged'' for 100 turns, reporting LPIPS, PSNR, and SSIM against the original image. 

\noindent\textbf{Implementation Details.}
We fine-tune all models on our multi-turn editing dataset (Sec.~\ref{sec:dataset}) using LoRA~\cite{hu2022lora} with rank $32$ and the AdamW~\cite{loshchilov2019decoupled} optimizer with a learning rate of $10^{-4}$ and a global batch size of $8$.
Training images are resized to approximately one megapixel while preserving their aspect ratios. At each turn, the editing prompt contains only the current-turn instruction, with the original and previous edited images provided as visual conditioning. 
For FLUX.3 Klein Base, we disable its built-in prompt upsampler during training and evaluate the fine-tuned model both with (+ Upsampler) and without the upsampler at inference time. 
For sequential resampling, we use $N\!=\!4$ Euler steps with a noise shift parameter of $s\!=\!0.6$.
Additional details are provided in the supplementary material.

%% file: tab_latex/results_main.tex
\begin{table}[t]
\centering
\caption{\footnotesize \textbf{Results on EdiVal-Bench~\cite{chen2025edival}.}
Instruction following (IF) and content consistency (CC)
are reported for each turn (T1/T2/T3).
Overall denotes the average EdiVal-O score across turns.
All scores are percentages.
$^\dagger$ denotes evaluation on subsets with outputs from EdiVal-Bench. Bold indicates the best Overall score within each comparison setting.
}\vspace{-0.1in}
\label{tab:edival_main}

\scriptsize
\setlength{\tabcolsep}{2pt}
\renewcommand{\arraystretch}{1.03}

\resizebox{0.9\columnwidth}{!}{%
\begin{tabular}{@{}lccc@{}}
\toprule
Model & IF (T1/T2/T3) $\uparrow$
      & CC (T1/T2/T3) $\uparrow$
      & Overall $\uparrow$ \\
\midrule
\multicolumn{4}{@{}l}{\textit{Closed-Source Models}} \\

\rowcolor{black!6}
Nano Banana 2~\cite{google2026nanobanana2}$^\dagger$
& 78.9/62.8/48.6 & 93.5/90.5/88.6 & 75.6 \\

\rowcolor{black!6}
GPT Image 1.5~\cite{openai2025gptimage15}$^\dagger$
& 78.8/61.8/47.3 & 94.5/91.2/88.5 & 75.4 \\

\rowcolor{black!6}
FLUX.2-max~\cite{bfl2025flux2}$^\dagger$
& 79.3/60.8/46.1 & 92.9/88.3/85.8 & 74.0 \\

\rowcolor{black!6}
Seedream 4.0~\cite{chen2025seedream4}$^\dagger$
& 79.3/61.1/45.0 & 92.5/88.0/85.9 & 73.7 \\

\rowcolor{black!6}
Nano Banana~\cite{google2025nanobanana}$^\dagger$
& 69.6/52.4/33.6 & 93.9/90.5/89.5 & 68.2 \\

\rowcolor{black!6}
GPT Image 1~\cite{openai2025gptimage}$^\dagger$
& 76.1/56.0/39.7 & 81.0/77.8/75.5 & 66.4 \\

\rowcolor{black!6}
FLUX.1 Kontext-max~\cite{labs2025fluxkontext}$^\dagger$
& 64.6/44.8/28.4 & 93.9/90.9/88.4 & 64.0 \\

\rowcolor{black!6}
Gemini 2.0 Flash~\cite{google2025gemini2flashimage}$^\dagger$
& 59.1/39.0/19.8 & 90.6/85.1/80.9 & 56.9 \\

\midrule
\multicolumn{4}{@{}l}{\textit{Open-Source Models}} \\

InstructPix2Pix~\cite{brooks2023instructpix2pix}
& 25.7/4.9/0.2 & 76.9/68.4/60.3 & 22.0 \\

MagicBrush~\cite{zhang2023magicbrush}
& 30.1/10.3/1.4 & 87.0/81.3/76.9 & 30.2 \\

UltraEdit~\cite{zhao2024ultraedit}
& 36.2/6.6/0.5 & 86.8/84.5/82.4 & 28.8 \\

OmniGen~\cite{xiao2024omnigen}
& 47.4/16.1/4.0 & 93.0/88.4/83.9 & 40.8 \\

AnyEdit~\cite{yu2025anyedit}
& 25.5/6.3/2.1 & 86.4/78.9/70.1 & 27.1 \\

Step1X-Edit~\cite{liu2025step1xedit}
& 61.0/25.5/8.7 & 92.8/88.5/85.2 & 50.0 \\

FLUX.1 Kontext-dev~\cite{labs2025fluxkontext}
& 50.4/24.5/8.4 & 95.3/92.2/90.2 & 48.1 \\

VINCIE~\cite{qu2026vincie}
& 47.0/19.4/6.8 & 86.1/81.2/78.3 & 42.1 \\

MT Forcing~\cite{chen2026mtforcing}
& 79.4/58.4/41.8 & 90.8/88.3/87.7 & 72.4 \\

Qwen-Image-Edit~\cite{qwen2025imageedit}
& 73.8/42.7/20.3 & 84.2/80.5/78.0 & 59.1 \\

\addlinespace[2pt]
\rowcolor{RedOrange!6}
Qwen-Image-Edit-2511~\cite{qwen2025imageedit2511}
& 79.2/61.7/46.2 & 94.1/89.8/87.1 & 74.7 \\

\rowcolor{RedOrange!18}
\quad + \ourmethod{} (Ours) 
& 81.6/62.4/46.7 & 93.4/90.1/89.1
& \textbf{75.6} \\

\addlinespace[2pt]
\rowcolor{Goldenrod!6}
FLUX.2 Klein 9B~\cite{bfl2025flux2}
& 68.0/47.6/28.7 & 93.7/89.0/85.5 & 64.8 \\

\rowcolor{Goldenrod!6}
\quad + MT-OPSD~\cite{zhao2026mtopsd}
& 68.2/46.9/28.9 & 94.0/89.8/86.6 & 65.0 \\

\rowcolor{Goldenrod!6}
\quad + VAE-LFA~\cite{wang2026vaelfa}
& 68.2/47.9/28.5 & 93.7/89.5/86.1 & 65.0 \\

\rowcolor{Goldenrod!6}
\quad + Emu Edit (thresholding)~\cite{sheynin2024emuedit}
& 67.7/43.7/23.8 & 94.3/90.6/88.0 & 62.8 \\

\rowcolor{Goldenrod!6}
\quad + FreqEdit~\cite{liao2026freqedit}
& 63.6/41.6/25.2 & 94.1/90.2/87.9 & 61.9 \\

\rowcolor{Goldenrod!6}
\quad + TailSteer~\cite{li2026tailsteer}
& 68.4/46.7/27.4 & 94.2/90.0/87.3 & 64.7 \\

\rowcolor{Goldenrod!18}
\quad + \ourmethod{} (Ours)
& 70.3/49.5/31.5 & 95.4/93.2/91.8
& \textbf{67.9} \\

\addlinespace[2pt]
\rowcolor{JungleGreen!6}
Qwen-Image-2.1~\cite{qwen2026qwenimage21}
& 63.6/40.6/24.0 & 96.4/93.5/91.3 & 62.2 \\

\rowcolor{JungleGreen!6}
\quad + TailSteer~\cite{li2026tailsteer}
& 62.6/39.7/23.4 & 97.0/94.2/92.3 & 61.9 \\

\rowcolor{JungleGreen!18}
\quad + \ourmethod{} (Ours)
& 74.8/53.1/33.6 & 94.6/90.1/88.1
& \textbf{69.2} \\

\addlinespace[2pt]
\rowcolor{Cerulean!6}
FLUX.3 Klein Base~\cite{bfl2026flux3klein}
& 52.3/27.8/13.5 & 96.2/94.3/92.4 & 52.5 \\

\rowcolor{Cerulean!6}
\quad + Self-rollout
& 67.0/44.4/29.2 & 95.1/90.9/87.5 & 64.6 \\

\rowcolor{Cerulean!6}
\quad + SFT
& 72.2/51.6/32.3 & 94.7/91.4/88.9 & 68.3 \\

\rowcolor{Cerulean!18}
\quad + \ourmethod{} (Ours)
& 73.3/55.2/37.4 & 94.3/91.0/89.2
& \textbf{70.6} \\

\rowcolor{Cerulean!6}
\quad + Upsampler
& 74.7/57.3/42.7 & 95.2/92.0/89.9 & 73.0 \\

\rowcolor{Cerulean!18}
\quad + \ourmethod{} (Ours) + Upsampler
& 80.9/64.2/50.0
& 94.5/91.1/88.6
& \textbf{76.8} \\

\bottomrule
\end{tabular}%
}\vspace{-0.05in}
\end{table}

%% file: sec/5_2_main.tex
\subsection{Main Results}
\label{sec:main_results}
\input{fig_latex/qual_flux2_edival20} 

\noindent \textbf{\ourmethod{} outperforms all open- and closed-source models on EdiVal-Bench.} 
From Tab.~\ref{tab:edival_main}, we note that when applied to FLUX.3 Klein Base with its built-in upsampler, \ourmethod{} achieves \posresult{76.8\%} Overall and \posresult{50.0\%} third-turn instruction following, surpassing Nano Banana 2 (75.6\% and 48.6\%, respectively). Without the upsampler, \ourmethod{} improves FLUX.3 Klein Base by 18.1 percentage points in Overall score (52.5\% to 70.6\%), with third-turn instruction following increasing from 13.5\% to 37.4\%. The improvements extend across \underline{three} additional backbones: Qwen-Image-Edit-2511 achieves the highest first-turn instruction-following score among all compared models (81.6\%); Qwen-Image-2.1 gains 12.5 percentage points in second-turn instruction following (40.6\% to 53.1\%); and FLUX.2 Klein 9B improves third-turn content consistency by 6.3 percentage points (85.5\% to 91.8\%), achieving the highest Overall score (67.9\%) among its compared variants.

\noindent\textbf{Long-Horizon Editing on EdiVal-20.} 
As shown in Tab.~\ref{tab:edival20_long}, \ourmethod{} consistently improves cumulative instruction following, background preservation, and image quality across all \underline{four} backbones over 20 editing turns. At turn 20, \ourmethod{} improves per-turn instruction following from 46.8\% to \posresult{79.4\%} and cumulative instruction following from 0.0\% to 19.4\% compared with pretrained FLUX.3 Klein Base. Meanwhile, background LPIPS decreases by \posresult{47.3\%} (0.423 to 0.223), while DRS improves from 3.33 to 4.16. Compared with standard SFT, \ourmethod{} further improves cumulative instruction following from 13.9\% to 19.4\% and reduces background LPIPS from 0.347 to 0.223 at turn 20, demonstrating improved long-horizon consistency beyond conventional supervised fine-tuning. \Cref{fig:qualitative_20turn} shows a qualitative comparison on a 20-turn portrait-editing sequence. While competing methods progressively alter facial appearance and fine-grained details, \ourmethod{} better preserves the original subject's appearance across successive edits.

%% file: fig_latex/qual_flux2_edival20.tex
\begin{figure}[t]
    \centering
    \includegraphics[width=0.95\columnwidth]{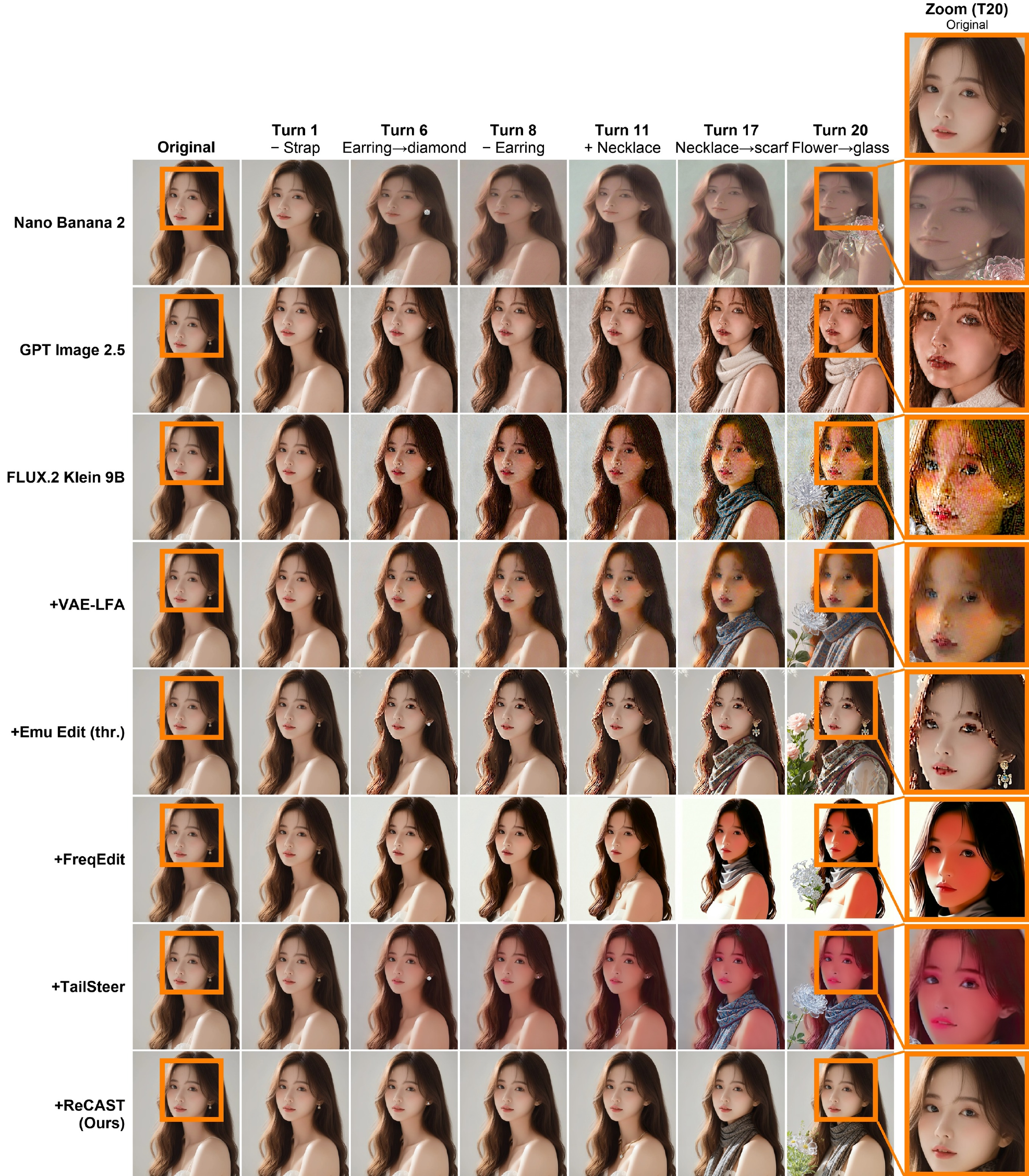}
    \vspace{-0.1in}
    \caption{\footnotesize
    \textbf{Qualitative comparison over 20 editing turns.}
    Selected turns are shown for Nano Banana 2~\cite{google2026nanobanana2}, GPT Image 2.5~\cite{openai2026gptimage25}, FLUX.2 Klein 9B~\cite{bfl2025flux2}, and different multi-turn editing approaches~\cite{wang2026vaelfa, sheynin2024emuedit, liao2026freqedit, li2026tailsteer}.
    While competing methods progressively alter facial appearance, color, and fine-grained textures, \ourmethod{} better preserves the original subject's identity across successive edits.
    \textcolor{orange}{Orange boxes}  indicate facial regions enlarged on the right at turn 20, with the original shown at the top for comparison.
    }\vspace{-0.1in}
    \label{fig:qualitative_20turn}
\end{figure}

%% file: sec/5_analysis.tex
\subsection{Analysis}
\label{sec:analysis}
\input{tab_latex/results_main_edival20}
We study the effectiveness and design choices of \ourmethod{}. 

\noindent\textbf{No-op Drift.}
We investigate whether visual drift accumulates even when no modifications are requested.
Starting from 50 images from EdiVal-20, we recursively apply the instruction ``Keep the image unchanged'' for 100 turns and report median results across trajectories.
The pretrained FLUX.3 Klein Base progressively degrades, eventually losing the original image structure, with LPIPS increasing from $0.106$ at turn 10 to $0.935$ at turn 100.
In contrast, \ourmethod{} achieves an LPIPS of only $0.024$ at turn 100, reducing perceptual error by \posresult{97.4\%} compared with the pretrained model.
It also improves PSNR from $7.32$ to $29.81$ dB and achieves an SSIM of $0.947$.
As illustrated in Fig.~\ref{fig:no_op_qualitative}, the pretrained model suffers severe visual degradation by turn 100, while \ourmethod{} preserves the original appearance and fine-grained details.
These results demonstrate that \ourmethod{} substantially suppresses accumulated visual drift.

\noindent\textbf{Comparison of Training Strategies.}
We compare \ourmethod{} against standard SFT to evaluate the benefit of training on sequentially resampled editing histories (Tab.~\ref{tab:edival20_long}). While standard SFT improves instruction following, it remains susceptible to accumulated visual drift. At turn 20, \ourmethod{} reduces background LPIPS by 35.7\% (0.347 to 0.223) compared with standard SFT, while improving per-turn IF from 75.4\% to 79.4\% and cumulative IF from 13.9\% to 19.4\%. Image quality also improves, with DRS increasing from 3.97 to 4.16. These results show that training on imperfect editing histories improves long-horizon consistency beyond standard reference-conditioned SFT. 
\input{fig_latex/results_no_op}

\noindent\textbf{Number of Resampling Steps.}
We investigate how the number of Euler resampling steps $N$ affects the fidelity of sequentially resampled histories.
Using FLUX.3 Klein Base, we resample 10 editing turns on 48 trajectories with $N\in\{1,2,4,8,16,30\}$, using identical noise levels and samples across configurations.
At turn 10, LPIPS decreases from $0.0498$ ($N\!=\!1$) to $0.0382$ ($N\!=\!4$), with only marginal improvements at $N\!=\!8$ ($0.0364$) and $N\!=\!30$ ($0.0367$).
As resampling fidelity largely saturates beyond four steps, we adopt $N\!=\!4$ to balance fidelity and computational cost. 

\noindent\textbf{Original Image Conditioning.}
To assess the importance of conditioning on the original image in addition to the previous edited image, we fine-tune a variant conditioned only on the previous edited image. Incorporating the original image consistently improves instruction following while substantially reducing accumulated visual drift.
At turn 20, background LPIPS decreases by $33.2\%$ ($0.334$ to $0.223$), while SSIM increases from $0.828$ to $0.905$.
Instruction following also improves from $75.0\%$ to $79.4\%$.
These results highlight the importance of retaining the original image as a stable reference for long-horizon editing. 

%% file: tab_latex/results_main_edival20.tex
\begin{table}[t]
\centering
\caption{\footnotesize \textbf{Long-horizon editing on EdiVal-20.}
Comparison of pretrained models (Base) and \ourmethod{} (Ours) across four backbones, with SFT for FLUX.3.
We report per-turn IF, cumulative IF (Cum. IF; $\leq 2$ failures), background LPIPS/SSIM, and image quality (DRS).}\vspace{-0.1in}
\label{tab:edival20_long}
\setlength{\tabcolsep}{3pt}
\renewcommand{\arraystretch}{0.9}
\scriptsize
\resizebox{0.92\columnwidth}{!}{%
\begin{tabular}{lllcccc}
\toprule
Metric & Backbone & Model & T5 & T10 & T15 & T20 \\
\midrule
\multirow{9}{*}{\shortstack[l]{Per-turn IF\\(\%) $\uparrow$}} 
& \multirow{3}{*}{FLUX.3}
 & Base & 49.2 & 52.0 & 47.6 & 46.8 \\
 & & +SFT & 74.6 & 77.8 & 74.6 & 75.4 \\
 & & \cellcolor{Cerulean!8}+\ourmethod{} & \cellcolor{Cerulean!8}\textbf{80.2} & \cellcolor{Cerulean!8}\textbf{81.3} & \cellcolor{Cerulean!8}\textbf{78.6} & \cellcolor{Cerulean!8}\textbf{79.4} \\
\cmidrule(l){2-7}
 & \multirow{2}{*}{FLUX.2}
 & Base & 72.2 & 73.4 & 67.9 & \textbf{69.8} \\
 & & \cellcolor{Cerulean!8}+\ourmethod{} & \cellcolor{Cerulean!8}\textbf{76.6} & \cellcolor{Cerulean!8}\textbf{73.8} & \cellcolor{Cerulean!8}\textbf{68.3} & \cellcolor{Cerulean!8}69.4 \\
\cmidrule(l){2-7}
 & \multirow{2}{*}{Qwen-Image-Edit-2511}
 & Base & 83.3 & 84.1 & \textbf{83.3} & 81.7 \\
 & & \cellcolor{Cerulean!8}+\ourmethod{} & \cellcolor{Cerulean!8}\textbf{84.1} & \cellcolor{Cerulean!8}\textbf{88.1} & \cellcolor{Cerulean!8}82.1 & \cellcolor{Cerulean!8}\textbf{85.3} \\
\cmidrule(l){2-7}
 & \multirow{2}{*}{Qwen-Image-2.1}
 & Base & 65.9 & 64.7 & 62.3 & 61.9 \\
 & & \cellcolor{Cerulean!8}+\ourmethod{} & \cellcolor{Cerulean!8}\textbf{72.6} & \cellcolor{Cerulean!8}\textbf{77.4} & \cellcolor{Cerulean!8}\textbf{66.7} & \cellcolor{Cerulean!8}\textbf{69.0} \\
\midrule
\multirow{9}{*}{\shortstack[l]{Cum. IF\\($k\!=\!2$) (\%) $\uparrow$}}
 & \multirow{3}{*}{FLUX.3}
 & Base & 52.8 & 10.7 & 1.2 & 0.0 \\
 & & +SFT & 89.3 & 54.8 & 27.8 & 13.9 \\
 & & \cellcolor{Cerulean!8}+\ourmethod{} & \cellcolor{Cerulean!8}\textbf{94.0} & \cellcolor{Cerulean!8}\textbf{69.0} & \cellcolor{Cerulean!8}\textbf{36.9} & \cellcolor{Cerulean!8}\textbf{19.4} \\
\cmidrule(l){2-7}
 & \multirow{2}{*}{FLUX.2}
 & Base & 81.7 & 46.4 & 17.5 & 7.5 \\
 & & \cellcolor{Cerulean!8}+\ourmethod{} & \cellcolor{Cerulean!8}\textbf{88.1} & \cellcolor{Cerulean!8}\textbf{48.8} & \cellcolor{Cerulean!8}\textbf{23.0} & \cellcolor{Cerulean!8}\textbf{11.5} \\
\cmidrule(l){2-7}
 & \multirow{2}{*}{Qwen-Image-Edit-2511}
 & Base & 94.8 & 67.1 & 51.2 & 32.1 \\
 & & \cellcolor{Cerulean!8}+\ourmethod{} & \cellcolor{Cerulean!8}\textbf{95.2} & \cellcolor{Cerulean!8}\textbf{75.0} & \cellcolor{Cerulean!8}\textbf{52.0} & \cellcolor{Cerulean!8}\textbf{36.9} \\
\cmidrule(l){2-7}
 & \multirow{2}{*}{Qwen-Image-2.1}
 & Base & 78.6 & 30.6 & 11.1 & 3.2 \\
 & & \cellcolor{Cerulean!8}+\ourmethod{} & \cellcolor{Cerulean!8}\textbf{86.9} & \cellcolor{Cerulean!8}\textbf{49.6} & \cellcolor{Cerulean!8}\textbf{22.6} & \cellcolor{Cerulean!8}\textbf{9.5} \\
\midrule
\multirow{9}{*}{\shortstack[l]{Background\\LPIPS $\downarrow$}}
 & \multirow{3}{*}{FLUX.3}
 & Base & 0.112 & 0.206 & 0.312 & 0.423 \\
 & & +SFT & 0.120 & 0.195 & 0.268 & 0.347 \\
 & & \cellcolor{Cerulean!8}+\ourmethod{} & \cellcolor{Cerulean!8}\textbf{0.102} & \cellcolor{Cerulean!8}\textbf{0.149} & \cellcolor{Cerulean!8}\textbf{0.183} & \cellcolor{Cerulean!8}\textbf{0.223} \\
\cmidrule(l){2-7}
 & \multirow{2}{*}{FLUX.2}
 & Base & 0.275 & 0.497 & 0.661 & 0.762 \\
 & & \cellcolor{Cerulean!8}+\ourmethod{} & \cellcolor{Cerulean!8}\textbf{0.070} & \cellcolor{Cerulean!8}\textbf{0.097} & \cellcolor{Cerulean!8}\textbf{0.122} & \cellcolor{Cerulean!8}\textbf{0.140} \\
\cmidrule(l){2-7}
 & \multirow{2}{*}{Qwen-Image-Edit-2511}
 & Base & 0.283 & 0.390 & 0.467 & 0.529 \\
 & & \cellcolor{Cerulean!8}+\ourmethod{} & \cellcolor{Cerulean!8}\textbf{0.230} & \cellcolor{Cerulean!8}\textbf{0.314} & \cellcolor{Cerulean!8}\textbf{0.384} & \cellcolor{Cerulean!8}\textbf{0.452} \\
\cmidrule(l){2-7}
 & \multirow{2}{*}{Qwen-Image-2.1}
 & Base & 0.244 & 0.363 & 0.458 & 0.528 \\
 & & \cellcolor{Cerulean!8}+\ourmethod{} & \cellcolor{Cerulean!8}\textbf{0.203} & \cellcolor{Cerulean!8}\textbf{0.275} & \cellcolor{Cerulean!8}\textbf{0.317} & \cellcolor{Cerulean!8}\textbf{0.360} \\
\midrule
\multirow{9}{*}{\shortstack[l]{Background\\SSIM $\uparrow$}}
 & \multirow{3}{*}{FLUX.3}
 & Base & 0.924 & 0.885 & 0.846 & 0.806 \\
 & & +SFT & 0.924 & 0.891 & 0.860 & 0.834 \\
 & & \cellcolor{Cerulean!8}+\ourmethod{} & \cellcolor{Cerulean!8}\textbf{0.939} & \cellcolor{Cerulean!8}\textbf{0.925} & \cellcolor{Cerulean!8}\textbf{0.914} & \cellcolor{Cerulean!8}\textbf{0.905} \\
\cmidrule(l){2-7}
 & \multirow{2}{*}{FLUX.2}
 & Base & 0.780 & 0.692 & 0.635 & 0.606 \\
 & & \cellcolor{Cerulean!8}+\ourmethod{} & \cellcolor{Cerulean!8}\textbf{0.955} & \cellcolor{Cerulean!8}\textbf{0.951} & \cellcolor{Cerulean!8}\textbf{0.945} & \cellcolor{Cerulean!8}\textbf{0.942} \\
\cmidrule(l){2-7}
 & \multirow{2}{*}{Qwen-Image-Edit-2511}
 & Base & 0.798 & 0.778 & 0.763 & 0.755 \\
 & & \cellcolor{Cerulean!8}+\ourmethod{} & \cellcolor{Cerulean!8}\textbf{0.857} & \cellcolor{Cerulean!8}\textbf{0.831} & \cellcolor{Cerulean!8}\textbf{0.804} & \cellcolor{Cerulean!8}\textbf{0.781} \\
\cmidrule(l){2-7}
 & \multirow{2}{*}{Qwen-Image-2.1}
 & Base & 0.784 & 0.735 & 0.710 & 0.696 \\
 & & \cellcolor{Cerulean!8}+\ourmethod{} & \cellcolor{Cerulean!8}\textbf{0.876} & \cellcolor{Cerulean!8}\textbf{0.861} & \cellcolor{Cerulean!8}\textbf{0.854} & \cellcolor{Cerulean!8}\textbf{0.848} \\
\midrule
\multirow{9}{*}{DRS $\uparrow$}
 & \multirow{3}{*}{FLUX.3}
 & Base & 4.21 & 4.07 & 3.76 & 3.33 \\
 & & +SFT & \textbf{4.28} & 4.21 & 4.09 & 3.97 \\
 & & \cellcolor{Cerulean!8}+\ourmethod{} & \cellcolor{Cerulean!8}\textbf{4.28} & \cellcolor{Cerulean!8}\textbf{4.26} & \cellcolor{Cerulean!8}\textbf{4.20} & \cellcolor{Cerulean!8}\textbf{4.16} \\
\cmidrule(l){2-7}
 & \multirow{2}{*}{FLUX.2}
 & Base & 4.08 & 3.44 & 3.04 & 2.87 \\
 & & \cellcolor{Cerulean!8}+\ourmethod{} & \cellcolor{Cerulean!8}\textbf{4.31} & \cellcolor{Cerulean!8}\textbf{4.29} & \cellcolor{Cerulean!8}\textbf{4.28} & \cellcolor{Cerulean!8}\textbf{4.24} \\
\cmidrule(l){2-7}
 & \multirow{2}{*}{Qwen-Image-Edit-2511}
 & Base & 4.21 & 4.06 & 3.85 & 3.68 \\
 & & \cellcolor{Cerulean!8}+\ourmethod{} & \cellcolor{Cerulean!8}\textbf{4.26} & \cellcolor{Cerulean!8}\textbf{4.18} & \cellcolor{Cerulean!8}\textbf{4.05} & \cellcolor{Cerulean!8}\textbf{3.97} \\
\cmidrule(l){2-7}
 & \multirow{2}{*}{Qwen-Image-2.1}
 & Base & 4.13 & 4.05 & 3.90 & 3.80 \\
 & & \cellcolor{Cerulean!8}+\ourmethod{} & \cellcolor{Cerulean!8}\textbf{4.28} & \cellcolor{Cerulean!8}\textbf{4.22} & \cellcolor{Cerulean!8}\textbf{4.10} & \cellcolor{Cerulean!8}\textbf{3.94} \\
\bottomrule
\end{tabular}%
}\vspace{-0.05in}
\end{table}

%% file: fig_latex/results_no_op.tex
\begin{figure}[t]
    \centering
    \includegraphics[width=0.99\columnwidth]{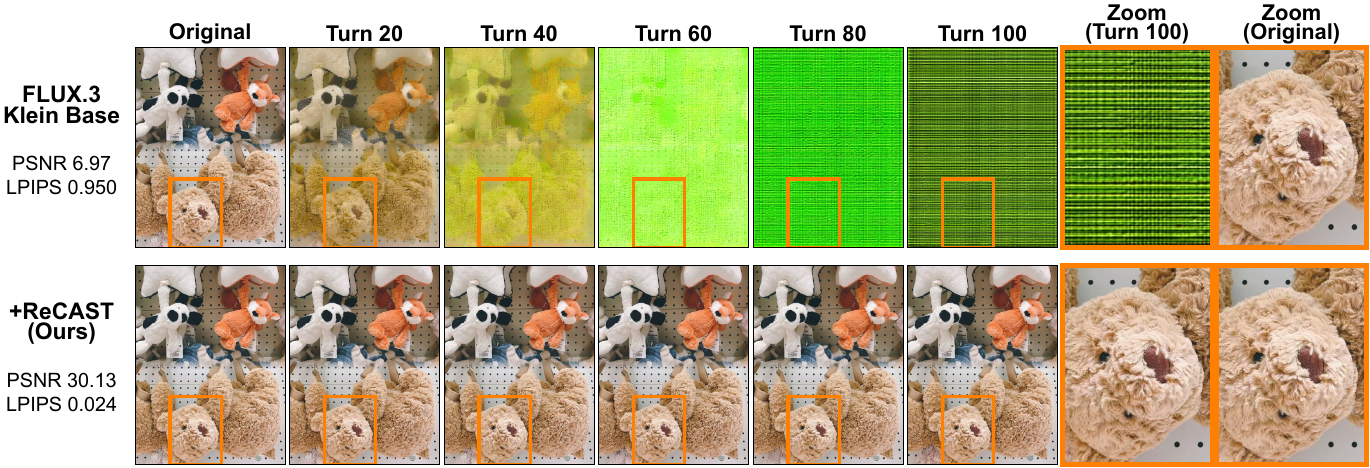}\vspace{-0.1in}
    \caption{\footnotesize
    \textbf{Visual drift under no-op editing over 100 turns.}    Starting from the original image, we repeatedly apply the instruction ``Keep the image unchanged,'' feeding each output into the next turn.
    By turn 100, pretrained FLUX.3 Klein Base collapses into severe visual artifacts, losing the original subject, while \ourmethod{} preserves its appearance and fine-grained details.
    \textcolor{orange}{Orange boxes} indicate regions enlarged on the right.
    PSNR and LPIPS are measured against the original at turn~100.
    }
    \label{fig:no_op_qualitative}\vspace{-0.1in}
\end{figure}

%% file: sec/6_conclusion.tex
\section{Conclusion}
We present \ourmethod{}, a framework for reliable long-horizon image editing that addresses accumulated visual drift through high-fidelity reference trajectories and sequential resampling.
Our approach combines pixel-preserving local edits and quality-verified global transformations with a supervised training strategy that exposes models to imperfect editing histories while retaining ground-truth supervision.
Experiments across four image-editing backbones demonstrate consistent improvements in cumulative instruction following and background preservation.
On EdiVal-Bench, \ourmethod{} achieves an Overall score of $76.8\%$ with FLUX.3 Klein Base and its built-in upsampler, outperforming the evaluated closed-source models.
Over $20$ editing turns, our method reduces background LPIPS by $47.3\%$, while a $100$-turn no-op evaluation demonstrates a $97.4\%$ reduction in perceptual drift compared with the pretrained model.
Together, these results highlight the importance of combining high-fidelity reference supervision with exposure to imperfect editing histories for reliable long-horizon editing.

%% file: sec/X_suppl.tex
\clearpage
\onecolumn

\setcounter{section}{0}
\renewcommand{\thesection}{\Alph{section}}
\renewcommand{\thesubsection}{\thesection.\arabic{subsection}}

\renewcommand{\theHsection}{supp.\Alph{section}}
\renewcommand{\theHsubsection}{\theHsection.\arabic{subsection}}

\makeatletter
\renewcommand{\cvprsect}[1]{\cvprsection{#1}}
\makeatother
\startcontents[supp]

\begin{center}
    {\Large\bfseries \thetitle\par}
    \vspace{0.5em}
    {\large\bfseries Supplementary Material\par}
\end{center}

\vspace{2em}

\noindent{\Large\bfseries Contents\par}
\vspace{1em}

{
\large
\setcounter{tocdepth}{2}
\printcontents[supp]{}{1}{}
}

\vspace{2em}

\input{sec/7_qualitative_results}
\input{sec/7_quantitative_results}
\input{sec/7_analysis}
\input{sec/7_dataset_details}
\input{sec/7_impl_details}

%% file: sec/7_qualitative_results.tex
\section{Additional Qualitative Results}
\label{sec:suppl_qual}

\subsection{Long-Horizon Editing with Interleaved No-Op Turns}

Figures~\ref{fig:teaser_suppl}--\textcolor{blue}{\ref{fig:noop40_sunset}} present three 40-turn editing sequences with editing instructions interleaved with no-op turns. This setting evaluates whether previously applied edits and unrelated image content remain stable under repeated editing. The baseline models exhibit progressive color shifts, texture degradation, and structural distortions, whereas \ourmethod{} maintains visual consistency while preserving the requested modifications across all sequences.

\input{fig_latex/teaser_suppl}
\input{fig_latex/noop40_more_suppl}

 \FloatBarrier

\subsection{Qualitative Comparison on EdiVal-20}

Figures~\ref{fig:qual_edival20_closed}--\ref{fig:qualitative_20turn_suppl_4} present qualitative comparisons on EdiVal-20. Figure~\ref{fig:qual_edival20_closed} includes the proprietary models Nano Banana 2~\cite{google2026nanobanana2} and GPT Image 2.5~\cite{openai2026gptimage25}, while Figs.~\ref{fig:qualitative_20turn_suppl_1}--\ref{fig:qualitative_20turn_suppl_4} compare \ourmethod{} with existing multi-turn editing methods on FLUX.2 Klein 9B~\cite{bfl2025flux2}. The object-level editing sequences allow us to examine how unintended changes accumulate in regions not targeted by the instructions. As shown in the editing sequences and enlarged crops, competing methods progressively alter colors, textures, and facial details, whereas \ourmethod{} better preserves unedited content while incorporating successive edits. 
\input{fig_latex/qual_flux2_edival20_big}

\input{fig_latex/edival20/qual_flux2_edival20_suppl1}

\input{fig_latex/edival20/qual_flux2_edival20_suppl2}

\input{fig_latex/edival20/qual_flux2_edival20_suppl3}

\input{fig_latex/edival20/qual_flux2_edival20_suppl4}

 \FloatBarrier

\subsection{Qualitative Results on Different Backbones}
Figures~\ref{fig:qual_backbones} and \ref{fig:qual_backbones_b} compare \ourmethod{} across four editing backbones over two 20-turn editing sequences: FLUX.3 Klein Base~\cite{bfl2026flux3klein}, FLUX.2 Klein 9B~\cite{bfl2025flux2}, Qwen-Image-Edit-2511~\cite{qwen2025imageedit2511}, and Qwen-Image-2.1~\cite{qwen2026qwenimage21}. 
The pretrained models exhibit different patterns of accumulated visual drift, including color shifts, facial texture degradation, and unintended changes to text and objects. In contrast, \ourmethod{} better preserves the subject's appearance, background details, and previously edited content through turn 20.\input{fig_latex/qual_all_model_edival20}
\input{fig_latex/qual_all_model_edival20_b}

%% file: fig_latex/teaser_suppl.tex
\begin{figure}[ht]
    \centering
    \includegraphics[width=\textwidth]{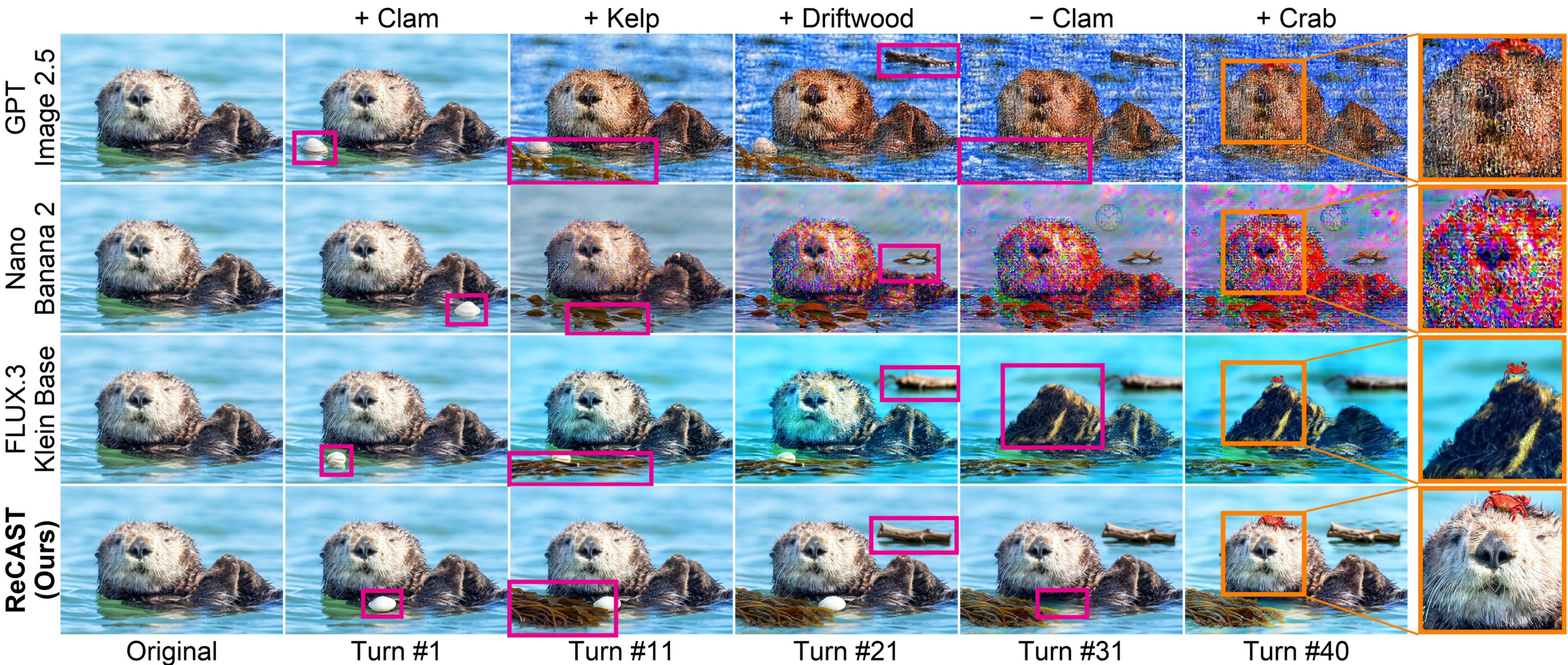}
    \captionsetup{hypcap=false}
    \captionof{figure}{\small
    \textbf{Accurate editing and visual consistency over 40 turns.}
    Qualitative comparison of GPT Image 2.5~\cite{openai2026gptimage25}, Nano Banana 2~\cite{google2026nanobanana2}, FLUX.3 Klein Base~\cite{bfl2026flux3klein}, and \ourmethod\ (Ours) over the same 40-turn editing sequence. Editing instructions are applied at T1 (``Add a small white clam floating on the water next to the sea otter.''), T11 (``Add a few strands of brown kelp floating on the water at the bottom left.''), T21 (``Add a small piece of driftwood floating on the water in the background.''), T31 (``Remove the clam.''), and T40 (``Add a tiny red crab on the sea otter head.''), while all other turns request no changes (``Keep the image unchanged''). While existing models accumulate severe color drift and structural distortions, \ourmethod{} preserves visual consistency and fine-grained details while accurately following successive editing instructions. \textcolor{magenta}{Pink boxes} indicate edited regions, and \textcolor{orange}{orange boxes} highlight enlarged details.
} 
    \label{fig:teaser_suppl}
\end{figure}

%% file: fig_latex/noop40_more_suppl.tex
\begin{figure}[ht]
    \centering
    \includegraphics[width=\textwidth]{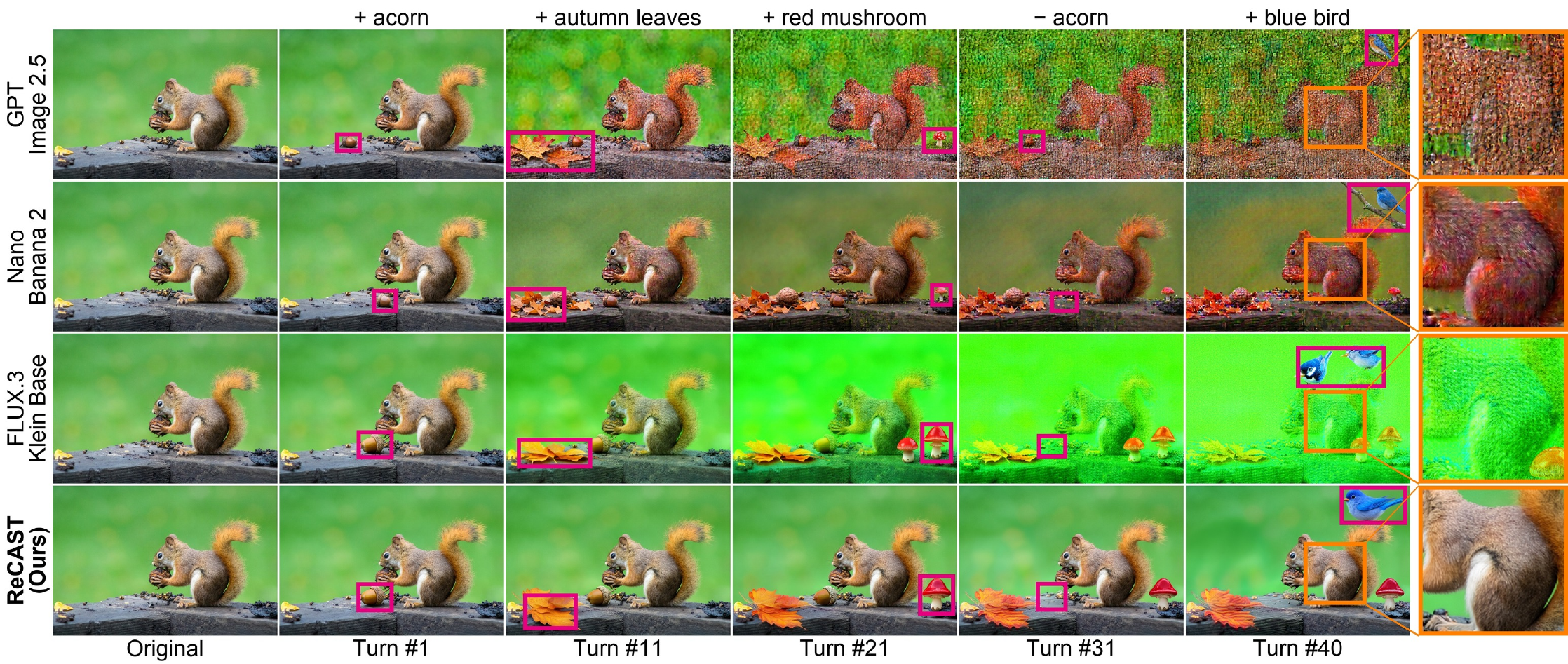}
    \captionsetup{hypcap=false}
    \captionof{figure}{\small
    {\textbf{Accurate editing and visual consistency over 40 turns.}
    Qualitative comparison of GPT Image 2.5~\cite{openai2026gptimage25}, Nano Banana 2~\cite{google2026nanobanana2}, FLUX.3 Klein Base~\cite{bfl2026flux3klein}, and \ourmethod\ (Ours) over 40 editing turns. Editing instructions are applied at {T1 (``Add a small acorn in front of the squirrel.''), T11 (``Add a few orange autumn leaves in the lower left.''), T21 (``Add a tiny red mushroom on the right.''), T31 (``Remove the acorn.''), and T40 (``Add a small blue bird in the upper right.'')}, while all other turns request no changes (``Keep the image unchanged''). While existing models accumulate severe color drift and structural distortions, \ourmethod{} preserves visual consistency and fine-grained details while accurately following successive editing instructions. \textcolor{magenta}{Pink boxes} mark edited regions; \textcolor{orange}{orange boxes} indicate close-ups.}}
    \label{fig:noop40_squirrel}
\end{figure}

\begin{figure}[ht]
    \centering
    \includegraphics[width=\textwidth]{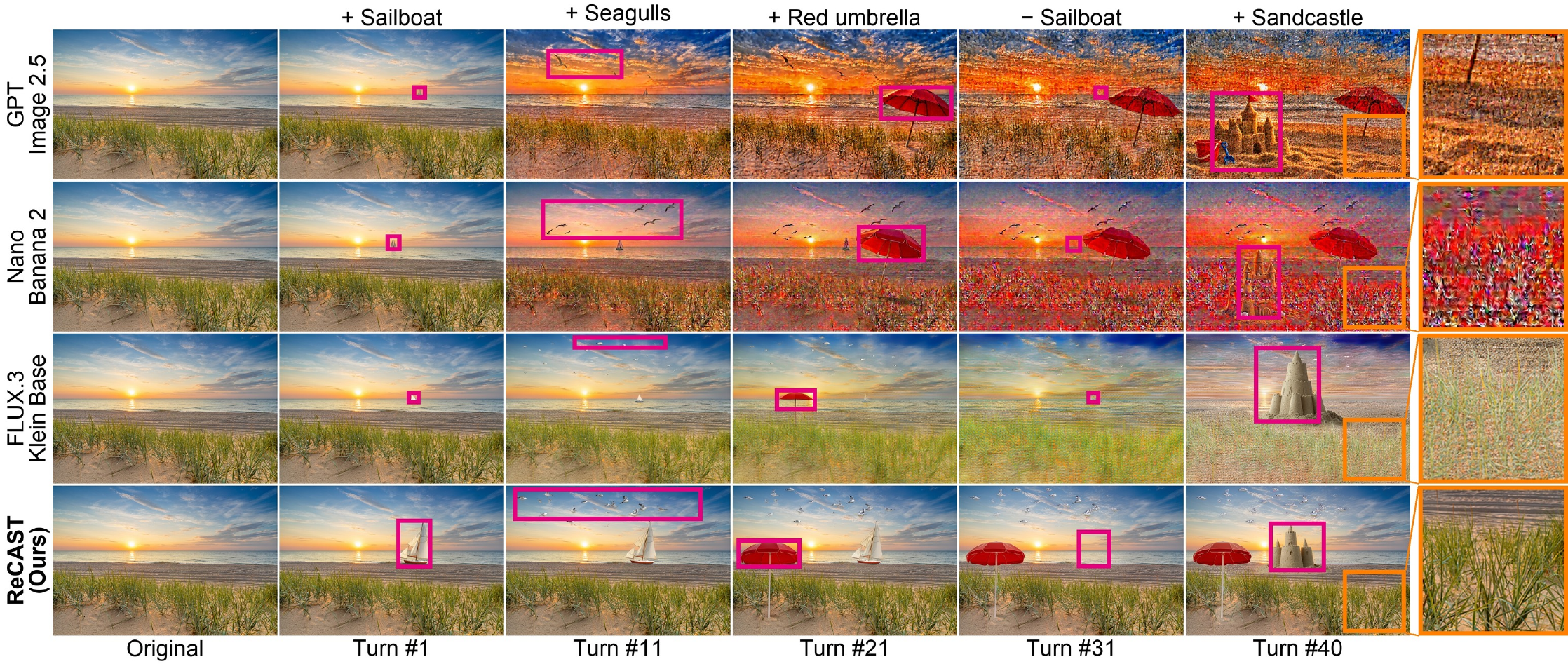}
    \captionsetup{hypcap=false}
    \captionof{figure}{\small
    {\textbf{Accurate editing and visual consistency over 40 turns.}
    Qualitative comparison of GPT Image 2.5~\cite{openai2026gptimage25}, Nano Banana 2~\cite{google2026nanobanana2}, FLUX.3 Klein Base~\cite{bfl2026flux3klein}, and \ourmethod\ (Ours) over 40 editing turns. Editing instructions are applied at {{T1 (``Add a small sailboat on the sea.''), T11 (``Add a few seagulls in the sky.''), T21 (``Add a red beach umbrella on the sand.''), T31 (``Remove the sailboat.''), and T40 (``Add a sandcastle on the beach.'')}}, while all other turns request no changes (``Keep the image unchanged''). While existing models accumulate severe color drift and structural distortions, \ourmethod{} preserves visual consistency and fine-grained details while accurately following successive editing instructions. \textcolor{magenta}{Pink boxes} mark edited regions; \textcolor{orange}{orange boxes} indicate close-ups.}}
    \label{fig:noop40_sunset}
\end{figure}

%% file: fig_latex/qual_flux2_edival20_big.tex
\begin{figure*}[ht]
    \centering
    \includegraphics[width=0.88\textwidth]{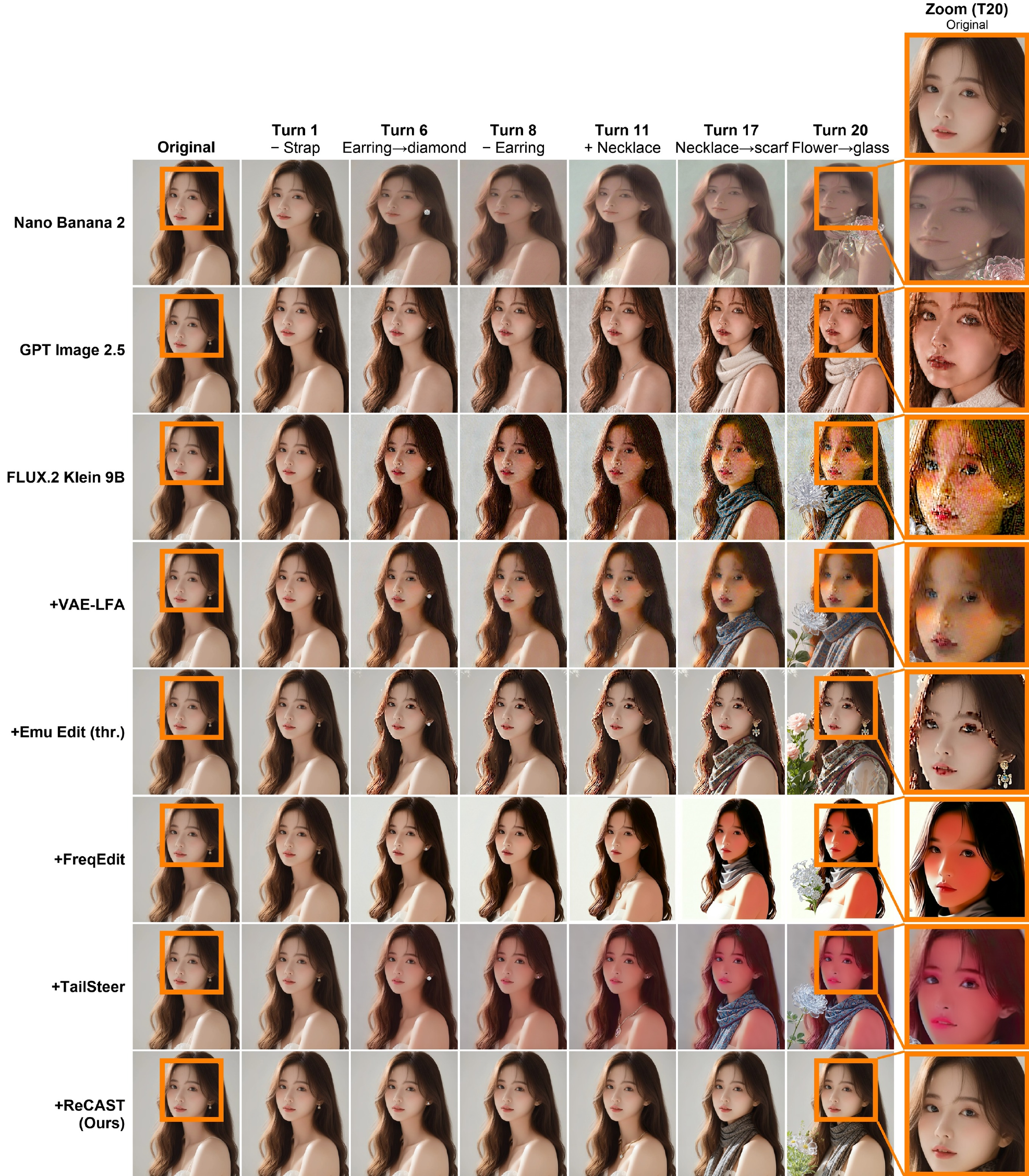}
    \vspace{-0.1in}
    \caption{\small \textbf{Qualitative comparison on EdiVal-20.} Qualitative comparison of Nano Banana 2, GPT Image 2.5, FLUX.2 Klein 9B, and existing multi-turn editing methods over the same 20-turn editing sequence. While existing models accumulate color shifts and facial distortions, \ourmethod{} preserves the subject's identity and fine-grained details while accurately following successive editing instructions. \textcolor{orange}{Orange boxes} highlight details enlarged at turn 20, with the original crop above.}
    \label{fig:qual_edival20_closed}
\end{figure*}

%% file: fig_latex/edival20/qual_flux2_edival20_suppl1.tex
\begin{figure*}[t]
    \centering
    \includegraphics[width=\textwidth]{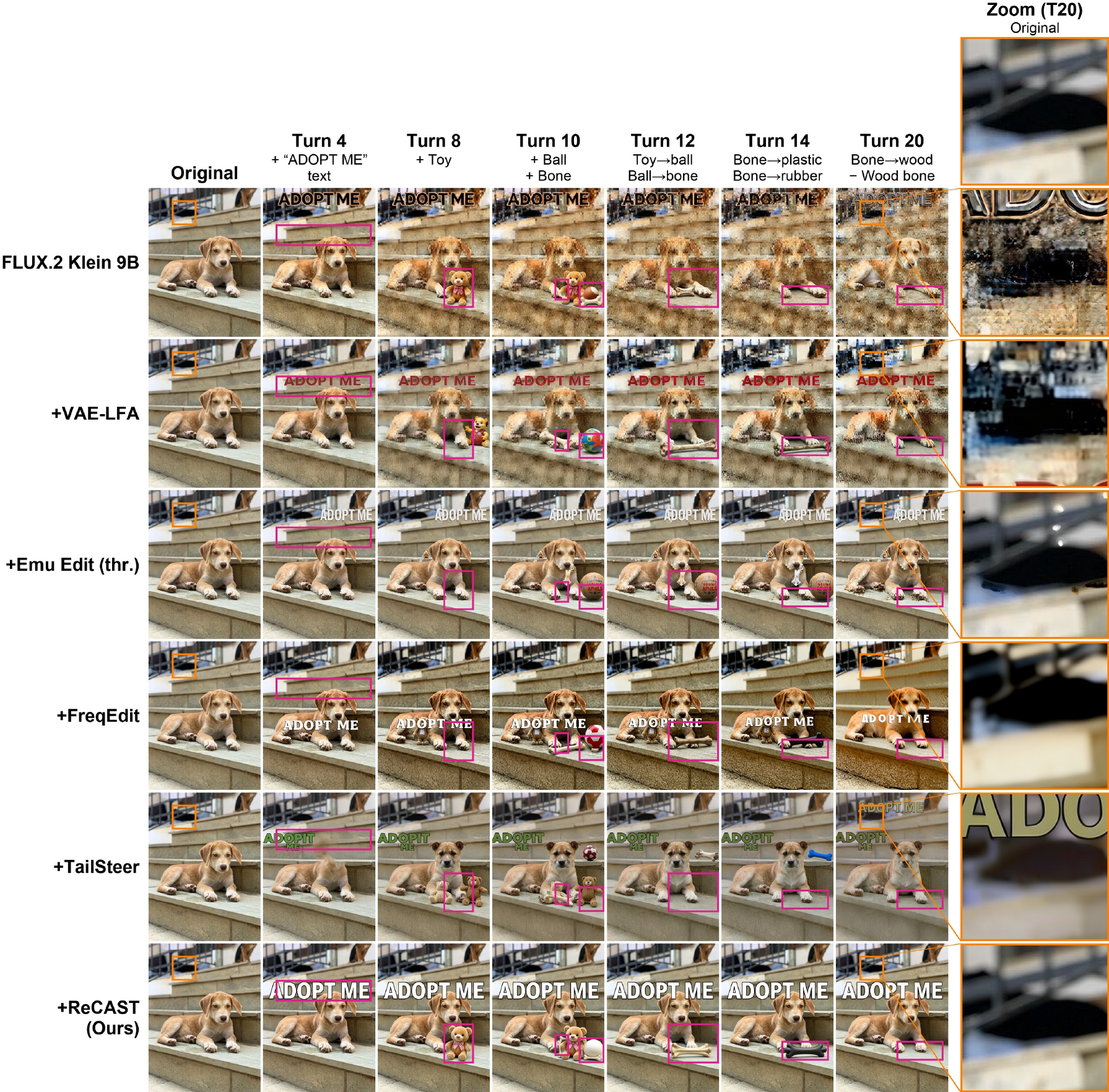}
    \caption{\small \textbf{Qualitative comparison on EdiVal-20.} Results of FLUX.2 Klein 9B and existing multi-turn editing methods on the 20-turn editing sequence. Column headers list the edits applied since the previous shown turn. While existing methods accumulate color shifts and texture artifacts, \ourmethod{} preserves visual consistency and fine-grained details while accurately following editing instructions. \textcolor{magenta}{Pink boxes} indicate edited regions, and \textcolor{orange}{orange boxes} highlight details enlarged at the last shown turn, with the original crop above.}
    \label{fig:qualitative_20turn_suppl_1}
\end{figure*}

%% file: fig_latex/edival20/qual_flux2_edival20_suppl2.tex
\begin{figure*}[t]
    \centering
    \includegraphics[width=\textwidth]{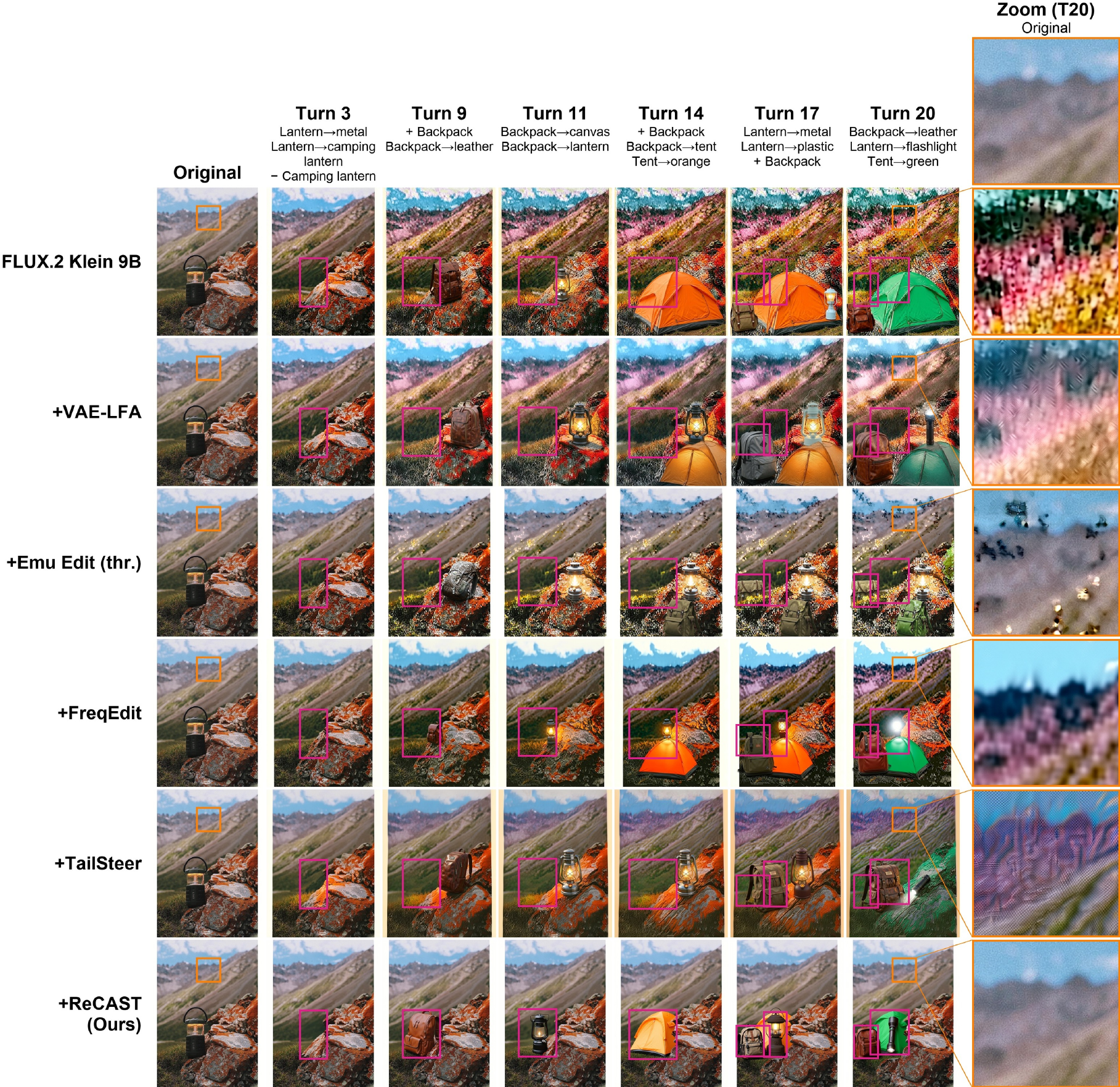}
    \caption{\small \textbf{Qualitative comparison on EdiVal-20.} Results of FLUX.2 Klein 9B and existing multi-turn editing methods on the 20-turn editing sequence. Column headers list the edits applied since the previous shown turn. While existing methods accumulate color shifts and texture artifacts, \ourmethod{} preserves visual consistency and fine-grained details while accurately following editing instructions. \textcolor{magenta}{Pink boxes} indicate edited regions, and \textcolor{orange}{orange boxes} highlight details enlarged at the last shown turn, with the original crop above.}
    \label{fig:qualitative_20turn_suppl_2}
\end{figure*}

%% file: fig_latex/edival20/qual_flux2_edival20_suppl3.tex
\begin{figure*}[t]
    \centering
    \includegraphics[width=\textwidth]{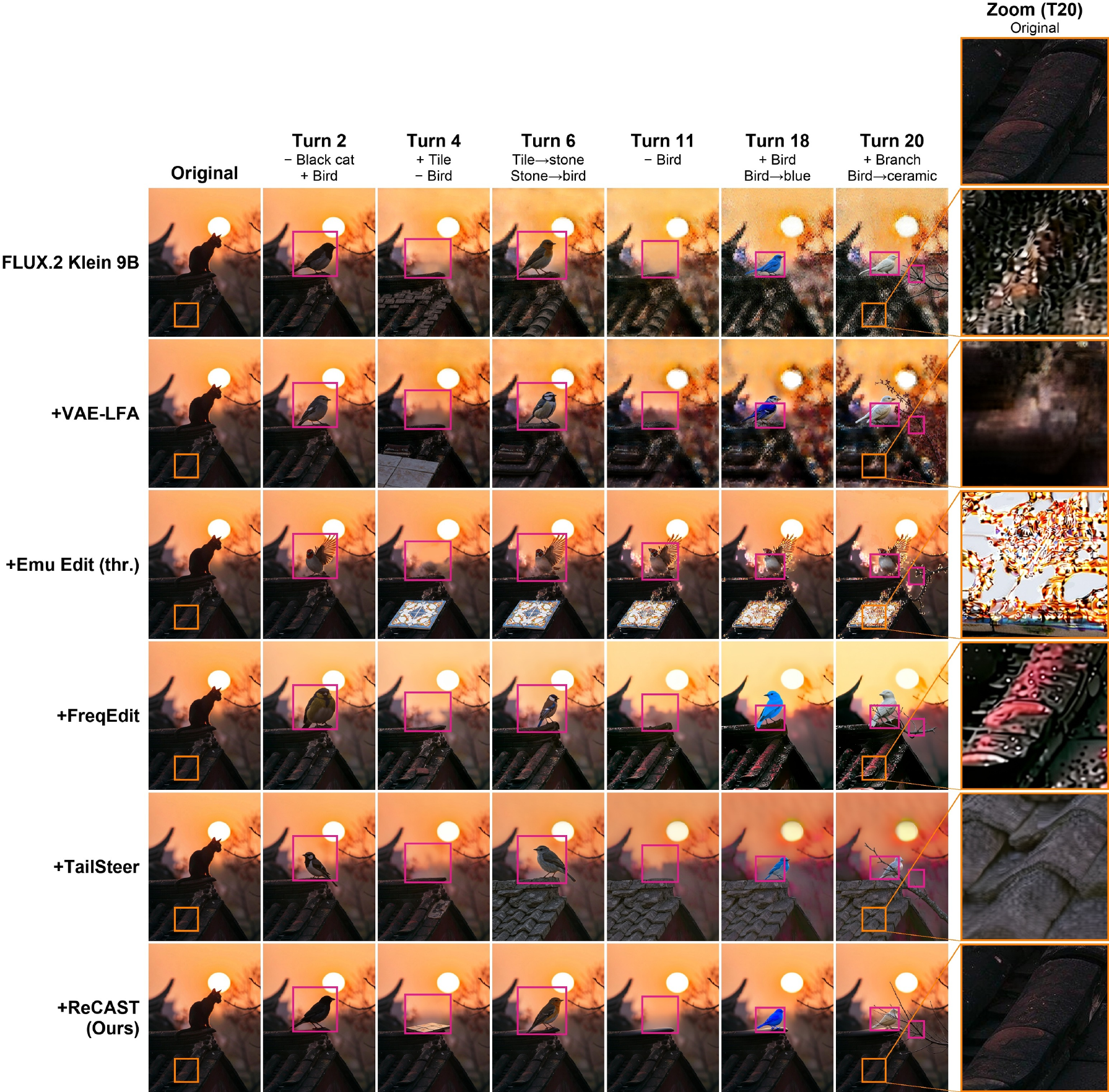}
    \caption{\small \textbf{Qualitative comparison on EdiVal-20.} Results of FLUX.2 Klein 9B and existing multi-turn editing methods on the 20-turn editing sequence. Column headers list the edits applied since the previous shown turn. While existing methods accumulate color shifts and texture artifacts, \ourmethod{} preserves visual consistency and fine-grained details while accurately following editing instructions. \textcolor{magenta}{Pink boxes} indicate edited regions, and \textcolor{orange}{orange boxes} highlight details enlarged at the last shown turn, with the original crop above.}
    \label{fig:qualitative_20turn_suppl_3}
\end{figure*}

%% file: fig_latex/edival20/qual_flux2_edival20_suppl4.tex
\begin{figure*}[ht]
    \centering
    \includegraphics[width=\textwidth]{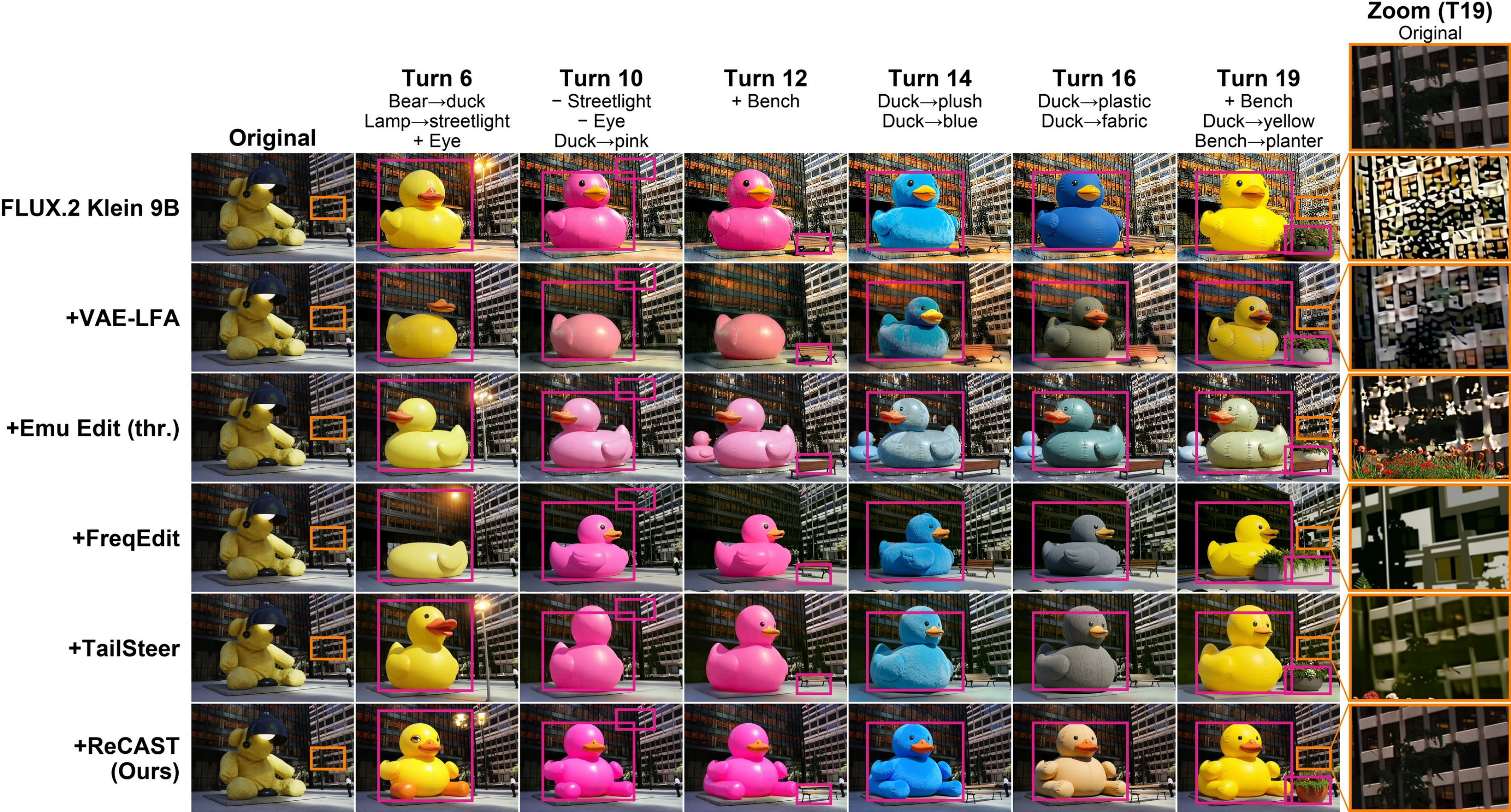}
    \caption{\small \textbf{Qualitative comparison on EdiVal-20.} Results of FLUX.2 Klein 9B and existing multi-turn editing methods on the 20-turn editing sequence. Column headers list the edits applied since the previous shown turn. While existing methods accumulate color shifts and texture artifacts, \ourmethod{} preserves visual consistency and fine-grained details while accurately following editing instructions. \textcolor{magenta}{Pink boxes} indicate edited regions, and \textcolor{orange}{orange boxes} highlight details enlarged at the last shown turn, with the original crop above.}
    \label{fig:qualitative_20turn_suppl_4}
\end{figure*}

%% file: fig_latex/qual_all_model_edival20.tex
\begin{figure*}[ht]
    \centering
    \includegraphics[width=\linewidth,height=0.75\textheight,keepaspectratio]{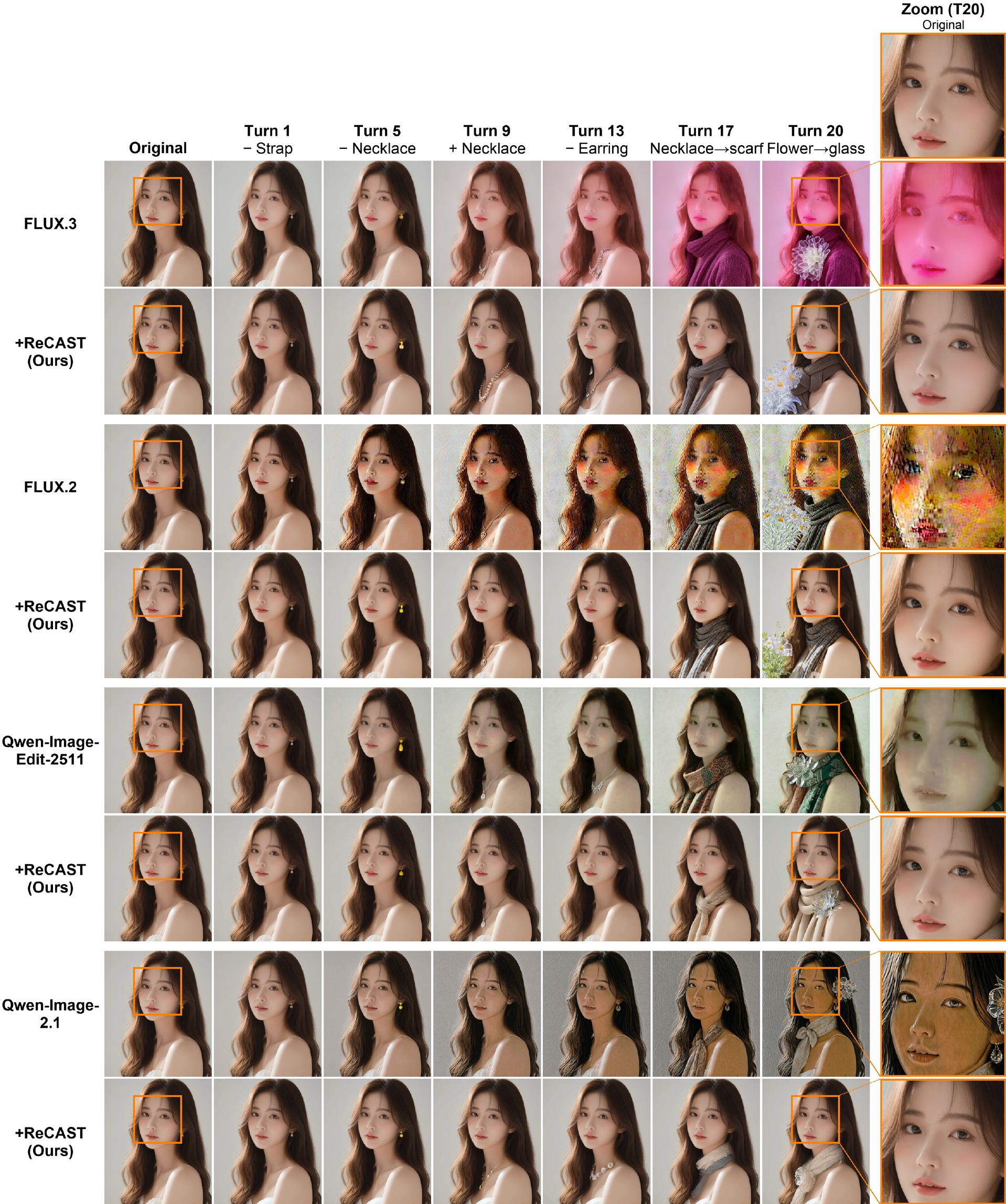}
    \caption{\small
    \textbf{Long-horizon visual consistency across four editing backbones.}
    Qualitative comparison of FLUX.3 Klein Base, FLUX.2 Klein 9B, Qwen-Image-Edit-2511, and Qwen-Image-2.1, each without and with \ourmethod{}, over the same 20-turn editing sequence.
    While the pretrained models exhibit accumulated color shifts and facial distortions, \ourmethod{} better preserves the subject's appearance and fine-grained details across all four backbones.
    \textcolor{orange}{Orange boxes} highlight details enlarged at turn 20, with the original crop shown above.
}
    \label{fig:qual_backbones}
\end{figure*}

%% file: fig_latex/qual_all_model_edival20_b.tex
\begin{figure*}[t]
    \centering
    \includegraphics[width=\linewidth,height=0.8\textheight,keepaspectratio]{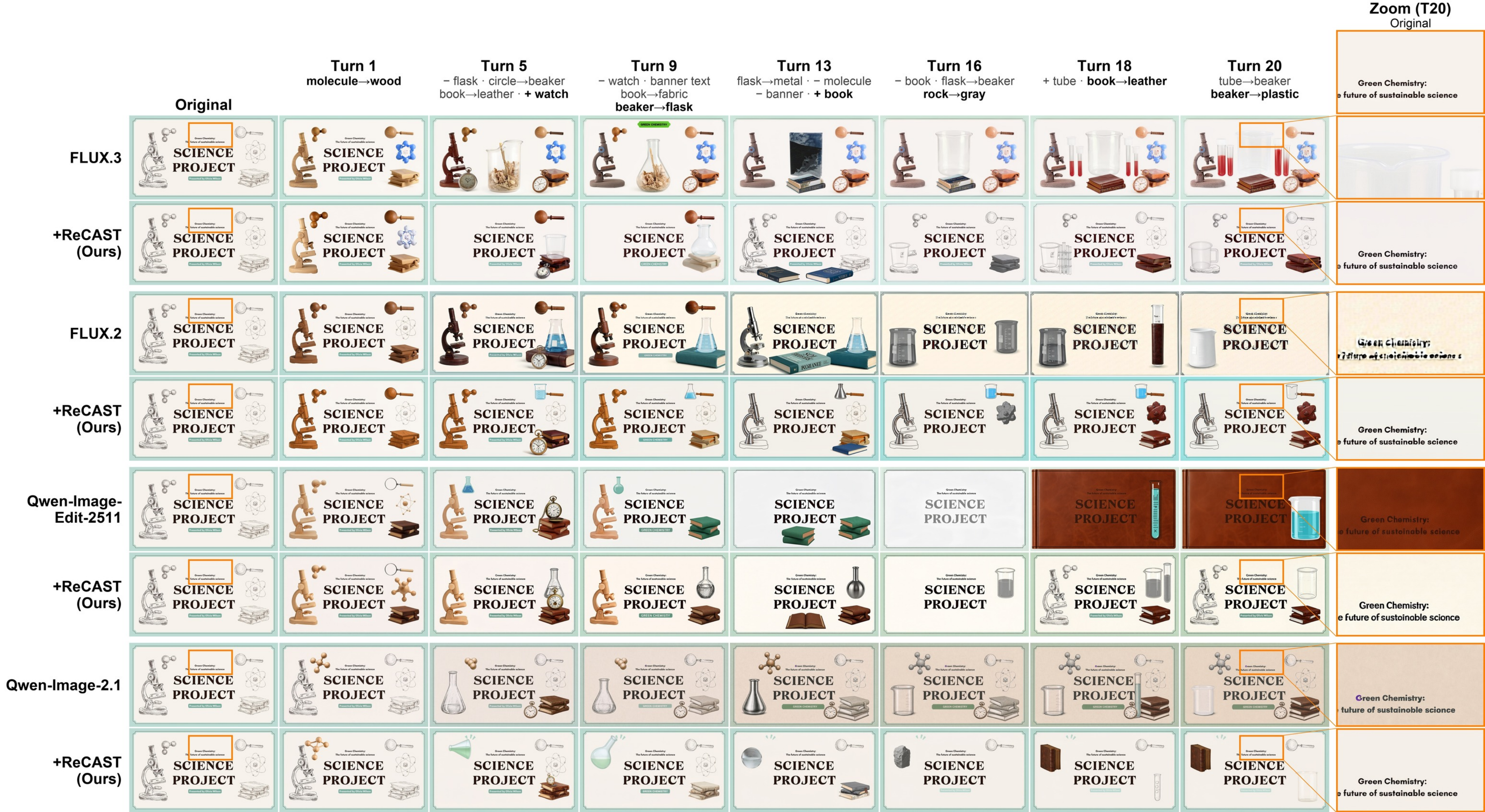}
    \caption{\small
    \textbf{Long-horizon visual consistency across four editing backbones.}
    Column headers list the edits applied since the previous shown turn.
    Across 20 editing turns, the base models progressively alter content unrelated to the instructions: FLUX.3 erases the title and subtitle, FLUX.2 distorts the subtitle, and Qwen-Image-2.1 changes the background color. At T18, Qwen-Image-Edit-2511 incorrectly applies the requested book material change to the entire poster. In contrast, \ourmethod{} better preserves the poster layout and text across all four backbones. Orange boxes highlight regions enlarged at T20, with the original shown above.
    }
    \label{fig:qual_backbones_b}
\end{figure*}

%% file: sec/7_quantitative_results.tex
\clearpage
\section{Additional Quantitative Results}
\label{sec:suppl_quant}

\subsection{Long-Horizon Editing on EdiVal-20}

We extend the long-horizon evaluation in Sec.~\ref{sec:main_results} with additional comparisons against Emu Edit (thresholding)~\cite{sheynin2024emuedit}, VAE-LFA~\cite{wang2026vaelfa}, FreqEdit~\cite{liao2026freqedit}, MT-OPSD~\cite{zhao2026mtopsd}, and TailSteer~\cite{li2026tailsteer} on FLUX.2~\cite{bfl2025flux2}, as well as TailSteer on Qwen-Image-2.1~\cite{qwen2026qwenimage21}.
Table~\ref{tab:edival20_long_suppl} summarizes the results at T20, where \ourmethod{} achieves the highest cumulative instruction following across all four backbones.
On FLUX.2, \ourmethod{} achieves 11.5\% cumulative IF and a background LPIPS of 0.140, compared with the best competing scores of 8.7\% and 0.395, respectively.
It also achieves the highest background SSIM (0.942), DRS (4.24), and joint success rate (52.8\% versus 7.0\%), where joint success requires successful instruction following and background LPIPS $\leq 0.2$ at the evaluated turn.
These results show that \ourmethod{} improves long-horizon {cumulative} instruction following and background preservation simultaneously.
Table~\ref{tab:edival20_long_suppl_if} provides detailed results at T5, T10, T15, and T20.
\input{tab_latex/results_edival20_flux2}

\FloatBarrier

\subsection{EdiVal-Bench with the Qwen2.5-VL-7B-Instruct Evaluator}\label{sec:suppl_quant_edival}

In Tab.~\ref{tab:edival_main}, we use the more recent Qwen3.8-Flash-Next~\cite{qwen3.8flashnext} instead of Qwen2.5-VL-7B-Instruct~\cite{bai2025qwen25vl} used in EdiVal-Bench~\cite{chen2025edival}.
For completeness, we also report results using Qwen2.5-VL-7B-Instruct in Tab.~\ref{tab:edival_main_suppl}.
Consistent with Tab.~\ref{tab:edival_main}, \ourmethod{} improves the Overall score across all four backbones.
On FLUX.3 Klein Base, \ourmethod{} improves the Overall score from 58.9\% to 68.7\%, outperforming both standard SFT (68.1\%) and self-rollout training (64.8\%).
With the built-in prompt upsampler, \ourmethod{} further improves the Overall score from 69.2\% to 72.2\%, outperforming all evaluated closed-source models, including GPT Image 1.5~\cite{openai2025gptimage15} (71.8\%).
For a fair comparison, we also evaluate \ourmethod{} with the upsampler on the same subset of sequences available for each closed-source model (Sec.~\ref{sec:suppl_impl_evaluation}).
\ourmethod{} outperforms all compared closed-source models on their respective subsets, achieving Overall scores of 72.2--72.8\% compared to 63.0--71.8\%.
These results demonstrate that the improvements of \ourmethod{} are consistent across both evaluators.
\input{tab_latex/results_edival_official}

\FloatBarrier

\subsection{Single-Turn Image Editing}

We evaluate single-turn editing performance on GEdit-Bench-EN~\cite{liu2025step1xedit} to assess whether improving long-horizon consistency compromises single-turn editing quality.
As shown in Tab.~\ref{tab:single_turn_gedit}, \ourmethod{} consistently improves the overall score across all four backbones, with higher semantic consistency (SC) and comparable perceptual quality (PQ).
The largest gain is observed on Qwen-Image-2.1~\cite{qwen2026qwenimage21}, where the overall score increases from 5.93 to 7.14.
On FLUX.2 Klein 9B~\cite{bfl2025flux2}, \ourmethod{} achieves the highest overall score among the compared variants.
These results demonstrate that the improvements in long-horizon consistency do not come at the expense of single-turn editing performance.
\input{tab_latex/results_single_turn}

\FloatBarrier

\subsection{Long-Horizon No-Op Drift}

We extend the 100-turn no-op drift analysis in Sec.~\ref{sec:analysis} with additional baseline comparisons.
As shown in Tab.~\ref{tab:no_op_100} and Fig.~\ref{fig:no_op_qualitative_suppl}, on FLUX.3 Klein Base, \ourmethod{} achieves a median PSNR of 29.81 dB and LPIPS of 0.024 at T100, compared with 13.85 dB and 0.574 for SFT.
On FLUX.2 Klein 9B, \ourmethod{} maintains a median PSNR of 34.23 dB at T100, while the pretrained model and all competing methods fall below 18 dB.
These results demonstrate that \ourmethod{} effectively suppresses accumulated visual drift over 100 consecutive editing turns. Figure~\ref{fig:no_op_qualitative_suppl} further illustrates the preservation of fine-grained visual details over 100 no-op turns.
\input{tab_latex/results_no_op_suppl}
\input{fig_latex/results_no_op_suppl}

\FloatBarrier

\subsection{Evaluation on MSE-Bench}
We further evaluate \ourmethod{} on MSE-Bench~\cite{qu2026vincie}, which consists of 100 five-turn editing trajectories covering both local and global edits, including background replacement, relighting, style transfer, and viewpoint changes.
Following the official evaluation protocol, GPT-4o scores instruction following and consistency at each turn on a 0--10 scale, given the source image, editing instructions, and generated images up to the current turn.
A turn is considered successful only if both scores exceed 6, and evaluation terminates at the first failed turn.
As shown in Tab.~\ref{tab:mse_flux3}, \ourmethod{} improves cumulative success rates across all five turns, with gains increasing from 11 percentage points at turn 1 to 26 percentage points at turn 5.
\input{tab_latex/mse_flux3}
\FloatBarrier

%% file: tab_latex/results_edival20_flux2.tex
\begin{table}[!htbp]
\centering
\caption{\small
\textbf{Long-horizon editing results on EdiVal-20 at turn 20.}
Comparison across four editing backbones, including existing multi-turn editing methods on FLUX.2~\cite{bfl2025flux2} and TailSteer~\cite{li2026tailsteer} on Qwen-Image-2.1~\cite{qwen2026qwenimage21}.
We report per-turn instruction following (IF), cumulative IF (Cum.\ IF; at most two failed instructions), background LPIPS/SSIM, image quality (DRS), and joint success (Joint; successful instruction following and background LPIPS $\leq 0.2$).
Bold indicates the best result within each backbone for each metric.
}
\label{tab:edival20_long_suppl}
\setlength{\tabcolsep}{6pt}
\renewcommand{\arraystretch}{1.09}
\small
\begin{tabular}{@{}llcccccc@{}}
\toprule
Backbone & Model & IF (\%) $\uparrow$ & Cum. IF (\%) $\uparrow$ & LPIPS $\downarrow$ & SSIM $\uparrow$ & DRS $\uparrow$ & Joint (\%) $\uparrow$ \\
\midrule
 & Base & 46.8 & 0.0 & 0.423 & 0.806 & 3.33 & 4.4 \\
\multirow{-2}{*}{FLUX.3} & \cellcolor{Cerulean!8}+\ourmethod{} & \cellcolor{Cerulean!8}\textbf{79.4} & \cellcolor{Cerulean!8}\textbf{19.4} & \cellcolor{Cerulean!8}\textbf{0.223} & \cellcolor{Cerulean!8}\textbf{0.905} & \cellcolor{Cerulean!8}\textbf{4.16} & \multicolumn{1}{>{\columncolor{Cerulean!8}[\tabcolsep][0pt]}c@{}}{\textbf{43.2}} \\
\addlinespace[3pt]
\midrule
 & Base & \textbf{69.8} & 7.5 & 0.762 & 0.606 & 2.87 & 0.4 \\
 & +Emu Edit (thr.) & 36.5 & 0.0 & 0.395 & 0.829 & 3.27 & 7.0 \\
 & +VAE-LFA & 67.5 & 8.7 & 0.560 & 0.722 & 3.02 & 1.3 \\
 & +FreqEdit & 63.1 & 3.6 & 0.570 & 0.706 & 3.78 & 1.3 \\
 & +MT-OPSD & 66.7 & 7.5 & 0.585 & 0.775 & 3.22 & 1.7 \\
 & +TailSteer & 67.9 & 8.3 & 0.561 & 0.746 & 3.51 & 2.6 \\
\multirow{-7}{*}{FLUX.2} & \cellcolor{Cerulean!8}+\ourmethod{} & \cellcolor{Cerulean!8}69.4 & \cellcolor{Cerulean!8}\textbf{11.5} & \cellcolor{Cerulean!8}\textbf{0.140} & \cellcolor{Cerulean!8}\textbf{0.942} & \cellcolor{Cerulean!8}\textbf{4.24} & \multicolumn{1}{>{\columncolor{Cerulean!8}[\tabcolsep][0pt]}c@{}}{\textbf{52.8}} \\
\addlinespace[3pt]
\midrule
 & Base & 81.7 & 32.1 & 0.529 & 0.755 & 3.68 & 1.3 \\
\multirow{-2}{*}{Qwen-Image-Edit-2511} & \cellcolor{Cerulean!8}+\ourmethod{} & \cellcolor{Cerulean!8}\textbf{85.3} & \cellcolor{Cerulean!8}\textbf{36.9} & \cellcolor{Cerulean!8}\textbf{0.452} & \cellcolor{Cerulean!8}\textbf{0.781} & \cellcolor{Cerulean!8}\textbf{3.97} & \multicolumn{1}{>{\columncolor{Cerulean!8}[\tabcolsep][0pt]}c@{}}{\textbf{9.6}} \\
\addlinespace[3pt]
\midrule
 & Base & 61.9 & 3.2 & 0.528 & 0.696 & 3.80 & 0.9 \\
 & +TailSteer & 60.7 & 1.2 & 0.475 & 0.730 & 3.91 & 2.2 \\
\multirow{-3}{*}{Qwen-Image-2.1} & \cellcolor{Cerulean!8}+\ourmethod{} & \cellcolor{Cerulean!8}\textbf{69.0} & \cellcolor{Cerulean!8}\textbf{9.5} & \cellcolor{Cerulean!8}\textbf{0.360} & \cellcolor{Cerulean!8}\textbf{0.848} & \cellcolor{Cerulean!8}\textbf{3.94} & \multicolumn{1}{>{\columncolor{Cerulean!8}[\tabcolsep][0pt]}c@{}}{\textbf{17.0}} \\
\bottomrule
\end{tabular}
\end{table}

\begin{table}[p]
\centering
\caption{\small
\textbf{Detailed long-horizon editing results on EdiVal-20.}
We report per-turn IF, cumulative IF ($k=2$), background LPIPS and SSIM, image quality (DRS), and joint success at T5, T10, T15, and T20 across four backbones.
Background metrics are computed outside the union of edit bounding boxes up to each turn. Joint success is the percentage of trajectories satisfying both the editing instruction and background LPIPS $\leq 0.2$ at each evaluated turn.
Bold indicates the best result within each backbone for each metric and turn.
}
\label{tab:edival20_long_suppl_all}
\label{tab:edival20_long_suppl_if}
\label{tab:edival20_long_suppl_preservation}
\label{tab:edival20_long_suppl_quality}
\label{tab:edival20_long_suppl_joint}
\setlength{\tabcolsep}{9pt}
\renewcommand{\arraystretch}{0.89}
\setlength{\arrayrulewidth}{0.3pt}
\small
\begin{tabular}{@{}llcccc|cccc@{}}
\toprule
\multirow{2}{*}{Backbone} & \multirow{2}{*}{Model} & \multicolumn{4}{c|}{Per-turn IF (\%) $\uparrow$} & \multicolumn{4}{c}{Cum. IF ($k=2$) (\%) $\uparrow$} \\
\cmidrule(lr){3-6}\cmidrule(lr){7-10}
 & & T5 & T10 & T15 & T20 & T5 & T10 & T15 & T20 \\
\midrule
 & Base & 49.2 & 52.0 & 47.6 & 46.8 & 52.8 & 10.7 & 1.2 & 0.0 \\
\multirow{-2}{*}{FLUX.3} & \cellcolor{Cerulean!8}+\ourmethod{} & \cellcolor{Cerulean!8}\textbf{80.2} & \cellcolor{Cerulean!8}\textbf{81.3} & \cellcolor{Cerulean!8}\textbf{78.6} & \cellcolor{Cerulean!8}\textbf{79.4} & \cellcolor{Cerulean!8}\textbf{94.0} & \cellcolor{Cerulean!8}\textbf{69.0} & \cellcolor{Cerulean!8}\textbf{36.9} & \multicolumn{1}{>{\columncolor{Cerulean!8}[\tabcolsep][0pt]}c@{}}{\textbf{19.4}} \\
\midrule
 & Base & 72.2 & 73.4 & 67.9 & \textbf{69.8} & 81.7 & 46.4 & 17.5 & 7.5 \\
 & +Emu Edit (thr.) & 52.0 & 41.3 & 39.7 & 36.5 & 72.2 & 15.9 & 2.8 & 0.0 \\
 & +VAE-LFA & 71.0 & 72.2 & \textbf{71.0} & 67.5 & 84.1 & 45.2 & \textbf{23.8} & 8.7 \\
 & +FreqEdit & 69.0 & 70.6 & 64.3 & 63.1 & 78.2 & 31.3 & 11.1 & 3.6 \\
 & +MT-OPSD & 73.0 & 71.0 & 65.5 & 66.7 & 82.9 & 41.3 & 17.5 & 7.5 \\
 & +TailSteer & 73.8 & \textbf{73.8} & 69.0 & 67.9 & 84.5 & 41.3 & 19.4 & 8.3 \\
\multirow{-7}{*}{FLUX.2} & \cellcolor{Cerulean!8}+\ourmethod{} & \cellcolor{Cerulean!8}\textbf{76.6} & \cellcolor{Cerulean!8}\textbf{73.8} & \cellcolor{Cerulean!8}68.3 & \cellcolor{Cerulean!8}69.4 & \cellcolor{Cerulean!8}\textbf{88.1} & \cellcolor{Cerulean!8}\textbf{48.8} & \cellcolor{Cerulean!8}23.0 & \multicolumn{1}{>{\columncolor{Cerulean!8}[\tabcolsep][0pt]}c@{}}{\textbf{11.5}} \\
\midrule
 & Base & 83.3 & 84.1 & \textbf{83.3} & 81.7 & 94.8 & 67.1 & 51.2 & 32.1 \\
\multirow{-2}{*}{Qwen-Image-Edit-2511} & \cellcolor{Cerulean!8}+\ourmethod{} & \cellcolor{Cerulean!8}\textbf{84.1} & \cellcolor{Cerulean!8}\textbf{88.1} & \cellcolor{Cerulean!8}82.1 & \cellcolor{Cerulean!8}\textbf{85.3} & \cellcolor{Cerulean!8}\textbf{95.2} & \cellcolor{Cerulean!8}\textbf{75.0} & \cellcolor{Cerulean!8}\textbf{52.0} & \multicolumn{1}{>{\columncolor{Cerulean!8}[\tabcolsep][0pt]}c@{}}{\textbf{36.9}} \\
\midrule
 & Base & 65.9 & 64.7 & 62.3 & 61.9 & 78.6 & 30.6 & 11.1 & 3.2 \\
 & +TailSteer & 64.7 & 64.7 & 62.3 & 60.7 & 77.8 & 31.3 & 8.7 & 1.2 \\
\multirow{-3}{*}{Qwen-Image-2.1} & \cellcolor{Cerulean!8}+\ourmethod{} & \cellcolor{Cerulean!8}\textbf{72.6} & \cellcolor{Cerulean!8}\textbf{77.4} & \cellcolor{Cerulean!8}\textbf{66.7} & \cellcolor{Cerulean!8}\textbf{69.0} & \cellcolor{Cerulean!8}\textbf{86.9} & \cellcolor{Cerulean!8}\textbf{49.6} & \cellcolor{Cerulean!8}\textbf{22.6} & \multicolumn{1}{>{\columncolor{Cerulean!8}[\tabcolsep][0pt]}c@{}}{\textbf{9.5}} \\
\bottomrule
\addlinespace[6pt]
\toprule
\multirow{2}{*}{Backbone} & \multirow{2}{*}{Model} & \multicolumn{4}{c|}{Background LPIPS $\downarrow$} & \multicolumn{4}{c}{Background SSIM $\uparrow$} \\
\cmidrule(lr){3-6}\cmidrule(lr){7-10}
 & & T5 & T10 & T15 & T20 & T5 & T10 & T15 & T20 \\
\midrule
 & Base & 0.112 & 0.206 & 0.312 & 0.423 & 0.924 & 0.885 & 0.846 & 0.806 \\
\multirow{-2}{*}{FLUX.3} & \cellcolor{Cerulean!8}+\ourmethod{} & \cellcolor{Cerulean!8}\textbf{0.102} & \cellcolor{Cerulean!8}\textbf{0.149} & \cellcolor{Cerulean!8}\textbf{0.183} & \cellcolor{Cerulean!8}\textbf{0.223} & \cellcolor{Cerulean!8}\textbf{0.939} & \cellcolor{Cerulean!8}\textbf{0.925} & \cellcolor{Cerulean!8}\textbf{0.914} & \multicolumn{1}{>{\columncolor{Cerulean!8}[\tabcolsep][0pt]}c@{}}{\textbf{0.905}} \\
\midrule
 & Base & 0.275 & 0.497 & 0.661 & 0.762 & 0.780 & 0.692 & 0.635 & 0.606 \\
 & +Emu Edit (thr.) & 0.177 & 0.280 & 0.338 & 0.395 & 0.892 & 0.858 & 0.841 & 0.829 \\
 & +VAE-LFA & 0.227 & 0.381 & 0.483 & 0.560 & 0.811 & 0.755 & 0.731 & 0.722 \\
 & +FreqEdit & 0.273 & 0.402 & 0.499 & 0.570 & 0.742 & 0.718 & 0.707 & 0.706 \\
 & +MT-OPSD & 0.257 & 0.411 & 0.518 & 0.585 & 0.850 & 0.805 & 0.783 & 0.775 \\
 & +TailSteer & 0.194 & 0.354 & 0.470 & 0.561 & 0.847 & 0.797 & 0.764 & 0.746 \\
\multirow{-7}{*}{FLUX.2} & \cellcolor{Cerulean!8}+\ourmethod{} & \cellcolor{Cerulean!8}\textbf{0.070} & \cellcolor{Cerulean!8}\textbf{0.097} & \cellcolor{Cerulean!8}\textbf{0.122} & \cellcolor{Cerulean!8}\textbf{0.140} & \cellcolor{Cerulean!8}\textbf{0.955} & \cellcolor{Cerulean!8}\textbf{0.951} & \cellcolor{Cerulean!8}\textbf{0.945} & \multicolumn{1}{>{\columncolor{Cerulean!8}[\tabcolsep][0pt]}c@{}}{\textbf{0.942}} \\
\midrule
 & Base & 0.283 & 0.390 & 0.467 & 0.529 & 0.798 & 0.778 & 0.763 & 0.755 \\
\multirow{-2}{*}{Qwen-Image-Edit-2511} & \cellcolor{Cerulean!8}+\ourmethod{} & \cellcolor{Cerulean!8}\textbf{0.230} & \cellcolor{Cerulean!8}\textbf{0.314} & \cellcolor{Cerulean!8}\textbf{0.384} & \cellcolor{Cerulean!8}\textbf{0.452} & \cellcolor{Cerulean!8}\textbf{0.857} & \cellcolor{Cerulean!8}\textbf{0.831} & \cellcolor{Cerulean!8}\textbf{0.804} & \multicolumn{1}{>{\columncolor{Cerulean!8}[\tabcolsep][0pt]}c@{}}{\textbf{0.781}} \\
\midrule
 & Base & 0.244 & 0.363 & 0.458 & 0.528 & 0.784 & 0.735 & 0.710 & 0.696 \\
 & +TailSteer & 0.209 & 0.320 & 0.408 & 0.475 & 0.822 & 0.774 & 0.746 & 0.730 \\
\multirow{-3}{*}{Qwen-Image-2.1} & \cellcolor{Cerulean!8}+\ourmethod{} & \cellcolor{Cerulean!8}\textbf{0.203} & \cellcolor{Cerulean!8}\textbf{0.275} & \cellcolor{Cerulean!8}\textbf{0.317} & \cellcolor{Cerulean!8}\textbf{0.360} & \cellcolor{Cerulean!8}\textbf{0.876} & \cellcolor{Cerulean!8}\textbf{0.861} & \cellcolor{Cerulean!8}\textbf{0.854} & \multicolumn{1}{>{\columncolor{Cerulean!8}[\tabcolsep][0pt]}c@{}}{\textbf{0.848}} \\
\bottomrule
\addlinespace[6pt]
\toprule
\multirow{2}{*}{Backbone} & \multirow{2}{*}{Model} & \multicolumn{4}{c|}{DRS $\uparrow$} & \multicolumn{4}{c}{Joint (\%) $\uparrow$} \\
\cmidrule(lr){3-6}\cmidrule(lr){7-10}
 & & T5 & T10 & T15 & T20 & T5 & T10 & T15 & T20 \\
\midrule
 & Base & 4.21 & 4.07 & 3.76 & 3.33 & 42.7 & 29.8 & 8.1 & 4.4 \\
\multirow{-2}{*}{FLUX.3} & \cellcolor{Cerulean!8}+\ourmethod{} & \cellcolor{Cerulean!8}\textbf{4.28} & \cellcolor{Cerulean!8}\textbf{4.26} & \cellcolor{Cerulean!8}\textbf{4.20} & \cellcolor{Cerulean!8}\textbf{4.16} & \cellcolor{Cerulean!8}\textbf{67.9} & \cellcolor{Cerulean!8}\textbf{62.0} & \cellcolor{Cerulean!8}\textbf{49.1} & \multicolumn{1}{>{\columncolor{Cerulean!8}[\tabcolsep][0pt]}c@{}}{\textbf{43.2}} \\
\midrule
 & Base & 4.08 & 3.44 & 3.04 & 2.87 & 21.1 & 2.5 & 0.9 & 0.4 \\
 & +Emu Edit (thr.) & 4.19 & 3.87 & 3.53 & 3.27 & 32.5 & 15.3 & 9.8 & 7.0 \\
 & +VAE-LFA & 4.09 & 3.58 & 3.22 & 3.02 & 28.0 & 2.9 & 1.3 & 1.3 \\
 & +FreqEdit & 4.26 & 4.13 & 3.92 & 3.78 & 20.7 & 6.6 & 2.1 & 1.3 \\
 & +MT-OPSD & 4.04 & 3.64 & 3.34 & 3.22 & 22.0 & 5.0 & 2.6 & 1.7 \\
 & +TailSteer & 4.24 & 4.07 & 3.78 & 3.51 & 48.4 & 10.7 & 3.4 & 2.6 \\
\multirow{-7}{*}{FLUX.2} & \cellcolor{Cerulean!8}+\ourmethod{} & \cellcolor{Cerulean!8}\textbf{4.31} & \cellcolor{Cerulean!8}\textbf{4.29} & \cellcolor{Cerulean!8}\textbf{4.28} & \cellcolor{Cerulean!8}\textbf{4.24} & \cellcolor{Cerulean!8}\textbf{70.3} & \cellcolor{Cerulean!8}\textbf{62.8} & \cellcolor{Cerulean!8}\textbf{55.1} & \multicolumn{1}{>{\columncolor{Cerulean!8}[\tabcolsep][0pt]}c@{}}{\textbf{52.8}} \\
\midrule
 & Base & 4.21 & 4.06 & 3.85 & 3.68 & 27.2 & 9.9 & 3.8 & 1.3 \\
\multirow{-2}{*}{Qwen-Image-Edit-2511} & \cellcolor{Cerulean!8}+\ourmethod{} & \cellcolor{Cerulean!8}\textbf{4.26} & \cellcolor{Cerulean!8}\textbf{4.18} & \cellcolor{Cerulean!8}\textbf{4.05} & \cellcolor{Cerulean!8}\textbf{3.97} & \cellcolor{Cerulean!8}\textbf{41.5} & \cellcolor{Cerulean!8}\textbf{26.4} & \cellcolor{Cerulean!8}\textbf{15.4} & \multicolumn{1}{>{\columncolor{Cerulean!8}[\tabcolsep][0pt]}c@{}}{\textbf{9.6}} \\
\midrule
 & Base & 4.13 & 4.05 & 3.90 & 3.80 & 22.8 & 5.0 & 0.9 & 0.9 \\
 & +TailSteer & 4.25 & 4.18 & 4.06 & 3.91 & \textbf{35.8} & 10.3 & 3.0 & 2.2 \\
\multirow{-3}{*}{Qwen-Image-2.1} & \cellcolor{Cerulean!8}+\ourmethod{} & \cellcolor{Cerulean!8}\textbf{4.28} & \cellcolor{Cerulean!8}\textbf{4.22} & \cellcolor{Cerulean!8}\textbf{4.10} & \cellcolor{Cerulean!8}\textbf{3.94} & \cellcolor{Cerulean!8}34.6 & \cellcolor{Cerulean!8}\textbf{30.2} & \cellcolor{Cerulean!8}\textbf{18.4} & \multicolumn{1}{>{\columncolor{Cerulean!8}[\tabcolsep][0pt]}c@{}}{\textbf{17.0}} \\
\bottomrule
\end{tabular}
\end{table}

%% file: tab_latex/results_edival_official.tex
\begin{table}[htbp]
\centering
\caption{\small
\textbf{EdiVal-Bench results with the Qwen2.5-VL-7B-Instruct evaluator~\cite{bai2025qwen25vl}.}
We report instruction following (IF), content consistency (CC), and overall performance (Overall).
All scores are percentages.
$^\dagger$ indicates closed-source models whose scores are taken from EdiVal-Bench~\cite{chen2025edival}, based on the available subsets of released outputs (Sec.~\ref{sec:suppl_impl_evaluation}).
Bold indicates the best Overall score within each setting.
}
\label{tab:edival_main_suppl}

\scriptsize
\setlength{\tabcolsep}{2pt}
\renewcommand{\arraystretch}{1.03}

\resizebox{0.6\columnwidth}{!}{%
\begin{tabular}{@{}lccc@{}}
\toprule
Model & IF (T1/T2/T3) $\uparrow$
      & CC (T1/T2/T3) $\uparrow$
      & Overall $\uparrow$ \\
\midrule
\multicolumn{4}{@{}l}{\textit{Closed-Source Models}} \\

\rowcolor{black!6}
GPT Image 1.5~\cite{openai2025gptimage15}$^\dagger$
& 75.2/55.9/40.1 & 94.5/91.2/88.5 & 71.8 \\

\rowcolor{black!6}
Seedream 4.0~\cite{chen2025seedream4}$^\dagger$
& 75.9/55.6/41.6 & 92.5/88.0/85.9 & 71.2 \\

\rowcolor{black!6}
FLUX.2-max~\cite{bfl2025flux2}$^\dagger$
& 75.5/55.3/39.4 & 92.9/88.3/85.8 & 70.6 \\

\rowcolor{black!6}
Nano Banana 2~\cite{google2026nanobanana2}$^\dagger$
& 73.9/54.2/38.6 & 93.5/90.5/88.6 & 70.5 \\

\rowcolor{black!6}
Nano Banana~\cite{google2025nanobanana}$^\dagger$
& 70.7/50.7/35.4 & 93.9/90.5/89.5 & 68.5 \\

\rowcolor{black!6}
FLUX.1 Kontext-max~\cite{labs2025fluxkontext}$^\dagger$
& 69.5/46.9/31.8 & 93.9/90.9/88.4 & 66.4 \\

\rowcolor{black!6}
GPT Image 1~\cite{openai2025gptimage}$^\dagger$
& 73.1/54.9/38.4 & 81.0/77.8/75.5 & 65.4 \\

\rowcolor{black!6}
Gemini 2.0 Flash~\cite{google2025gemini2flashimage}$^\dagger$
& 68.1/46.0/28.4 & 90.6/85.1/80.9 & 63.0 \\

\midrule
\multicolumn{4}{@{}l}{\textit{Open-Source Models}} \\

InstructPix2Pix~\cite{brooks2023instructpix2pix}
& 37.4/10.7/2.8 & 76.9/68.4/60.3 & 31.2 \\

MagicBrush~\cite{zhang2023magicbrush}
& 42.3/15.7/4.9 & 87.0/81.3/76.9 & 38.6 \\

UltraEdit~\cite{zhao2024ultraedit}
& 51.4/17.7/6.4 & 86.8/84.5/82.4 & 42.8 \\

OmniGen~\cite{xiao2024omnigen}
& 54.7/24.5/10.7 & 93.0/88.4/83.9 & 49.3 \\

AnyEdit~\cite{yu2025anyedit}
& 41.1/16.3/7.2 & 86.4/78.9/70.1 & 39.3 \\

Step1X-Edit~\cite{liu2025step1xedit}
& 61.9/35.0/17.8 & 92.8/88.5/85.2 & 56.8 \\

FLUX.1 Kontext-dev~\cite{labs2025fluxkontext}
& 60.0/32.7/16.6 & 95.3/92.2/90.2 & 56.4 \\

VINCIE~\cite{qu2026vincie}
& 54.9/25.9/13.3 & 86.1/81.2/78.3 & 48.9 \\

MT Forcing~\cite{chen2026mtforcing}
& 74.3/53.1/36.7 & 90.8/88.3/87.7 & 69.1 \\

Qwen-Image-Edit~\cite{qwen2025imageedit}
& 72.9/44.1/22.6 & 84.2/80.5/78.0 & 59.9 \\

\addlinespace[2pt]
\rowcolor{RedOrange!6}
Qwen-Image-Edit-2511~\cite{qwen2025imageedit2511}
& 76.2/54.5/37.4 & 94.1/89.8/87.1 & 70.6 \\

\rowcolor{RedOrange!18}
\quad + \ourmethod{} (Ours)
& 77.3/57.3/41.8 & 93.4/90.1/89.1
& \textbf{72.6} \\

\addlinespace[2pt]
\rowcolor{Goldenrod!6}
FLUX.2 Klein 9B~\cite{bfl2025flux2}
& 69.6/47.2/31.1 & 93.7/89.0/85.5 & 65.7 \\

\rowcolor{Goldenrod!6}
\quad + MT-OPSD~\cite{zhao2026mtopsd}
& 71.0/47.0/31.3 & 94.0/89.8/86.6 & 66.2 \\

\rowcolor{Goldenrod!6}
\quad + VAE-LFA~\cite{wang2026vaelfa}
& 70.1/48.1/31.6 & 93.7/89.5/86.1 & 66.3 \\

\rowcolor{Goldenrod!6}
\quad + Emu Edit (thresholding)~\cite{sheynin2024emuedit}
& 69.9/44.9/26.4 & 94.3/90.6/88.0 & 64.4 \\

\rowcolor{Goldenrod!6}
\quad + FreqEdit~\cite{liao2026freqedit}
& 65.4/40.9/26.0 & 94.1/90.2/87.9 & 62.3 \\

\rowcolor{Goldenrod!6}
\quad + TailSteer~\cite{li2026tailsteer}
& 70.5/46.5/30.4 & 94.2/90.0/87.3 & 65.9 \\

\rowcolor{Goldenrod!18}
\quad + \ourmethod{} (Ours)
& 69.8/45.6/30.8 & 95.4/93.2/91.8
& \textbf{66.7} \\

\addlinespace[2pt]
\rowcolor{JungleGreen!6}
Qwen-Image-2.1~\cite{qwen2026qwenimage21}
& 65.7/41.6/25.9 & 96.4/93.5/91.3 & 63.5 \\

\rowcolor{JungleGreen!6}
\quad + TailSteer~\cite{li2026tailsteer}
& 65.4/42.0/25.3 & 97.0/94.2/92.3 & 63.6 \\

\rowcolor{JungleGreen!18}
\quad + \ourmethod{} (Ours)
& 74.0/51.2/32.2 & 94.6/90.1/88.1
& \textbf{68.3} \\

\addlinespace[2pt]
\rowcolor{Cerulean!6}
FLUX.3 Klein Base~\cite{bfl2026flux3klein}
& 60.0/34.6/20.6 & 96.2/94.3/92.4 & 58.9 \\

\rowcolor{Cerulean!6}
\quad + Self-rollout
& 67.3/44.8/29.4 & 95.1/90.9/87.5 & 64.8 \\

\rowcolor{Cerulean!6}
\quad + SFT
& 72.2/49.5/33.4 & 94.7/91.4/88.9 & 68.1 \\

\rowcolor{Cerulean!18}
\quad + \ourmethod{} (Ours)
& 72.9/50.3/34.6 & 94.3/91.0/89.2
& \textbf{68.7} \\

\rowcolor{Cerulean!6}
\quad + Upsampler
& 72.4/49.8/35.8 & 95.2/92.0/89.9 & 69.2 \\

\rowcolor{Cerulean!18}
\quad + \ourmethod{} (Ours) + Upsampler
& 75.7/55.8/41.4
& 94.5/91.1/88.6
& \textbf{72.2} \\

\bottomrule
\end{tabular}%
}\vspace{-0.05in}
\end{table}

%% file: tab_latex/results_single_turn.tex
\begin{table}[ht]
\centering
\caption{\small \textbf{Single-turn editing on GEdit-Bench-EN~\cite{liu2025step1xedit}.} Semantic consistency (SC), perceptual quality (PQ), and overall score (O) from the official Qwen2.5-VL-72B-Instruct~\cite{bai2025qwen25vl} evaluator. Bold: best O within each backbone.} 
\label{tab:single_turn_gedit}

\scriptsize
\setlength{\tabcolsep}{2pt}
\renewcommand{\arraystretch}{1.04}

\resizebox{0.35\columnwidth}{!}{%
\begin{tabular}{lccc}
\toprule
Model & SC $\uparrow$ & PQ $\uparrow$ & O $\uparrow$ \\
\midrule

\rowcolor{RedOrange!6}
Qwen-Image-Edit-2511~\cite{qwen2025imageedit2511}
& 7.20 & 7.58 & 6.94 \\

\rowcolor{RedOrange!18}
\quad + \ourmethod{} (Ours)
& 7.72 & 7.54 & \textbf{7.39} \\

\addlinespace[2pt]
\rowcolor{Goldenrod!6}
FLUX.2 Klein 9B~\cite{bfl2025flux2}
& 7.59 & 7.51 & 7.32 \\

\rowcolor{Goldenrod!6}
\quad + MT-OPSD~\cite{zhao2026mtopsd}
& 7.70 & 7.53 & 7.44 \\

\rowcolor{Goldenrod!6}
\quad + Emu Edit (thresholding)~\cite{sheynin2024emuedit}
& 7.57 & 7.30 & 7.19 \\

\rowcolor{Goldenrod!6}
\quad + FreqEdit~\cite{liao2026freqedit}
& 7.35 & 7.45 & 7.06 \\

\rowcolor{Goldenrod!6}
\quad + TailSteer~\cite{li2026tailsteer}
& 7.18 & 7.53 & 6.95 \\

\rowcolor{Goldenrod!18}
\quad + \ourmethod{} (Ours)
& 7.78 & 7.47 & \textbf{7.47} \\

\addlinespace[2pt]
\rowcolor{JungleGreen!6}
Qwen-Image-2.1~\cite{qwen2026qwenimage21}
& 6.15 & 7.65 & 5.93 \\

\rowcolor{JungleGreen!18}
\quad + \ourmethod{} (Ours)
& 7.44 & 7.46 & \textbf{7.14} \\

\addlinespace[2pt]
\rowcolor{Cerulean!6}
FLUX.3 Klein Base~\cite{bfl2026flux3klein}
& 8.06 & 7.59 & 7.75 \\

\rowcolor{Cerulean!18}
\quad + \ourmethod{} (Ours)
& 8.13 & 7.62 & \textbf{7.83} \\

\bottomrule
\end{tabular}%
}
\end{table}

%% file: tab_latex/results_no_op_suppl.tex
\begin{table}[!htbp]
\centering
\caption{\small
\textbf{No-op drift over 100 turns.}
Comparison of \ourmethod{} with existing methods on FLUX.3 Klein Base~\cite{bfl2026flux3klein} and FLUX.2 Klein 9B~\cite{bfl2025flux2}.
We report median PSNR, SSIM, and LPIPS against the source image at turns 20, 50, and 100.
Bold indicates the best result within each backbone for each metric and turn.
}
\label{tab:no_op_100}
\small
\setlength{\tabcolsep}{5pt}
\setlength{\arrayrulewidth}{0.3pt}
\renewcommand{\arraystretch}{1.09}
\begin{tabular}{@{}llccc|ccc|ccc@{}}
\toprule
\multirow{2}{*}{Backbone} &
\multirow{2}{*}{Model} &
\multicolumn{3}{c|}{PSNR $\uparrow$} &
\multicolumn{3}{c|}{SSIM $\uparrow$} &
\multicolumn{3}{c}{LPIPS $\downarrow$} \\
\cmidrule(lr){3-5}
\cmidrule(lr){6-8}
\cmidrule(lr){9-11}
 & & T20 & T50 & T100
     & T20 & T50 & T100
     & T20 & T50 & T100 \\
\midrule
 & Base
 & 18.61 & 9.72 & 7.32
 & 0.699 & 0.293 & 0.066
 & 0.315 & 0.790 & 0.935 \\
 & +SFT
 & 18.82 & 10.64 & 13.85
 & 0.777 & 0.425 & 0.530
 & 0.229 & 0.762 & 0.574 \\
\multirow{-3}{*}{FLUX.3} & \cellcolor{Cerulean!8}+\ourmethod{} (Ours)
 & \cellcolor{Cerulean!8}\textbf{35.90} & \cellcolor{Cerulean!8}\textbf{33.38} & \cellcolor{Cerulean!8}\textbf{29.81}
 & \cellcolor{Cerulean!8}\textbf{0.969} & \cellcolor{Cerulean!8}\textbf{0.960} & \cellcolor{Cerulean!8}\textbf{0.947}
 & \cellcolor{Cerulean!8}\textbf{0.011} & \cellcolor{Cerulean!8}\textbf{0.017} & \multicolumn{1}{>{\columncolor{Cerulean!8}[\tabcolsep][0pt]}c@{}}{\textbf{0.024}} \\
\addlinespace[3pt]
\midrule
 & Base
 & 12.67 & 9.10 & 8.05
 & 0.226 & 0.042 & 0.039
 & 0.732 & 1.130 & 0.916 \\
 & +Emu Edit (thr.)
 & 20.89 & 18.69 & 17.82
 & 0.897 & 0.864 & 0.857
 & 0.165 & 0.197 & 0.212 \\
 & +VAE-LFA
 & 15.54 & 12.22 & 10.73
 & 0.493 & 0.298 & 0.171
 & 0.532 & 0.772 & 0.869 \\
 & +FreqEdit
 & 11.58 & 8.48 & 7.35
 & 0.466 & 0.372 & 0.330
 & 0.577 & 0.763 & 0.835 \\
 & +MT-OPSD
 & 13.59 & 9.10 & 7.62
 & 0.415 & 0.099 & 0.042
 & 0.658 & 0.827 & 0.902 \\
 & +TailSteer
 & 16.51 & 10.77 & 7.67
 & 0.603 & 0.274 & 0.076
 & 0.468 & 0.805 & 0.960 \\
\multirow{-7}{*}{FLUX.2} & \cellcolor{Cerulean!8}+\ourmethod{} (Ours)
 & \cellcolor{Cerulean!8}\textbf{35.19} & \cellcolor{Cerulean!8}\textbf{35.53} & \cellcolor{Cerulean!8}\textbf{34.23}
 & \cellcolor{Cerulean!8}\textbf{0.974} & \cellcolor{Cerulean!8}\textbf{0.973} & \cellcolor{Cerulean!8}\textbf{0.971}
 & \cellcolor{Cerulean!8}\textbf{0.011} & \cellcolor{Cerulean!8}\textbf{0.010} & \multicolumn{1}{>{\columncolor{Cerulean!8}[\tabcolsep][0pt]}c@{}}{\textbf{0.011}} \\
\bottomrule
\end{tabular}
\end{table}

%% file: fig_latex/results_no_op_suppl.tex
\begin{figure}[t]
    \centering
    \includegraphics[width=\linewidth,height=0.89\textheight,keepaspectratio]{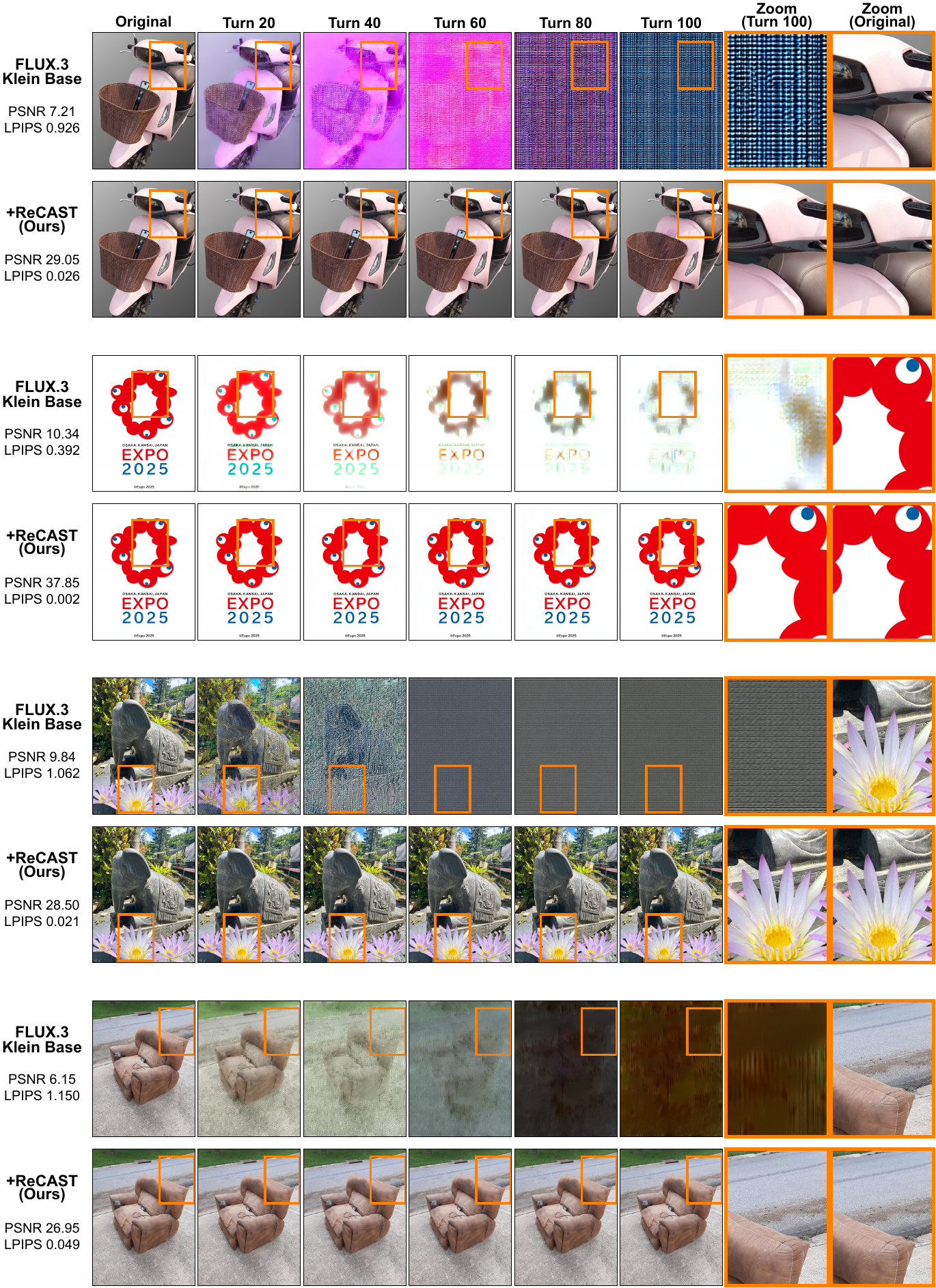}
    \caption{\small
    \textbf{Visual consistency over 100 consecutive no-op editing turns.}
    Four qualitative examples comparing pretrained FLUX.3 Klein Base and \ourmethod{}.
    Each generated output is fed into the next turn with the instruction ``Keep the image unchanged.''
    While the pretrained model accumulates color shifts, texture degradation, and structural distortions, \ourmethod{} preserves the original appearance across 100 turns.
    \textcolor{orange}{Orange boxes} indicate regions enlarged on the right.
    PSNR and LPIPS are measured against the original image at turn 100.
    }
    \label{fig:no_op_qualitative_suppl}
\end{figure}

%% file: tab_latex/mse_flux3.tex
\begin{table}[ht]
\centering
\caption{\small
\textbf{Results on MSE-Bench~\cite{qu2026vincie}.}
Cumulative success rates (reported as fractions) over 100 five-turn trajectories, evaluated using {GPT-4o}.
A trajectory is counted as successful at turn $t$ only if all turns up to $t$ succeed.
Bold indicates the best result at each turn.
} 
\label{tab:mse_flux3}
\small
\setlength{\tabcolsep}{6pt}
\renewcommand{\arraystretch}{0.9}
\small
\begin{tabular}{@{}lccccc@{}}
\toprule
Model & T1 & T2 & T3 & T4 & T5 \\
\midrule
FLUX.3 Klein Base & {0.85} & {0.76} & {0.70} & {0.65} & {0.53} \\
\multicolumn{1}{@{}>{\columncolor{Cerulean!8}[0pt][\tabcolsep]}l}{+ \ourmethod{} (Ours)} & \cellcolor{Cerulean!8}{\textbf{0.96}} & \cellcolor{Cerulean!8}{\textbf{0.93}} & \cellcolor{Cerulean!8}{\textbf{0.89}} & \cellcolor{Cerulean!8}{\textbf{0.87}} & \multicolumn{1}{>{\columncolor{Cerulean!8}[\tabcolsep][0pt]}c@{}}{{\textbf{0.79}}} \\
\bottomrule
\end{tabular}
\end{table}

%% file: sec/7_analysis.tex
\section{Additional Analysis}
\label{sec:suppl_analysis}

\subsection{Effect of Training Data}

We investigate the impact of training data by comparing \ourmethod{} trained on Pico-Banana-400K~\cite{qian2025picobanana} and our high-fidelity editing trajectories, keeping all other training settings fixed.
On EdiVal-Bench~\cite{chen2025edival} (Tab.~\ref{tab:training_data_edival}), our dataset achieves a higher Overall score (68.7\% vs. 63.6\%), with substantially better content consistency at T3 (89.2\% vs. 77.3\%).
The gains are more pronounced on EdiVal-20 (Tab.~\ref{tab:training_data_edival20}).
At T20, training on our dataset improves per-turn IF from 72.6\% to 79.4\% and cumulative IF from 10.7\% to 19.4\%, while reducing background LPIPS from 0.642 to 0.223.
Joint success also increases from 1.7\% to 43.2\%.
Notably, training on Pico-Banana-400K increases background drift beyond the pretrained Base (0.642 vs. 0.423), despite improving instruction following.
As illustrated in Fig.~\ref{fig:picobanana_preservation} of the main paper, its reference edits can introduce unintended content changes, potentially contributing to accumulated drift.
These results highlight the importance of high-fidelity reference supervision for long-horizon editing consistency.
\input{tab_latex/pico_edival}

\input{tab_latex/pico_edival_20}

\FloatBarrier

\subsection{Effect of Original Image Conditioning}

We provide the complete results of the original image conditioning ablation presented in Sec.~\ref{sec:analysis}.
We fine-tune a variant of \ourmethod{} conditioned only on the previous edited image while retaining the same sequential resampling strategy.
As shown in Tab.~\ref{tab:original_conditioning}, including the original image consistently improves instruction following, background preservation, and image quality across all evaluated turns.
At T20, cumulative IF increases from 15.1\% to 19.4\%, and joint success increases from 7.9\% to 43.2\%.
These results demonstrate the benefit of original image conditioning for sequential resampling.

\input{tab_latex/original_conditioning}

\FloatBarrier

\subsection{Effect of Sequential Resampling}

\noindent\textbf{Effect of Sequential History Resampling.}
We investigate the importance of sequentially resampling the editing history.
In \ourmethod{}, all preceding reference states $z_1,\ldots,z_{t-1}$ are resampled recursively, with each subsequent state conditioned on the previously resampled output.
We compare this with single-state resampling, which resamples only the immediately preceding reference latent $z_{t-1}$ conditioned on the clean reference state $z_{t-2}$, without recursively resampling earlier states.
As shown in Tab.~\ref{tab:resampling_variants}, \ourmethod{} improves the Overall score from 67.3\% with single-state resampling to 68.7\%.
The improvement becomes more pronounced on EdiVal-20 (Tab.~\ref{tab:resampling_variants_edival20}), where per-turn IF at T20 increases from 75.8\% to 79.4\%, cumulative IF improves from 12.7\% to 19.4\%, and background LPIPS decreases from 0.279 to 0.223.
These results demonstrate the benefit of modeling accumulated generation errors through sequential history resampling. 

\noindent\textbf{Effect of Noise Sampling.}
We examine whether the resampling noise level $\tau$ should be shared across an editing trajectory or sampled independently at each turn.
\ourmethod{} uses a shared $\tau$ across all preceding turns in each resampling sequence.
On EdiVal-Bench (Tab.~\ref{tab:resampling_variants}), both strategies achieve similar Overall scores (68.7\% and 68.6\%, respectively).
On EdiVal-20 (Tab.~\ref{tab:resampling_variants_edival20}), however, shared $\tau$ sampling achieves higher per-turn IF at T20 (79.4\% vs.\ 74.2\%), higher cumulative IF (19.4\% vs.\ 16.3\%), and lower background LPIPS (0.223 vs.\ 0.237).
These results suggest that sharing the noise level across turns becomes more beneficial over longer editing horizons.

\input{tab_latex/resampling_variants}
\input{tab_latex/resampling_variants_edival20} 
\FloatBarrier
\newpage
\subsection{Effect of Resampling Hyperparameters}

\noindent\textbf{Effect of Shift Parameter $s$.} We study the effect of the noise shift parameter $s$ by fine-tuning FLUX.3 Klein Base with $s \in \{0.3, 0.6, 1.0\}$, keeping the training budget and all other settings fixed.
As shown in Tab.~\ref{tab:shift_parameter}, \ourmethod{} is relatively insensitive to the choice of $s$, with all three configurations achieving comparable performance.
Among them, $s=0.6$ achieves strong instruction following while maintaining competitive background preservation.
At T20, $s=0.6$ achieves the highest cumulative IF (19.4\%), compared with 14.3\% and 11.5\% for $s=0.3$ and $s=1.0$, respectively, while maintaining background LPIPS close to the best configuration (0.223 vs. 0.216). Figure~\ref{fig:shift_visualization} visualizes the noisy starting states and resampled history states after ten turns.
Larger values of $s$ introduce stronger perturbations to fine textures, whereas $s=0.3$ produces states closest to the ground truth.
\input{tab_latex/shift_parameter}

\noindent\textbf{Effect of Resampling Steps.} We investigate how the number of Euler resampling steps $N$ affects resampling fidelity and downstream editing performance.
At turn 10, resampling LPIPS decreases from 0.0498 at $N=1$ to 0.0382 at $N=4$, with marginal differences at $N=8$ (0.0364) and $N=30$ (0.0367).
We further fine-tune FLUX.3 Klein Base with $N\!\in\!\{1,2,4,8\}$ under identical training budgets.
As shown in Tab.~\ref{tab:resampling_steps}, $N=4$ achieves the highest per-turn instruction following across all evaluated turns.
At T20, it achieves 79.4\% per-turn IF, 19.4\% cumulative IF, and the lowest background LPIPS (0.223).
Increasing $N$ to 8 provides no further improvement in instruction following and increases background LPIPS to 0.268.

\input{tab_latex/resampling_steps}
\input{fig_latex/noise_visualization}

\FloatBarrier

\subsection{Effect of Latent Caching}

We apply latent caching to pretrained and fine-tuned models whenever applicable, directly passing generated latents between editing turns.
This provides a more natural and efficient setting for continuous multi-turn editing by avoiding repeated VAE~\cite{rombach2022highresolution} decoding and re-encoding.
To assess its effect, we evaluate pretrained FLUX.3 Klein Base and \ourmethod{} with and without latent caching on the 20-turn no-op editing task.
As shown in Tab.~\ref{tab:results_no_op}, removing latent caching increases median T20 LPIPS from 0.315 to 0.568 for the pretrained model and from 0.011 to 0.023 for \ourmethod{}.
Despite this degradation, \ourmethod{} maintains substantially lower visual drift than the pretrained baseline even without latent caching.

\input{tab_latex/results_no_op}
\FloatBarrier

\subsection{{Evaluator Robustness on EdiVal-20}}
\label{sec:suppl_evaluator_robustness}

We further evaluate the robustness of our EdiVal-20 results using two additional VLM evaluators: Qwen2.5-VL-7B-Instruct and Qwen2.5-VL-72B-Instruct~\cite{bai2025qwen25vl}. As shown in Tab.~\ref{tab:evaluator_robustness}, \ourmethod{} consistently improves per-turn instruction following (IF) over the base model across all evaluated turns and all three evaluators.
\input{tab_latex/evaluator_robustness_edival20}

\FloatBarrier

%% file: tab_latex/pico_edival.tex
\begin{table}[htbp]
\centering
\caption{\small
\textbf{Effect of training data on EdiVal-Bench~\cite{chen2025edival}.}
Comparison of \ourmethod{} trained on Pico-Banana-400K~\cite{qian2025picobanana} and our dataset (Ours) using FLUX.3 Klein Base~\cite{bfl2026flux3klein}.
We report instruction following (IF), content consistency (CC), and the overall evaluation score averaged across three turns, using Qwen2.5-VL-7B-Instruct as the evaluator. All scores are percentages.
}
\label{tab:training_data_edival}
\small
\setlength{\tabcolsep}{6pt}
\renewcommand{\arraystretch}{1.}
\begin{tabular}{lccc}
\toprule
Fine-tuning Data & IF (T1/T2/T3) $\uparrow$ & CC (T1/T2/T3) $\uparrow$ & Overall $\uparrow$ \\
\midrule
-- (Base) & 60.0/34.6/20.6 & 96.2/94.3/92.4 & 58.9 \\
Pico-Banana-400K & 67.7/48.1/33.0 & 88.4/82.0/77.3 & 63.6 \\
\cellcolor{Cerulean!8}Ours & \cellcolor{Cerulean!8}72.9/50.3/34.6 & \cellcolor{Cerulean!8}94.3/91.0/89.2 & \cellcolor{Cerulean!8}\textbf{68.7} \\
\bottomrule
\end{tabular}
\end{table}

%% file: tab_latex/pico_edival_20.tex
\begin{table}[htbp]
\centering

\caption{\small
\textbf{Effect of training data on long-horizon editing (EdiVal-20).}
Comparison of \ourmethod{} trained on Pico-Banana-400K~\cite{qian2025picobanana} and our dataset (Ours) using FLUX.3 Klein Base~\cite{bfl2026flux3klein}. We report per-turn instruction following (IF), cumulative IF (Cum.\ IF; at most two failed instructions), background LPIPS/SSIM, image quality (DRS), and joint success (Joint; successful instruction following and background LPIPS $\leq 0.2$).
Results are reported at turns 5, 10, 15, and 20.
Bold indicates the best result for each metric and turn.
} 
\label{tab:training_data_edival20}
\footnotesize
\setlength{\tabcolsep}{6pt}
\renewcommand{\arraystretch}{1.05}
\begin{tabular}{llcccc}
\toprule
Metric & Fine-tuning Data & T5 & T10 & T15 & T20 \\
\midrule
 & -- (Base) & 49.2 & 52.0 & 47.6 & 46.8 \\
 & Pico-Banana-400K & 74.6 & 71.8 & 75.0 & 72.6 \\
\multirow{-3}{*}{Per-turn IF (\%) $\uparrow$} & \cellcolor{Cerulean!8}Ours & \cellcolor{Cerulean!8}\textbf{80.2} & \cellcolor{Cerulean!8}\textbf{81.3} & \cellcolor{Cerulean!8}\textbf{78.6} & \cellcolor{Cerulean!8}\textbf{79.4} \\
\midrule
 & -- (Base) & 52.8 & 10.7 & 1.2 & 0.0 \\
 & Pico-Banana-400K & 91.3 & 51.6 & 24.2 & 10.7 \\
\multirow{-3}{*}{Cum. IF ($k=2$) (\%) $\uparrow$} & \cellcolor{Cerulean!8}Ours & \cellcolor{Cerulean!8}\textbf{94.0} & \cellcolor{Cerulean!8}\textbf{69.0} & \cellcolor{Cerulean!8}\textbf{36.9} & \cellcolor{Cerulean!8}\textbf{19.4} \\
\midrule
 & -- (Base) & 0.112 & 0.206 & 0.312 & 0.423 \\
 & Pico-Banana-400K & 0.349 & 0.486 & 0.589 & 0.642 \\
\multirow{-3}{*}{Background LPIPS $\downarrow$} & \cellcolor{Cerulean!8}Ours & \cellcolor{Cerulean!8}\textbf{0.102} & \cellcolor{Cerulean!8}\textbf{0.149} & \cellcolor{Cerulean!8}\textbf{0.183} & \cellcolor{Cerulean!8}\textbf{0.223} \\
\midrule
 & -- (Base) & 0.924 & 0.885 & 0.846 & 0.806 \\
 & Pico-Banana-400K & 0.743 & 0.739 & 0.723 & 0.735 \\
\multirow{-3}{*}{Background SSIM $\uparrow$} & \cellcolor{Cerulean!8}Ours & \cellcolor{Cerulean!8}\textbf{0.939} & \cellcolor{Cerulean!8}\textbf{0.925} & \cellcolor{Cerulean!8}\textbf{0.914} & \cellcolor{Cerulean!8}\textbf{0.905} \\
\midrule
 & -- (Base) & 4.21 & 4.07 & 3.76 & 3.33 \\
 & Pico-Banana-400K & 4.18 & 3.92 & 3.64 & 3.56 \\
\multirow{-3}{*}{DRS $\uparrow$} & \cellcolor{Cerulean!8}Ours & \cellcolor{Cerulean!8}\textbf{4.28} & \cellcolor{Cerulean!8}\textbf{4.26} & \cellcolor{Cerulean!8}\textbf{4.20} & \cellcolor{Cerulean!8}\textbf{4.16} \\
\midrule
 & -- (Base) & 42.7 & 29.8 & 8.1 & 4.4 \\
 & Pico-Banana-400K & 18.3 & 4.1 & 2.6 & 1.7 \\
\multirow{-3}{*}{Joint (\%) $\uparrow$} & \cellcolor{Cerulean!8}Ours & \cellcolor{Cerulean!8}\textbf{67.9} & \cellcolor{Cerulean!8}\textbf{62.0} & \cellcolor{Cerulean!8}\textbf{49.1} & \cellcolor{Cerulean!8}\textbf{43.2} \\
\bottomrule
\end{tabular}
\end{table}

%% file: tab_latex/original_conditioning.tex
\begin{table}[htbp]
\centering
\caption{\small
\textbf{Effect of original image conditioning on EdiVal-20.}
Comparison between a separately fine-tuned variant conditioned only on the previous edited image (Prev. Only) and \ourmethod{}, which conditions on both the previous and original images (Prev. + Orig.).
We report per-turn instruction following (IF), cumulative IF (at most two failed instructions), background LPIPS/SSIM, image quality (DRS), and joint success (successful instruction following and background LPIPS $\leq 0.2$).
Results are reported at turns 5, 10, 15, and 20.
Bold indicates the best result for each metric and turn.
}

\label{tab:original_conditioning}
\setlength{\tabcolsep}{3pt}
\renewcommand{\arraystretch}{1.05}
\scriptsize
\resizebox{0.5\columnwidth}{!}{%
\begin{tabular}{llcccc}
\toprule
Metric & Conditioning & T5 & T10 & T15 & T20 \\
\midrule
& Prev. Only & 79.0 & 79.0 & 75.0 & 75.0 \\
\multirow{-2}{*}{Per-turn IF (\%) $\uparrow$} & \cellcolor{Cerulean!8}Prev. + Orig. (Ours) & \cellcolor{Cerulean!8}\textbf{80.2} & \cellcolor{Cerulean!8}\textbf{81.3} & \cellcolor{Cerulean!8}\textbf{78.6} & \cellcolor{Cerulean!8}\textbf{79.4} \\
\midrule
& Prev. Only & 89.3 & 65.9 & 35.3 & 15.1 \\
\multirow{-2}{*}{Cum. IF ($k=2$) (\%) $\uparrow$} & \cellcolor{Cerulean!8}Prev. + Orig. (Ours) & \cellcolor{Cerulean!8}\textbf{94.0} & \cellcolor{Cerulean!8}\textbf{69.0} & \cellcolor{Cerulean!8}\textbf{36.9} & \cellcolor{Cerulean!8}\textbf{19.4} \\
\midrule
& Prev. Only & 0.133 & 0.204 & 0.268 & 0.334 \\
\multirow{-2}{*}{Background LPIPS $\downarrow$} & \cellcolor{Cerulean!8}Prev. + Orig. (Ours) & \cellcolor{Cerulean!8}\textbf{0.102} & \cellcolor{Cerulean!8}\textbf{0.149} & \cellcolor{Cerulean!8}\textbf{0.183} & \cellcolor{Cerulean!8}\textbf{0.223} \\
\midrule
& Prev. Only & 0.911 & 0.878 & 0.849 & 0.828 \\
\multirow{-2}{*}{Background SSIM $\uparrow$} & \cellcolor{Cerulean!8}Prev. + Orig. (Ours) & \cellcolor{Cerulean!8}\textbf{0.939} & \cellcolor{Cerulean!8}\textbf{0.925} & \cellcolor{Cerulean!8}\textbf{0.914} & \cellcolor{Cerulean!8}\textbf{0.905} \\
\midrule
& Prev. Only & 4.26 & 4.20 & 4.13 & 4.03 \\
\multirow{-2}{*}{DRS $\uparrow$} & \cellcolor{Cerulean!8}Prev. + Orig. (Ours) & \cellcolor{Cerulean!8}\textbf{4.28} & \cellcolor{Cerulean!8}\textbf{4.26} & \cellcolor{Cerulean!8}\textbf{4.20} & \cellcolor{Cerulean!8}\textbf{4.16} \\
\midrule
& Prev. Only & 63.0 & 46.7 & 21.8 & 7.9 \\
\multirow{-2}{*}{Joint (\%) $\uparrow$} & \cellcolor{Cerulean!8}Prev. + Orig. (Ours) & \cellcolor{Cerulean!8}\textbf{67.9} & \cellcolor{Cerulean!8}\textbf{62.0} & \cellcolor{Cerulean!8}\textbf{49.1} & \cellcolor{Cerulean!8}\textbf{43.2} \\
\bottomrule
\end{tabular}%
}
\end{table}

%% file: tab_latex/resampling_variants.tex
\begin{table}[ht]
\centering
\caption{\small
\textbf{Effect of sequential resampling on EdiVal-Bench~\cite{chen2025edival}.}
Comparison of resampling variants on FLUX.3 Klein Base~\cite{bfl2026flux3klein}, evaluated with Qwen2.5-VL-7B-Instruct~\cite{bai2025qwen25vl}.
Single-state resampling resamples only the immediately preceding reference latent $z_{t-1}$, without recursively resampling earlier states.
Independent $\tau$ sampling uses a separately sampled noise level at each preceding turn, rather than sharing one across the trajectory.
We report instruction following (IF), content consistency (CC), and the overall evaluation score averaged across three turns.
All scores are percentages.
Bold indicates the best Overall score.
} 
\label{tab:resampling_variants}
\small
\setlength{\tabcolsep}{6pt}
\renewcommand{\arraystretch}{1.05}
\begin{tabular}{lccc}
\toprule
Resampling Strategy & IF (T1/T2/T3) $\uparrow$ & CC (T1/T2/T3) $\uparrow$ & Overall $\uparrow$ \\
\midrule
Single-state resampling & 70.5/48.4/31.3 & 95.2/92.4/90.0 & 67.3 \\
Independent $\tau$ sampling & 71.7/50.2/33.9 & 95.1/92.3/90.2 & 68.6 \\
\cellcolor{Cerulean!8}\ourmethod{} (Ours){} & \cellcolor{Cerulean!8}72.9/50.3/34.6 & \cellcolor{Cerulean!8}94.3/91.0/89.2 & \cellcolor{Cerulean!8}\textbf{68.7} \\
\bottomrule
\end{tabular}
\end{table}

%% file: tab_latex/resampling_variants_edival20.tex
\begin{table}[ht]
\centering
\caption{\small
\textbf{Effect of sequential resampling on EdiVal-20.}
Comparison of the resampling variants in Tab.~\ref{tab:resampling_variants} on FLUX.3 Klein Base, evaluated using Qwen3.8-Flash-Next~\cite{qwen3.8flashnext}.
We report per-turn instruction following (IF) at T5/T10/T15/T20. At T20, we additionally report cumulative IF (Cum.\ IF; at most two failures), background LPIPS/SSIM, image quality (DRS), and joint success (Joint; successful instruction following and background LPIPS $\leq 0.2$).
Bold indicates the best result for each metric.
} 
\label{tab:resampling_variants_edival20}
\small
\setlength{\tabcolsep}{5pt}
\renewcommand{\arraystretch}{1.05}
{
\setlength{\tabcolsep}{3.5pt}
\begin{tabular}{lcccccc}
\toprule
Resampling Strategy & IF (T5/T10/T15/T20) (\%) $\uparrow$ & Cum. IF (\%) $\uparrow$ & LPIPS $\downarrow$ & SSIM $\uparrow$ & DRS $\uparrow$ & Joint (\%) $\uparrow$ \\
\midrule
Single-state resampling & 78.2/76.6/73.0/75.8 & 12.7 & 0.279 & 0.875 & 4.12 & 28.4 \\
Independent $\tau$ sampling & 76.2/75.0/73.4/74.2 & 16.3 & 0.237 & 0.898 & \textbf{4.16} & 34.9 \\
\cellcolor{Cerulean!8}\ourmethod{} (Ours){} & \cellcolor{Cerulean!8}\textbf{80.2}/\textbf{81.3}/\textbf{78.6}/\textbf{79.4} & \cellcolor{Cerulean!8}\textbf{19.4} & \cellcolor{Cerulean!8}\textbf{0.223} & \cellcolor{Cerulean!8}\textbf{0.905} & \cellcolor{Cerulean!8}\textbf{4.16} & \cellcolor{Cerulean!8}\textbf{43.2} \\
\bottomrule
\end{tabular}
}
\end{table}

%% file: tab_latex/shift_parameter.tex
\begin{table}[ht]
\centering
\caption{\small
\textbf{Effect of the noise shift parameter $s$ on EdiVal-20.}
Comparison of \ourmethod{} trained with $s \in \{0.3, 0.6, 1.0\}$ on FLUX.3 Klein Base, keeping all other training settings fixed.
We report per-turn instruction following (IF), cumulative IF (Cum.\ IF; at most two failed instructions), background LPIPS/SSIM, image quality (DRS), and joint success (successful instruction following and background LPIPS $\leq 0.2$).
Bold indicates the best result for each metric and turn.
} 
\label{tab:shift_parameter}
\footnotesize
\setlength{\tabcolsep}{6pt}
\renewcommand{\arraystretch}{1.05}
\begin{tabular}{llcccc}
\toprule
Metric & Shift $s$ & T5 & T10 & T15 & T20 \\
\midrule
 & 0.3 & 77.4 & 72.6 & 72.2 & 73.8 \\
\multirow{1}{*}{Per-turn IF (\%) $\uparrow$} & \cellcolor{Cerulean!8}0.6 (Ours) & \cellcolor{Cerulean!8}\textbf{80.2} & \cellcolor{Cerulean!8}\textbf{81.3} & \cellcolor{Cerulean!8}\textbf{78.6} & \cellcolor{Cerulean!8}\textbf{79.4} \\
 & 1.0 & 77.8 & 73.0 & 73.4 & 74.2 \\
\midrule
 & 0.3 & 88.5 & 57.1 & 29.0 & 14.3 \\
\multirow{1}{*}{Cum. IF ($k=2$) (\%) $\uparrow$} & \cellcolor{Cerulean!8}0.6 (Ours) & \cellcolor{Cerulean!8}\textbf{94.0} & \cellcolor{Cerulean!8}\textbf{69.0} & \cellcolor{Cerulean!8}\textbf{36.9} & \cellcolor{Cerulean!8}\textbf{19.4} \\
 & 1.0 & 90.5 & 55.2 & 27.8 & 11.5 \\
\midrule
 & 0.3 & \textbf{0.090} & \textbf{0.138} & \textbf{0.174} & \textbf{0.216} \\
\multirow{1}{*}{Background LPIPS $\downarrow$} & \cellcolor{Cerulean!8}0.6 (Ours) & \cellcolor{Cerulean!8}0.102 & \cellcolor{Cerulean!8}0.149 & \cellcolor{Cerulean!8}0.183 & \cellcolor{Cerulean!8}0.223 \\
 & 1.0 & 0.105 & 0.159 & 0.202 & 0.253 \\
\midrule
 & 0.3 & \textbf{0.943} & \textbf{0.927} & \textbf{0.917} & \textbf{0.907} \\
\multirow{1}{*}{Background SSIM $\uparrow$} & \cellcolor{Cerulean!8}0.6 (Ours) & \cellcolor{Cerulean!8}0.939 & \cellcolor{Cerulean!8}0.925 & \cellcolor{Cerulean!8}0.914 & \cellcolor{Cerulean!8}0.905 \\
 & 1.0 & 0.936 & 0.921 & 0.909 & 0.897 \\
\midrule
 & 0.3 & \textbf{4.28} & 4.25 & 4.19 & \textbf{4.16} \\
\multirow{1}{*}{DRS $\uparrow$} & \cellcolor{Cerulean!8}0.6 (Ours) & \cellcolor{Cerulean!8}\textbf{4.28} & \cellcolor{Cerulean!8}\textbf{4.26} & \cellcolor{Cerulean!8}\textbf{4.20} & \cellcolor{Cerulean!8}\textbf{4.16} \\
 & 1.0 & 4.26 & 4.24 & 4.16 & 4.11 \\
\midrule
 & 0.3 & 67.1 & 56.6 & 48.3 & 38.9 \\
\multirow{1}{*}{Joint (\%) $\uparrow$} & \cellcolor{Cerulean!8}0.6 (Ours) & \cellcolor{Cerulean!8}\textbf{67.9} & \cellcolor{Cerulean!8}\textbf{62.0} & \cellcolor{Cerulean!8}\textbf{49.1} & \cellcolor{Cerulean!8}\textbf{43.2} \\
 & 1.0 & 64.2 & 51.2 & 45.3 & 31.9 \\
\bottomrule
\end{tabular}
\end{table}

%% file: tab_latex/resampling_steps.tex
\begin{table}[ht]
\centering
\caption{\small
\textbf{Effect of the number of Euler resampling steps $N$ on EdiVal-20.}
Comparison of \ourmethod{} trained with $N \in \{1, 2, 4, 8\}$ on FLUX.3 Klein Base, keeping all other training settings fixed.
We report per-turn instruction following (IF), cumulative IF (Cum.\ IF; at most two failed instructions), background LPIPS/SSIM, image quality (DRS), and joint success (successful instruction following and background LPIPS $\leq 0.2$).
Bold indicates the best result for each metric and turn.
} 
\label{tab:resampling_steps}
\footnotesize
\setlength{\tabcolsep}{6pt}
\renewcommand{\arraystretch}{1.05}
\begin{tabular}{llcccc}
\toprule
Metric & Steps $N$ & T5 & T10 & T15 & T20 \\
\midrule
 & 1 & 76.2 & 76.2 & 74.2 & 73.0 \\
 & 2 & 79.0 & 74.2 & 72.2 & 72.6 \\
\multirow{-2}{*}{Per-turn IF (\%) $\uparrow$} & \cellcolor{Cerulean!8}4 (Ours) & \cellcolor{Cerulean!8}\textbf{80.2} & \cellcolor{Cerulean!8}\textbf{81.3} & \cellcolor{Cerulean!8}\textbf{78.6} & \cellcolor{Cerulean!8}\textbf{79.4} \\
 & 8 & 78.6 & 79.8 & 73.8 & 77.8 \\
\midrule
 & 1 & 88.5 & 56.3 & 27.4 & 14.3 \\
 & 2 & 87.7 & 58.7 & 31.3 & 13.1 \\
\multirow{-2}{*}{Cum. IF ($k=2$) (\%) $\uparrow$} & \cellcolor{Cerulean!8}4 (Ours) & \cellcolor{Cerulean!8}\textbf{94.0} & \cellcolor{Cerulean!8}\textbf{69.0} & \cellcolor{Cerulean!8}\textbf{36.9} & \cellcolor{Cerulean!8}\textbf{19.4} \\
 & 8 & 89.7 & 63.1 & 34.5 & \textbf{19.4} \\
\midrule
 & 1 & \textbf{0.092} & \textbf{0.137} & \textbf{0.182} & 0.229 \\
 & 2 & 0.109 & 0.173 & 0.226 & 0.284 \\
\multirow{-2}{*}{Background LPIPS $\downarrow$} & \cellcolor{Cerulean!8}4 (Ours) & \cellcolor{Cerulean!8}0.102 & \cellcolor{Cerulean!8}0.149 & \cellcolor{Cerulean!8}0.183 & \cellcolor{Cerulean!8}\textbf{0.223} \\
 & 8 & 0.094 & 0.149 & 0.203 & 0.268 \\
\midrule
 & 1 & \textbf{0.942} & \textbf{0.925} & 0.911 & 0.898 \\
 & 2 & 0.932 & 0.910 & 0.892 & 0.876 \\
\multirow{-2}{*}{Background SSIM $\uparrow$} & \cellcolor{Cerulean!8}4 (Ours) & \cellcolor{Cerulean!8}0.939 & \cellcolor{Cerulean!8}\textbf{0.925} & \cellcolor{Cerulean!8}\textbf{0.914} & \cellcolor{Cerulean!8}\textbf{0.905} \\
 & 8 & 0.940 & 0.917 & 0.896 & 0.875 \\
\midrule
 & 1 & 4.27 & 4.22 & 4.16 & 4.09 \\
 & 2 & \textbf{4.28} & 4.23 & 4.17 & 4.11 \\
\multirow{-2}{*}{DRS $\uparrow$} & \cellcolor{Cerulean!8}4 (Ours) & \cellcolor{Cerulean!8}\textbf{4.28} & \cellcolor{Cerulean!8}\textbf{4.26} & \cellcolor{Cerulean!8}\textbf{4.20} & \cellcolor{Cerulean!8}\textbf{4.16} \\
 & 8 & 4.27 & 4.22 & 4.12 & 4.08 \\
\midrule
 & 1 & 64.6 & 58.7 & 46.6 & 36.2 \\
 & 2 & 64.2 & 48.8 & 33.8 & 20.1 \\
\multirow{-2}{*}{Joint (\%) $\uparrow$} & \cellcolor{Cerulean!8}4 (Ours) & \cellcolor{Cerulean!8}\textbf{67.9} & \cellcolor{Cerulean!8}\textbf{62.0} & \cellcolor{Cerulean!8}\textbf{49.1} & \cellcolor{Cerulean!8}\textbf{43.2} \\
 & 8 & 65.9 & 57.0 & 39.7 & 30.1 \\
\bottomrule
\end{tabular}
\end{table}

%% file: fig_latex/noise_visualization.tex
\begin{figure}[htbp]
    \centering
    \includegraphics[width=\linewidth,height=0.7\textheight,keepaspectratio]{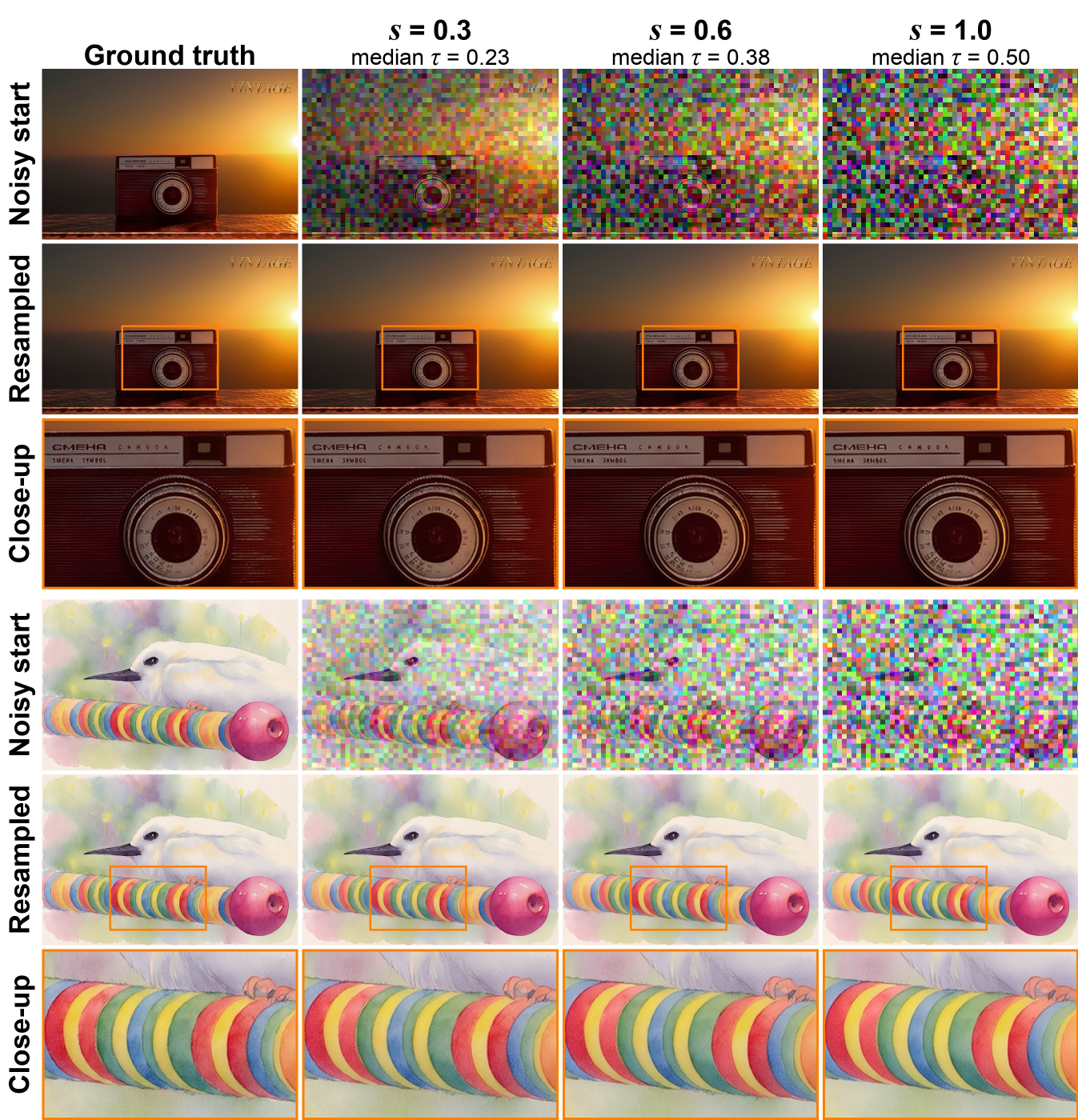}
    \caption{\small
    \textbf{Effect of the noise shift parameter $s$ on resampled editing states.}
    Qualitative comparison on FLUX.3 Klein Base with $N=4$ Euler steps and matched random noise.
    For each example, the top row shows noisy reference states, the middle row shows the corresponding resampled states after ten turns, and the bottom row enlarges the regions marked by orange boxes.
    Increasing $s$ produces noisier starting states (median $\tau=0.23, 0.38, 0.50$ for $s=0.3, 0.6, 1.0$, respectively), introducing variations in fine textures while retaining the overall image structure.
    Latent states are decoded into RGB images for visualization only.
    }
    
    \label{fig:shift_visualization}
\end{figure}

%% file: tab_latex/results_no_op.tex
\begin{table}[htbp]
\centering
\caption{\small \textbf{Effect of latent caching on no-op editing.} FLUX.3 Klein Base (Base) and \ourmethod{} over 20 turns of ``Keep the image unchanged'' on 50 EdiVal-20 images. Without latent caching, each output is decoded and re-encoded by the VAE before the next turn. Median PSNR, SSIM, and LPIPS against the source image. Bold indicates the best result for each metric and turn.} 
\label{tab:results_no_op}
\setlength{\tabcolsep}{3pt}
\small
\renewcommand{\arraystretch}{1.05}
\begin{tabular}{llcccc}
\toprule
Metric & Model & T5 & T10 & T15 & T20 \\
\midrule
& Base (w/o latent caching) & 26.22 & 22.04 & 17.39 & 14.69 \\
& Base & 28.33 & 23.66 & 21.10 & 18.61 \\
& +\ourmethod{} (w/o latent caching) & 34.37 & 34.04 & 31.64 & 31.16 \\
\multirow{-4}{*}{PSNR $\uparrow$} & \cellcolor{Cerulean!8}+\ourmethod & \cellcolor{Cerulean!8}\textbf{36.59} & \cellcolor{Cerulean!8}\textbf{36.63} & \cellcolor{Cerulean!8}\textbf{36.37} & \cellcolor{Cerulean!8}\textbf{35.90} \\
\midrule
& Base (w/o latent caching) & 0.882 & 0.745 & 0.657 & 0.477 \\
& Base & 0.927 & 0.863 & 0.787 & 0.699 \\
& +\ourmethod{} (w/o latent caching) & 0.964 & 0.956 & 0.946 & 0.943 \\
\multirow{-4}{*}{SSIM $\uparrow$} & \cellcolor{Cerulean!8}+\ourmethod & \cellcolor{Cerulean!8}\textbf{0.972} & \cellcolor{Cerulean!8}\textbf{0.971} & \cellcolor{Cerulean!8}\textbf{0.970} & \cellcolor{Cerulean!8}\textbf{0.969} \\
\midrule
& Base (w/o latent caching) & 0.101 & 0.271 & 0.432 & 0.568 \\
& Base & 0.047 & 0.106 & 0.207 & 0.315 \\
& +\ourmethod{} (w/o latent caching) & 0.015 & 0.018 & 0.022 & 0.023 \\
\multirow{-4}{*}{LPIPS $\downarrow$} & \cellcolor{Cerulean!8}+\ourmethod & \cellcolor{Cerulean!8}\textbf{0.010} & \cellcolor{Cerulean!8}\textbf{0.011} & \cellcolor{Cerulean!8}\textbf{0.010} & \cellcolor{Cerulean!8}\textbf{0.011} \\
\bottomrule
\end{tabular}
\end{table}

%% file: tab_latex/evaluator_robustness_edival20.tex
\begin{table}[htbp]
\centering
\caption{\small {\textbf{Evaluator robustness on EdiVal-20.}
Per-turn IF (\%) for FLUX.3 Klein Base~\cite{bfl2026flux3klein} with and without \ourmethod{}, evaluated using Qwen3.8-Flash-Next~\cite{qwen3.8flashnext}, Qwen2.5-VL-7B-Instruct~\cite{bai2025qwen25vl}, and Qwen2.5-VL-72B-Instruct~\cite{bai2025qwen25vl}.
All evaluations use the same instruction checker, rules, and prompts from EdiVal-Bench~\cite{chen2025edival}.
Bold indicates the higher score within each evaluator and turn.}}

\label{tab:evaluator_robustness}
\setlength{\tabcolsep}{6pt}
\small
{
\begin{tabular}{@{}llcccc@{}}
\toprule
Evaluator & Model & T5 & T10 & T15 & T20 \\
\midrule
 & Base & 49.2 & 52.0 & 47.6 & 46.8 \\
\multirow{-2}{*}{Qwen3.8-Flash-Next} & \cellcolor{Cerulean!8}+\ourmethod{} & \cellcolor{Cerulean!8}\textbf{80.2} & \cellcolor{Cerulean!8}\textbf{81.3} & \cellcolor{Cerulean!8}\textbf{78.6} & \multicolumn{1}{>{\columncolor{Cerulean!8}[\tabcolsep][0pt]}c@{}}{\textbf{79.4}} \\
\midrule
 & Base & 47.6 & 39.3 & 42.1 & 37.3 \\
\multirow{-2}{*}{Qwen2.5-VL-7B-Instruct} & \cellcolor{Cerulean!8}+\ourmethod{} & \cellcolor{Cerulean!8}\textbf{65.1} & \cellcolor{Cerulean!8}\textbf{63.5} & \cellcolor{Cerulean!8}\textbf{65.1} & \multicolumn{1}{>{\columncolor{Cerulean!8}[\tabcolsep][0pt]}c@{}}{\textbf{63.9}} \\
\midrule
 & Base & 39.7 & 40.5 & 36.9 & 33.7 \\
\multirow{-2}{*}{Qwen2.5-VL-72B-Instruct} & \cellcolor{Cerulean!8}+\ourmethod{} & \cellcolor{Cerulean!8}\textbf{67.5} & \cellcolor{Cerulean!8}\textbf{71.4} & \cellcolor{Cerulean!8}\textbf{64.7} & \multicolumn{1}{>{\columncolor{Cerulean!8}[\tabcolsep][0pt]}c@{}}{\textbf{69.0}} \\
\bottomrule
\end{tabular}
}
\end{table}

%% file: sec/7_dataset_details.tex
\providecommand{\dsrevcolor}{black}
\begingroup\color{\dsrevcolor}
\raggedbottom  %
\newpage

\section{Dataset Construction Details}
\label{sec:suppl_dataset}

This section details the dataset construction pipeline of \cref{sec:dataset}.
\Cref{fig:supp_overview} illustrates the pipeline on a real trajectory.

\edef\suppsavedbltop{\dbltopfraction}\renewcommand{\dbltopfraction}{0.95}
\providecommand{\suppprompt}[1]{%
  \fcolorbox{black!25}{black!3}{\parbox{0.97\linewidth}{\footnotesize\raggedright #1}}}

\begin{figure*}[ht]
  \color{\dsrevcolor}\captionsetup{font+={color=\dsrevcolor}}
  \centering
  \includegraphics[width=\linewidth]{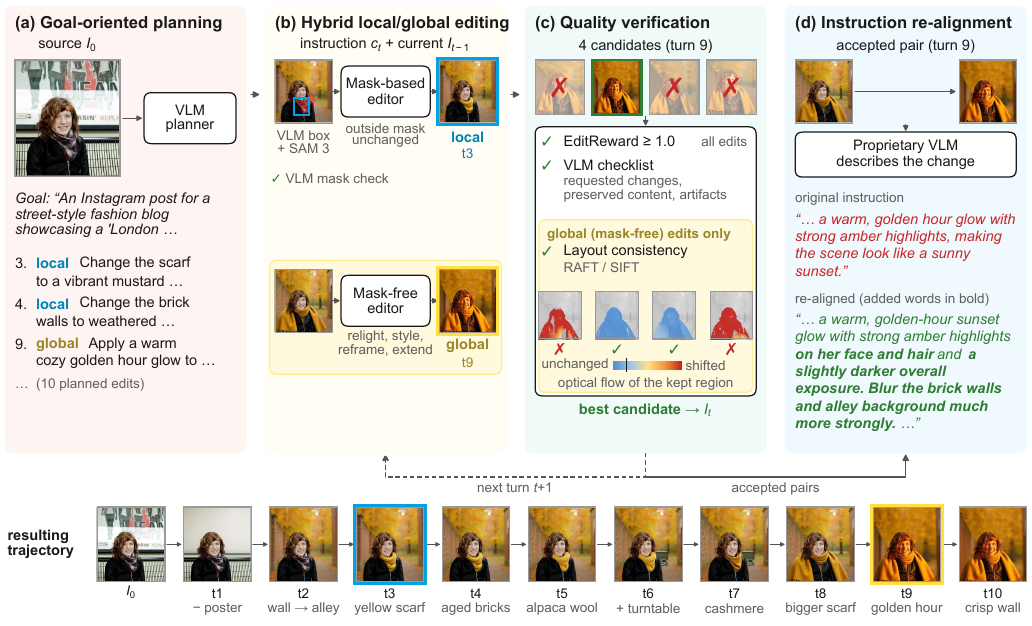}
  \caption{\textbf{Overview of the dataset construction pipeline} on a real trajectory.
  (a)~The VLM planner~\cite{qwen3.8flashnext} writes a goal and an ordered list of edit requests. Blue marks mask-based local edits and yellow marks mask-free global edits.
  (b)~A local edit (turn~3) is applied inside a mask from a VLM box and SAM~3~\cite{carion2025sam3segmentconcepts}, so pixels outside the mask stay unchanged. A global edit (turn~9) is applied by the mask-free editor.
  (c)~Four candidates are checked with EditReward~\cite{wu2025editreward}, the VLM judge, and the optical-flow~\cite{teed2020raft} layout check. The flow maps show that two candidates moved the person (red). The highest-scoring candidate among those passing all checks (green frame) becomes $I_t$.
  (d)~A proprietary VLM re-aligns the instruction with the observed change (added words in bold).
  Bottom: the resulting trajectory.}
  \label{fig:supp_overview}
\end{figure*}

\subsection{Source Image Filtering}
\label{sec:supp_sources}

We collect source images from openly licensed collections, including Wikimedia Commons~\cite{wikimediaCommons}, Open Images~\cite{krasin2017openimages}, PD12M~\cite{meyer2024publicdomain12mhighly}, photography platforms~\cite{nappy,inaturalist,shopifyBurst}, and museum open-access collections~\cite{articOpenAccess,smithsonianOpenAccess,metOpenAccess}.
We retain only images identified as CC0, public domain, or CC BY. We apply three filtering criteria:
(i)~Resolution: the shorter side must be at least 1024 pixels;
(ii)~Content: a VLM filters out low-quality images, collages, watermarked images, unsafe content, and images of public figures;
(iii)~Diversity: near-duplicate images are removed using perceptual hashing and DINOv3 embedding similarity.
Each remaining image serves as the starting point of one editing trajectory.

\subsection{Trajectory Planning}
\label{sec:supp_planning}

\noindent\textbf{Planning.}
We first sample an edit type for each turn to control the edit-type distribution, similar to Pico-Banana-400K~\cite{qian2025picobanana}.
Given the source image and edit types, the VLM defines a trajectory-level goal describing the desired final image, its purpose, and what to preserve.
It then generates per-turn edit requests to progressively achieve the goal.

\noindent\textbf{Goal consistency.}
We use a VLM to verify that the planned goal is appropriate for the source image and that the edit requests are consistent with the goal.
If either check fails, the trajectory is replanned.

\subsection{Turn Instructions and Editor Routing}
\label{sec:supp_routing}

At each turn, the VLM refines the planned request based on the current image, trajectory-level goal, and preceding edit history (Fig.~\ref{fig:supp_prompt_turn}).
It generates a detailed editing instruction, a checklist of required changes, a keep list of content to preserve, and an editor selection (mask-based or mask-free).
The checklist and keep list are subsequently used to verify each candidate.
Edits confined to specific regions are routed to mask-based editing, while edits requiring broader image changes, such as relighting, style changes, pose modifications, and camera movements, are routed to mask-free editing. \\

\par\noindent\begin{minipage}{\linewidth}\captionsetup{type=figure}  %
\begin{promptbox}[unbreakable]{Turn Instruction Generation Prompt}
Trajectory goal: \textit{\{goal\}}. Edits already done: \textit{\{history\}}. Next user request: \textit{\{request\}}. The image is the CURRENT picture. Write this turn for the editing model, in the style of these examples: \textit{\{examples\}}.\\[2pt]
  raw\_request = the short user request (adapt it to the current picture); edit\_instruction = one rich instruction (30--60 words) that says what changes and what is preserved; checklist = 1--6 concrete things the result must visibly show; keep = up to 6 things from the current picture that must stay recognisably the same (name any readable text exactly); target\_aspect = the output aspect ratio: `same' unless the request extends or reframes the picture to another format.\\[2pt]
  model = which editing model fits this request (a request that also changes the light, the style or the overall look is ALWAYS `global'): `mask' when the change is confined to clear regions and the rest must stay pixel-identical (replace the background behind a kept subject, change an outfit, add / replace / remove objects, recolour or retexture parts), even when the region is large; `global' when the whole picture changes (restyle, relight, time of day, weather, season, reframe / extend / new camera view, recompose). For `mask' the edit\_instruction names exactly what changes and what stays. The checklist must also say that no trace of a replaced or removed thing remains. JSON only.
\end{promptbox}
\begin{promptbox}[unbreakable]{Example Output (Mask-Based Editing)}
\textit{edit\_instruction:} Replace the table surface texture with a dark, matte slate material featuring subtle natural grain, ensuring the bowl, chopstick holder, and chopsticks maintain realistic, soft contact shadows on the new surface. Preserve the bowl contents, steam, and spice dish exactly as they are.\\[2pt]
  \textit{checklist:} (1) The table surface is now a dark, matte slate material with no traces of the previous texture. (2) The slate surface appears non-reflective and modern. (3) The bowl and chopstick holder cast realistic contact shadows onto the new slate surface. (4) The oyakodon bowl, food, and steam remain visually identical to the original. (5) The spice dish in the background is unchanged.\\[2pt]
  \textit{keep:} (1) The bowl of oyakodon with steam. (2) The chopsticks lifting the chicken. (3) The chopstick holder and resting chopsticks. (4) The small spice dish in the background.
\end{promptbox}
\caption{\small
    \textbf{Turn instruction generation and editor routing.}
    Top: the VLM prompt takes the current image, trajectory goal, edit history, and planned request to generate a detailed editing instruction, a checklist, a keep list, and an editor selection.
    Bottom: example output for mask-based editing.
    The checklist and keep list are used by the candidate judge (Fig.~\ref{fig:supp_prompt_judge}).
    Inputs filled in at run time are in braces (\textit{\{\ldots\}}).
}
\label{fig:supp_prompt_turn}
\end{minipage}\par

\subsection{Mask Construction}
\label{sec:supp_masks}

For mask-based editing, the VLM predicts \texttt{current} boxes for regions to modify and \texttt{result} boxes for where edited or newly added content should appear (Fig.~\ref{fig:supp_prompt_mask}, top).
We segment the \texttt{current} boxes with SAM~3~\cite{carion2025sam3segmentconcepts} and combine the resulting masks with masks derived from the \texttt{result} boxes.
The VLM verifies the mask overlaid in red (Fig.~\ref{fig:supp_prompt_mask}, bottom), and rejected masks are regenerated. Finally, we dilate the accepted mask slightly to improve blending (Fig.~\ref{fig:supp_masks}).

\par\noindent\begin{minipage}{\linewidth}\captionsetup{type=figure}  %
\begin{promptbox}[unbreakable]{Box Prediction Prompt}
Edit request: \textit{\{instruction\}}. current = boxes of the thing(s) this edit changes, removes or replaces, as they are now ([] for a pure addition). A segmentation model cuts the thing out INSIDE each box, so a box edge that crosses the thing cuts the mask with a straight line: every box must contain the thing's WHOLE extent, with the box edges a little outside it. For a garment or a part of something, box the whole garment / part up to its natural boundary (seam, waistband, collar, belt, edge of the object). Also box the thing's shadow and its reflection as separate boxes. For a removal, a move or a shrink, also box everything that has to be repainted once the thing is gone or moved: its shadow, its reflection, the spot it leaves, and see-through parts of it. Box only what the edit changes. One box per separate object or person. result = boxes of where the edited or new thing(s) will be AFTER the edit, at their final size and place ([] when the result stays inside current).
\end{promptbox}
\begin{promptbox}[unbreakable]{Mask Verification Prompt}
Image 1 = a photo. Image 2 = the same photo where RED marks the area an image edit is allowed to repaint. Edit request: \textit{\{instruction\}}. Is this mask right for the request? Right = the thing the request names is really in the picture, and the red area covers the whole target the request changes (with its shadow or reflection; for an added object, the spot where it goes; for a moved, resized or replaced object, both where it is now and where the result will be, at its final size; for a new background, all of the background) and does not cover other objects, people or text that must stay. ok = true if right; problem = what is wrong (empty if ok). JSON only.
\end{promptbox}
\caption{\small
    \textbf{Box and mask-check prompts.}
    Top: the VLM predicts \texttt{current} boxes for regions to modify and \texttt{result} boxes for locations of edited or newly added content.
    Bottom: the VLM verifies the edit mask, shown in red.
    Inputs filled in at run time are in braces (\textit{\{\ldots\}}).
}
\label{fig:supp_prompt_mask}
\end{minipage}\par

\begin{figure}[!htbp]
  \color{\dsrevcolor}
  \captionsetup{font+={color=\dsrevcolor},skip=3pt}
  \centering
  \includegraphics[width=0.75\linewidth]{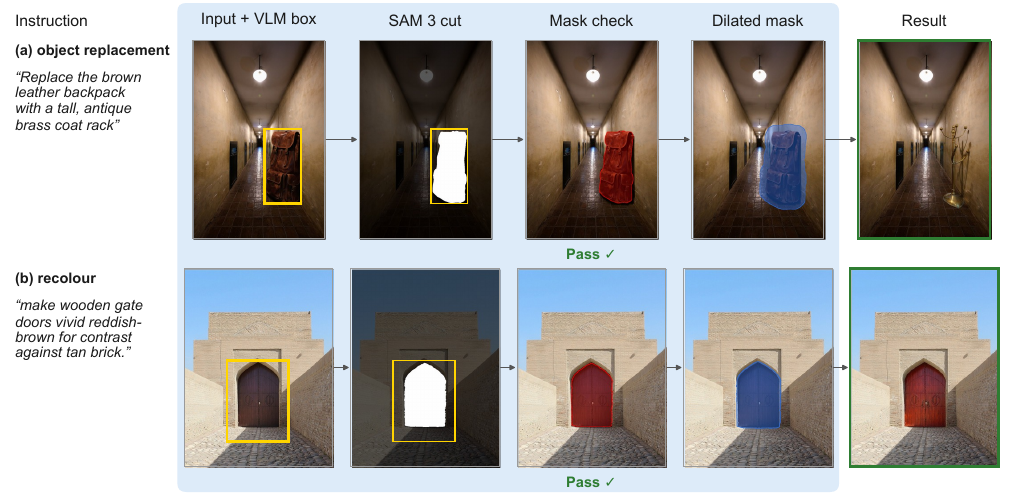}

  \caption{\small
    \textbf{Mask construction for local edits.}
    The VLM identifies the target region (yellow), SAM~3 segments it, and the VLM verifies the proposed mask (red).
    The accepted mask is dilated (blue) before editing.
    (a)~Object replacement: the backpack is replaced with a brass coat rack while preserving the corridor.
    (b)~Recoloring: the gate doors change color while the surroundings remain unchanged.
  }
  \label{fig:supp_masks}

\end{figure}
\FloatBarrier

\subsection{Candidate Verification}
\label{sec:supp_verification}

\noindent\textbf{Candidate judge.}
The VLM judge compares the input and candidate images using the checklist and keep list (\cref{fig:supp_prompt_judge}).
For each item, it describes the observed content before determining whether the requirement is satisfied.
It also checks for visual artifacts, unintended text or layout changes, and identity preservation for people.
Candidates failing any check are rejected, and the highest-scoring candidate among those passing is selected using EditReward (\cref{fig:supp_candidates}).

\par\noindent\begin{minipage}{\linewidth}\captionsetup{type=figure}  %
\begin{promptbox}[unbreakable]{Candidate Verification Prompt}
Image 1 = BEFORE, image 2 = AFTER an edit. Edit instruction: \textit{\{instruction\}}.\\[2pt]
  For each checklist item: describe what you SEE in AFTER for it, then ok = true only if AFTER clearly shows it. Checklist: \textit{\{checklist\}}.\\[2pt]
  For each keep item: describe it in BEFORE and in AFTER, ok = true only if it is still there and recognisably the same (same identity, shape and text; new light or style is fine when the instruction asks for it). Keep: \textit{\{keep list\}}.\\[2pt]
  broken: describe any melted / duplicated / malformed body parts or objects, garbled text that should be readable, pasted-on look, visible seams, or leftovers of a replaced / removed thing; broken = true if any is clearly visible.\\[2pt]
  text: for every piece of readable text in BEFORE that the instruction does not ask to change, write it as read in BEFORE and as read in AFTER; same = true only if the spelling is identical.\\[2pt]
  layout: ignore an overall zoom or shift of the whole picture; compare where the kept objects and their details sit RELATIVE TO EACH OTHER. moved = each kept object or detail whose relative position, arrangement, pose or shape changed although the instruction does not ask for it; same\_layout = true if none. JSON only.
\end{promptbox}
\caption{\small
    \textbf{Candidate verification prompt.}
    The VLM evaluates each checklist and keep item and checks for visual artifacts, unintended text changes, and layout inconsistencies.
    Inputs filled in at run time are shown in braces (\textit{\{\ldots\}}).
}
\label{fig:supp_prompt_judge}
\end{minipage}\par

\begin{figure*}[ht]
  \color{\dsrevcolor}\captionsetup{font+={color=\dsrevcolor}}
  \centering
  \includegraphics[width=\linewidth]{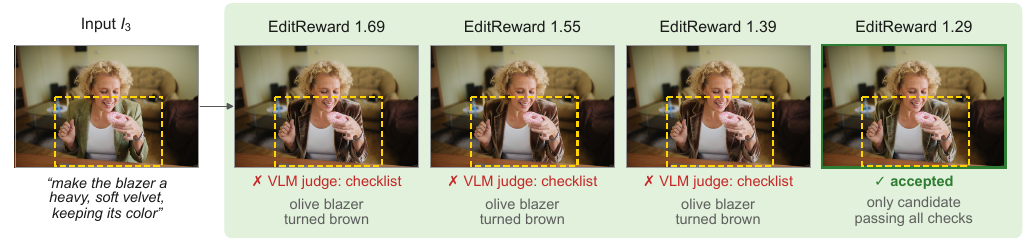} 
    \caption{\small
    \textbf{Candidate selection and verification.}
    Four candidates are generated for the instruction ``make the blazer a heavy, soft velvet, keeping its color.''
    The three highest-scoring candidates change the blazer from olive to brown and are rejected by the VLM judge.
    Only the remaining candidate passes verification and is selected.
    }
  \label{fig:supp_candidates}
\end{figure*}

\noindent\textbf{Layout check with optical flow.}
For mask-free edits that should preserve the scene layout, we use bidirectional RAFT flow~\cite{teed2020raft} to detect unintended displacement of preserved objects, people, and text identified by the VLM.
We exclude regions affected by the requested edit and retain only textured pixels with forward--backward consistent flow.
Candidates are rejected if the median displacement in any preserved region, normalized by the image diagonal, exceeds 0.6\%.

\noindent\textbf{Geometric checks.}
For scene extension and reframing, we estimate a similarity transform between the input and candidate images using SIFT~\cite{lowe2004distinctive} and RANSAC~\cite{fischler1981random}.
We require the input image to remain within the resulting canvas (2\% margin) and an SSIM of at least 0.6 after warping, unless other visual changes are requested (\cref{fig:supp_geometry}a).
For camera movements, we reject candidates whose estimated scale or translation is inconsistent with the requested motion (\cref{fig:supp_geometry}b).

\begin{figure}[ht]
  \color{\dsrevcolor}\captionsetup{font+={color=\dsrevcolor}}
  \centering
  \includegraphics[width=\linewidth]{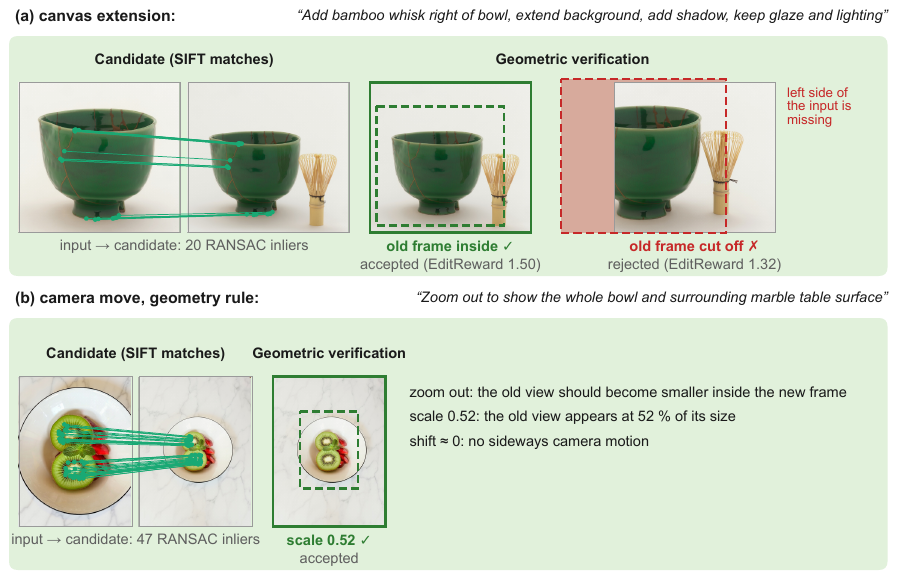}
    \caption{\textbf{Geometric checks with SIFT~\cite{lowe2004distinctive} and RANSAC~\cite{fischler1981random}.}
    Green lines show SIFT matches, and dashed outlines indicate the input frame mapped into the candidate.
    (a)~Canvas extension. The accepted candidate (green) preserves the entire input frame, while the rejected candidate (red) clips part of it (shaded).
    (b)~Camera movement. The zoom-out produces a scale of 0.52 with negligible translation.}
  \label{fig:supp_geometry}
\end{figure}

\noindent\textbf{Instruction re-alignment.}
For accepted image pairs, we revise the editing instruction when a substantial semantic discrepancy is detected between the observed changes and the original instruction (\cref{sec:data_verification,fig:supp_realign}).

\begin{figure*}[ht]
  \color{\dsrevcolor}\captionsetup{font+={color=\dsrevcolor}}
  \centering
  \includegraphics[width=\linewidth]{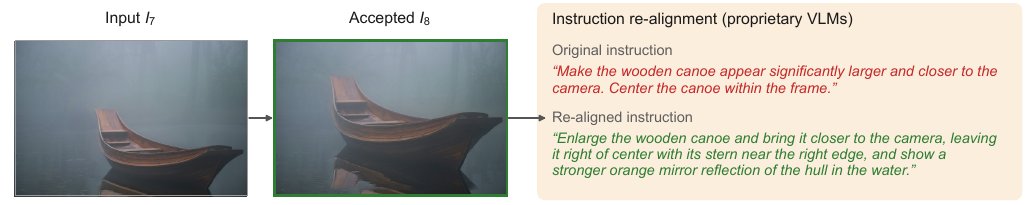}
  \caption{\textbf{Instruction re-alignment.}
    The original instruction (red) requests enlarging and centering the canoe.
    The initially accepted edit enlarges it but leaves it right of center and strengthens its reflection.
    The re-aligned instruction (green) describes the observed changes.}
  \label{fig:supp_realign}
\end{figure*}

\FloatBarrier
\subsection{Additional Statistics and Examples}
\label{sec:supp_release}

\Cref{fig:supp_turnstats} reports the trajectory lengths and edit composition at each turn.
About half of the trajectories have ten turns, and mask-based edits are the majority at every turn.
Figs.~\ref{fig:supp_gallery1}--\ref{fig:supp_gallery3} show complete trajectories with their goals.
Image credits and licenses are provided in \cref{tab:supp_credits}.

\begin{figure*}[ht]
  \color{\dsrevcolor}\captionsetup{font+={color=\dsrevcolor}}
  \centering
  \includegraphics[width=\linewidth]{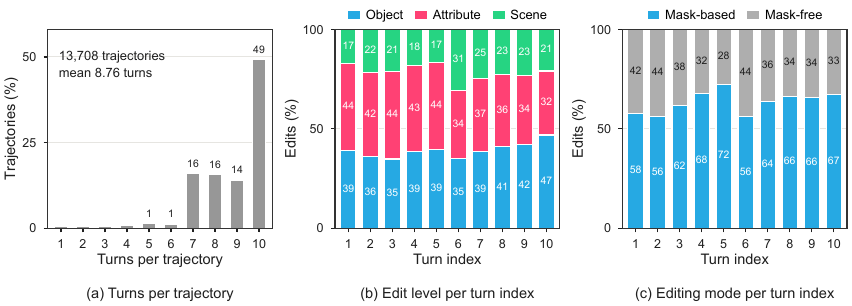}
  \caption{\textbf{Trajectory length and edit composition.}
  (a)~Turns per trajectory. About half of the trajectories have ten turns (mean 8.76).
  (b)~Object-, attribute-, and scene-level edits per turn.
  (c)~Mask-based and mask-free edits per turn. }
  \label{fig:supp_turnstats}
\end{figure*}
\begin{figure*}[ht]
  \color{\dsrevcolor}\captionsetup{font+={color=\dsrevcolor}}
  \centering
  \includegraphics[width=\linewidth,height=0.87\textheight,keepaspectratio]{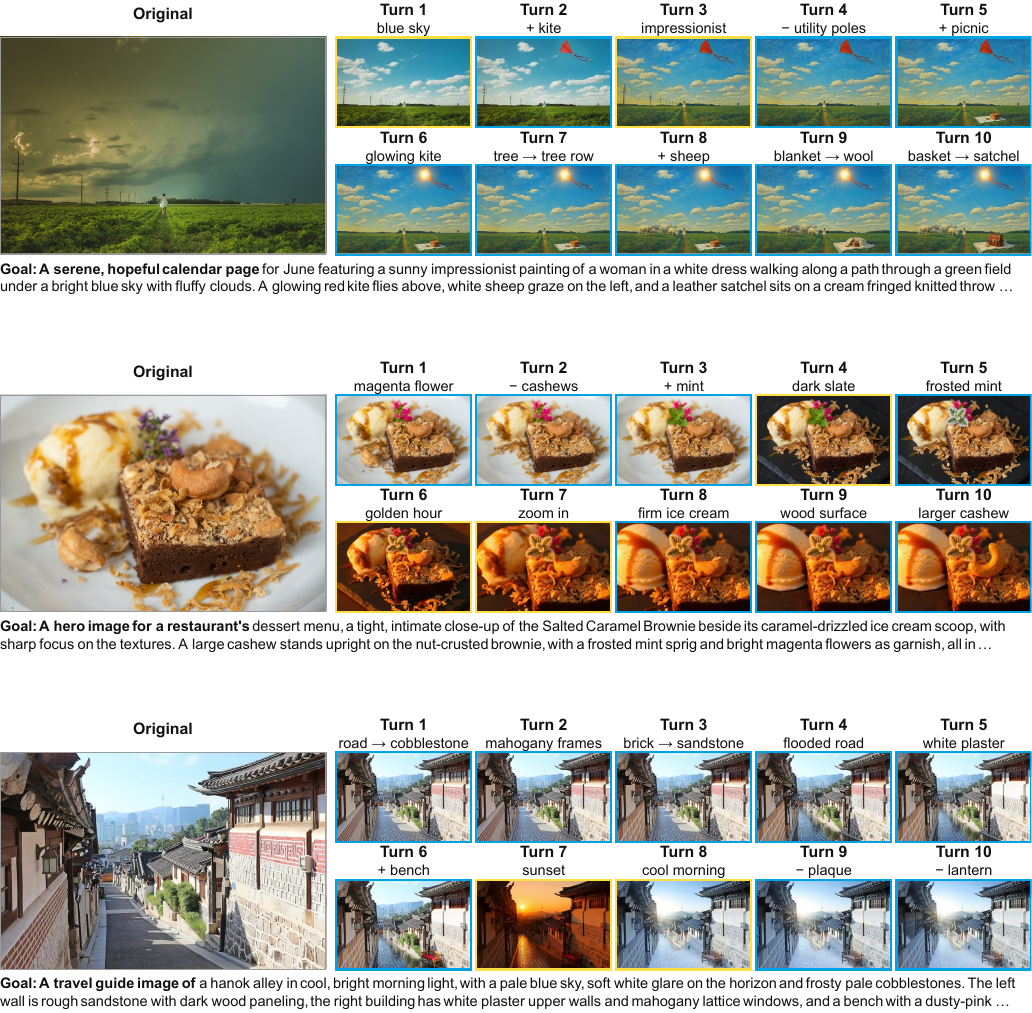}
  \caption{\textbf{Example trajectories from the dataset.}
  Each block shows the original image (left), all accepted turns (right), and the goal (bottom, purpose in bold).
  Blue frames mark mask-based edits and yellow frames mark mask-free edits.
Local edits modify only the targeted regions, such as those containing the kite and sheep in the first trajectory. Global edits introduce broader image changes, such as the impressionist style at turn 3.
  }
  \label{fig:supp_gallery1}
\end{figure*}

\begin{figure*}[p]
  \color{\dsrevcolor}\captionsetup{font+={color=\dsrevcolor}}
  \centering
  \includegraphics[width=\linewidth,height=0.92\textheight,keepaspectratio]{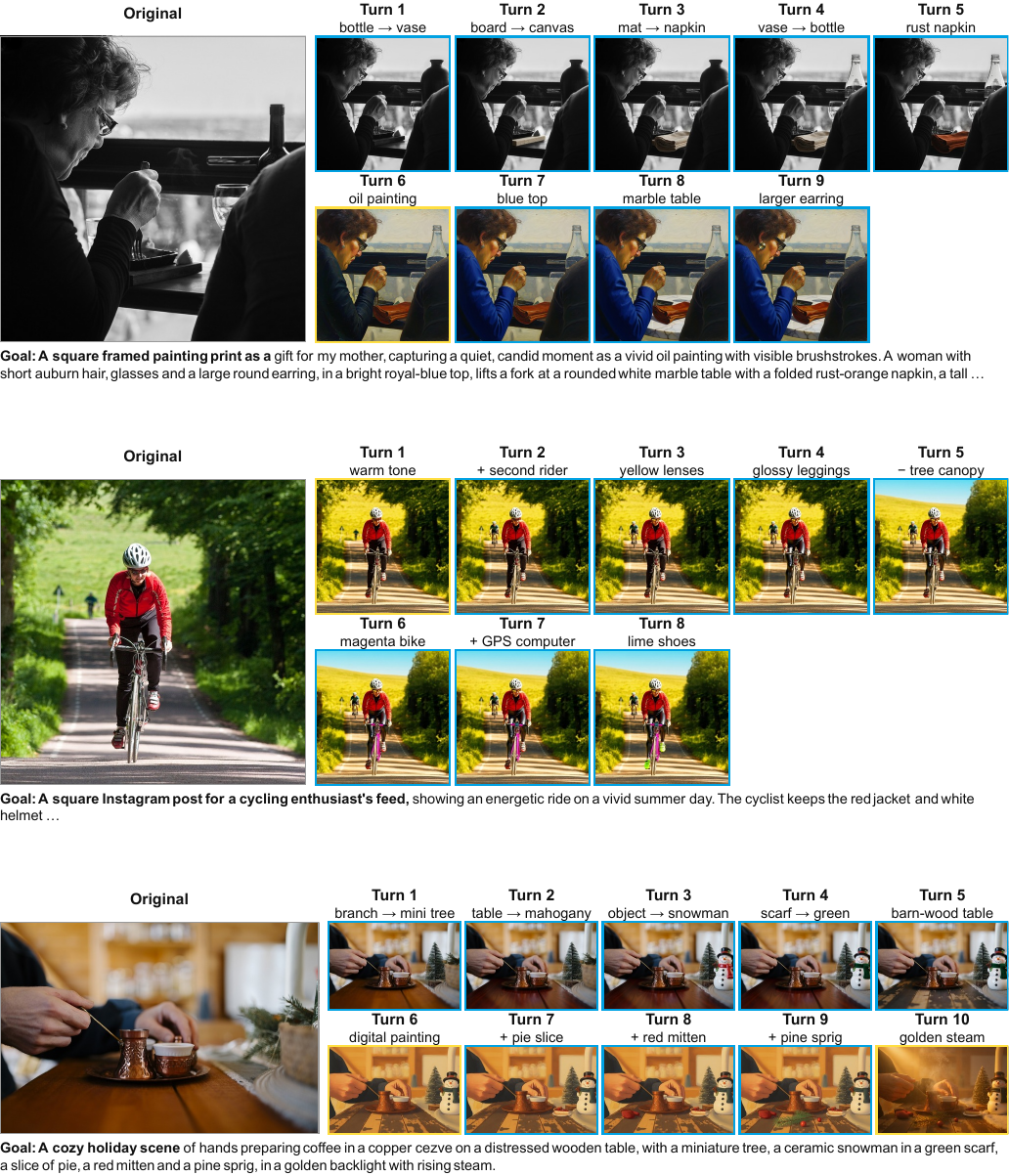}
    \caption{\small
    \textbf{Additional example trajectories from the dataset.}
    Each block shows the original image (left), the successive editing results (right), and the trajectory goal (bottom).
    Blue frames indicate mask-based edits, while yellow frames indicate mask-free edits.
    Image credits are listed in \cref{tab:supp_credits}.
    }
  \label{fig:supp_gallery2}
\end{figure*}

\begin{figure*}[p]
  \color{\dsrevcolor}\captionsetup{font+={color=\dsrevcolor}}
  \centering
  \includegraphics[width=\linewidth,height=0.92\textheight,keepaspectratio]{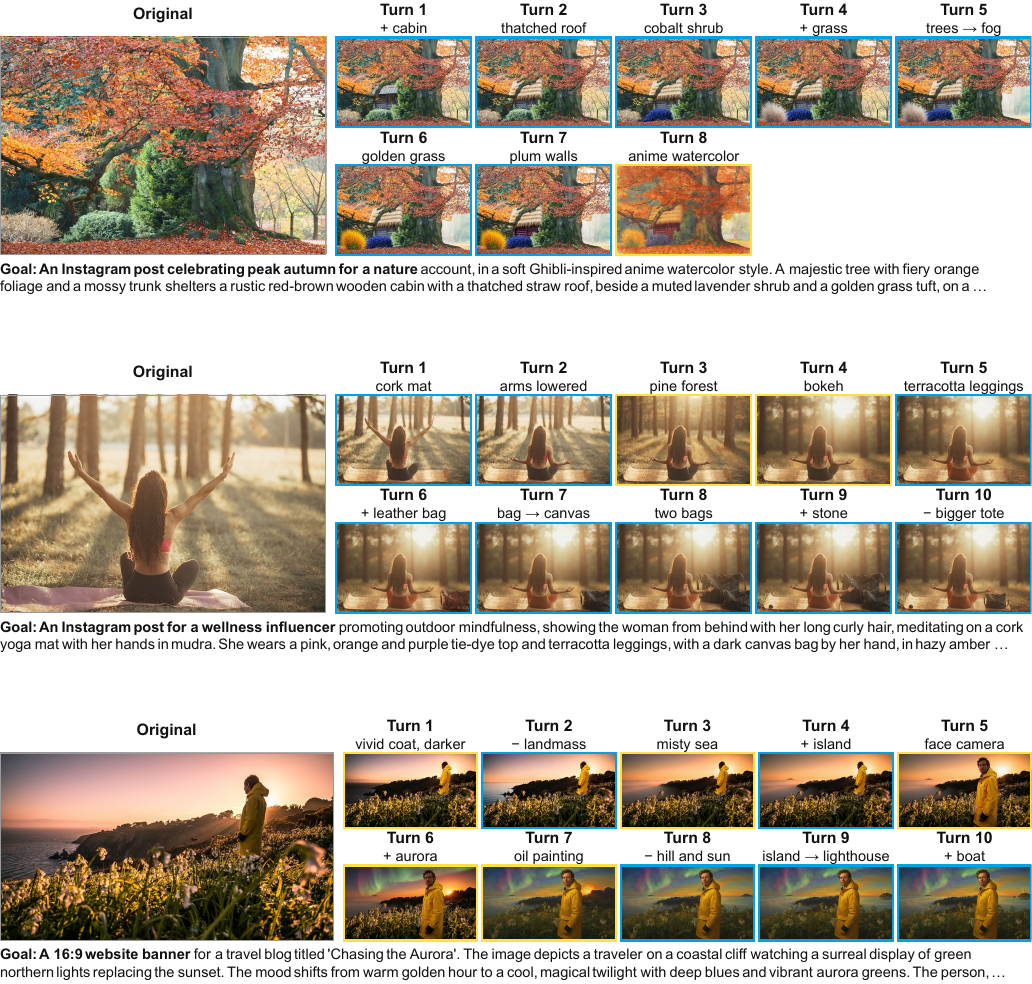}
    \caption{\small
    \textbf{Additional example trajectories from the dataset.}
    Each block shows the original image (left), the successive editing results (right), and the trajectory goal (bottom).
    Blue frames indicate mask-based edits, while yellow frames indicate mask-free edits.
    Image credits are listed in \cref{tab:supp_credits}.
    }  \label{fig:supp_gallery3}
\end{figure*}

\begin{table*}[p]
  \color{\dsrevcolor}\captionsetup{font+={color=\dsrevcolor}}
  \centering
  \footnotesize
  \setlength{\tabcolsep}{4pt}
  \caption{\textbf{Image credits} for the figures. All listed images are edited in the corresponding figures. CC BY licenses: \nolinkurl{https://creativecommons.org/licenses/by/2.0/}, \nolinkurl{https://creativecommons.org/licenses/by/3.0/}, and \nolinkurl{https://creativecommons.org/licenses/by/4.0/}.}
  \begin{tabularx}{\linewidth}{@{}l>{\raggedright\arraybackslash}X>{\raggedright\arraybackslash}p{3.3cm}ll@{}}
    \toprule
    Figure & Image & Author & Source & License \\
    \midrule
    Fig.~\ref{fig:shift_visualization} & Untitled & Soumyadeep Paul & Open Images (Flickr) & CC BY 2.0 \\
    \cref{fig:supp_overview} & Girl wears a jacket and scarf 2010 & Eelke & Wikimedia Commons & CC BY 2.0 \\
    \cref{fig:supp_masks} & 2022-04-01 Iran, Tehran DSC 1209 DxO & Laurens R. Krol & Wikimedia Commons & CC BY 4.0 \\
    \cref{fig:supp_candidates} & Elderly woman with curly blonde hair smiling while eating a donut with pink frosting & {Shixart1985} & Wikimedia Commons & {CC BY 2.0} \\
    \cref{fig:supp_gallery2} & Eating (13555425215) & Giuseppe Milo from Lisbon, Portugal & Wikimedia Commons & CC BY 2.0 \\
      & Road cycling (3599951331) & Håkan Dahlström from Malmö, Sweden & Wikimedia Commons & CC BY 2.0 \\
      & Hands prepare black coffee on a wooden table\ldots & Shixart1985 & Wikimedia Commons & CC BY 2.0 \\
    \cref{fig:supp_gallery3} & Fagus sylvatica Purpurea JPG4a & Jean-Pol GRANDMONT & Wikimedia Commons & CC BY 3.0 \\
      & Woman in the park doing yoga on the mat & Shixart1985 & Wikimedia Commons & CC BY 2.0 \\
      & Howth Cliff Path Dublin Ireland Travel Photography (206945677) & Giuseppe Milo & Wikimedia Commons & CC BY 3.0 \\
    \bottomrule
  \end{tabularx}
  \label{tab:supp_credits}
\end{table*}

\renewcommand{\dbltopfraction}{\suppsavedbltop}
\endgroup
\flushbottom
\FloatBarrier

%% file: sec/7_impl_details.tex
\section{Implementation Details}
\label{sec:suppl_impl}

\subsection{Training and Inference Details}
\label{sec:suppl_impl_training}

\noindent\textbf{Training.}
We fine-tune each backbone with LoRA~\cite{hu2022lora} (rank 32, $\alpha=32$) using AdamW~\cite{loshchilov2019decoupled} with a constant learning rate of $10^{-4}$, a weight decay of 0.01, and a global batch size of 8 for one epoch on our dataset.
Images are resized to approximately one megapixel with their aspect ratio preserved.
At each turn, the text prompt contains only the current instruction, and the source and previous edited images are given as visual conditions.
Sequential resampling uses four Euler steps ($N=4$) with a noise shift parameter of $s=0.6$ in latent space without gradient tracking.
For efficiency, we process turns sequentially within each trajectory, caching resampled history so that only the latest reference state needs to be resampled at each turn.
On 8 A100 GPUs, each FLUX.3 Klein Base training step takes
 10.2\,s with \ourmethod{} compared to 4.95\,s with standard SFT, with no additional cost at inference.
For FLUX.3 Klein Base, the built-in prompt upsampler is disabled throughout training.

\noindent\textbf{Inference.}
FLUX.3 Klein Base and FLUX.2 Klein 9B use 30 sampling steps with a guidance scale of 4, Qwen-Image-Edit-2511 uses 40 steps with a true classifier-free guidance scale of 4, and Qwen-Image-2.1 uses 40 steps with its default guidance.
Images are generated at approximately one megapixel.
At each turn, the generated latent directly conditions the next edit without intermediate VAE decoding and re-encoding, and is separately decoded for visualization and evaluation.
For FLUX.3 Klein Base, the prompt upsampler is disabled by default at inference.
We additionally report results with the upsampler enabled, explicitly labeled as + Upsampler.

\subsection{Evaluation Protocols and Metrics}
\label{sec:suppl_impl_evaluation}

\noindent\textbf{EdiVal-Bench.}
EdiVal-Bench~\cite{chen2025edival} contains 572 three-turn editing sequences and evaluates instruction following, content consistency, and overall performance.
We retain its evaluation framework but replace the Qwen2.5-VL-7B-Instruct~\cite{bai2025qwen25vl} evaluator with Qwen3.8-Flash-Next~\cite{qwen3.8flashnext} (temperature 0, thinking disabled).
Results using Qwen2.5-VL-7B-Instruct are reported in Sec.~\ref{sec:suppl_quant_edival}. 
For closed-source models ($^\dagger$), we use the outputs released by EdiVal-Bench, re-evaluating them for Tab.~\ref{tab:edival_main} and reporting the published scores in Tab.~\ref{tab:edival_main_suppl}.
The number of available editing sequences varies across closed-source models: GPT Image 1.5 (524), Nano Banana 2 (360), FLUX.2-max (503), Seedream 4.0 (565), Nano Banana (529), GPT Image 1 (532), FLUX.1 Kontext-max (531), and Gemini 2.0 Flash (570).

\noindent\textbf{EdiVal-20.}
To evaluate long editing horizons, we build 252 trajectories of 20 turns from GEdit-Bench images~\cite{liu2025step1xedit}, following ACEdit~\cite{dorfman2026acedit}. We report per-turn instruction following and cumulative instruction following that allows at most two failed instructions ($k=2$).
We report the Drift Robustness Score (DRS)~\cite{chen2026mtedit}, the mean of the VisualQuality-R1~\cite{wu2025visualquality} and RALI~\cite{zhao2026reasoning} scores. To measure accumulated drift, we compute background LPIPS~\cite{zhang2018unreasonable} and SSIM~\cite{wang2004image} against the source image outside the union of edit bounding boxes identified by the evaluator from turns 1 through $t$.
We predict these boxes once from the source image and editing instructions and use them for all models.
Joint success requires successful instruction following and background LPIPS $\leq 0.2$ at the evaluated turn.
For background metrics and joint success, we retain only trajectories with all edited surfaces localized and at least 5\% of the image outside the boxes.
This yields 246, 242, 234, and 229 trajectories at T5, T10, T15, and T20, respectively.
Instruction following is evaluated on all 252 trajectories.

\noindent\textbf{No-op drift.}
{Following~\cite{dorfman2026acedit,wang2026vaelfa},} we evaluate no-op drift by applying ``Keep the image unchanged'' for 100 turns and reporting median LPIPS, PSNR, and SSIM against the source image across 50 trajectories.

\noindent\textbf{GEdit-Bench.}
We evaluate single-turn editing on GEdit-Bench-EN~\cite{liu2025step1xedit} using the official Qwen2.5-VL-72B evaluator~\cite{bai2025qwen25vl} and report semantic consistency (SC), perceptual quality (PQ), and the overall score.

\subsection{Baseline Configurations}
\label{sec:suppl_impl_baselines}

Unless otherwise noted, we follow the released implementations and their default settings.
By default, each baseline is conditioned only on the previous edited image and the current editing instruction at each turn.

\noindent\textbf{MT-OPSD.}
We apply the released LoRA weights of MT-OPSD~\cite{zhao2026mtopsd} for FLUX.2 Klein 9B (rank 32, $\alpha=64$) at inference.

\noindent\textbf{TailSteer.}
We use the released fine-tuned weights of TailSteer~\cite{li2026tailsteer} for FLUX.2 Klein 9B and Qwen-Image-2.1.

\noindent\textbf{VAE-LFA.}
We use the released implementation of VAE-LFA~\cite{wang2026vaelfa} for FLUX.2 Klein.
Starting from the second turn, we align the low-frequency statistics of each output latent with running estimates from preceding turns.
We use $9\times9$ average pooling for low-pass filtering, with decay rates of 0.95 and 0.85 for the running mean and log standard deviation, respectively.

\noindent\textbf{FreqEdit.}
We port the released FLUX.1 Kontext~\cite{labs2025fluxkontext} pipeline of FreqEdit~\cite{liao2026freqedit} to FLUX.2 Klein 9B with its default settings. The frequency correction acts on the first 30\% of the steps, and quality guidance with $\lambda=0.3$ acts on the last 30\%.

\noindent\textbf{Emu Edit thresholding.}
We use the Emu Edit thresholding baseline~\cite{sheynin2024emuedit} as implemented in MT-OPSD~\cite{zhao2026mtopsd}.
After each turn, we compute the per-pixel mean absolute RGB difference between the output and previous image and smooth the difference map with a Gaussian filter ($\sigma=3$).
Pixels with smoothed differences below 0.03 are restored from the previous image, and the resulting image is re-encoded for the next turn.

\noindent\textbf{Standard SFT and self-rollout.}
Both use the same training data, LoRA configuration, and optimizer as \ourmethod{} on FLUX.3 Klein Base.
Standard SFT conditions on the source image and the ground-truth previous-turn image, whereas self-rollout replaces the latter with the model's own generated output.

\noindent\textbf{Pico-Banana-400K.}
We train FLUX.3 Klein Base with the same recipe as \ourmethod{} on multi-turn trajectories sampled from Pico-Banana-400K~\cite{qian2025picobanana}.
To match the number of training transitions in our dataset (120,110), we randomly sample complete trajectories (2--6 turns each), yielding 30,190 trajectories and 120,111 transitions.

\subsection{Details of Tab.~\ref{tab:local_preservation}}
We provide additional details on the background preservation evaluation in Tab.~\ref{tab:local_preservation}. 
We compare our dataset against GPT Image 2.5 Sunburst~\cite{openai2026gptimage25}, a strong proprietary image editing model, on 100 randomly sampled five-turn local editing trajectories using identical source images and editing instructions. 
For a fair comparison, we evaluate both methods on the same independently defined regions instead of using the edit masks from our dataset construction, which would trivially favor our mask-based editing due to exact pixel preservation outside the masks.
We use Qwen3.8-Flash-Next~\cite{qwen3.8flashnext} to identify edit bounding boxes, expand them by 20\%, and measure PSNR, SSIM, and LPIPS against the source image outside the union of these boxes from turns 1 through $t$.
We report median PSNR and mean SSIM and LPIPS across trajectories.
Infinite median PSNR indicates exact pixel preservation in at least half of the trajectories, while mean SSIM and LPIPS reflect variations across all trajectories. 

\subsection{Details of Fig.~\ref{fig:teaser}}
\input{fig_latex/teaser_suppl_penguin}
\Cref{fig:teaser_suppl_penguin} shows the complete 40-turn editing sequence from Fig.~\ref{fig:teaser}.

\subsection{Details of Fig.~\ref{fig:qualitative_20turn}}
\input{fig_latex/qual_flux2_edival20_suppl}

\Cref{fig:flux2_qual_all20} shows the complete 20-turn editing sequence from Fig.~\ref{fig:qualitative_20turn}.

%% file: fig_latex/teaser_suppl_penguin.tex
\begin{figure}[t]
    \centering
    \includegraphics[width=\columnwidth]{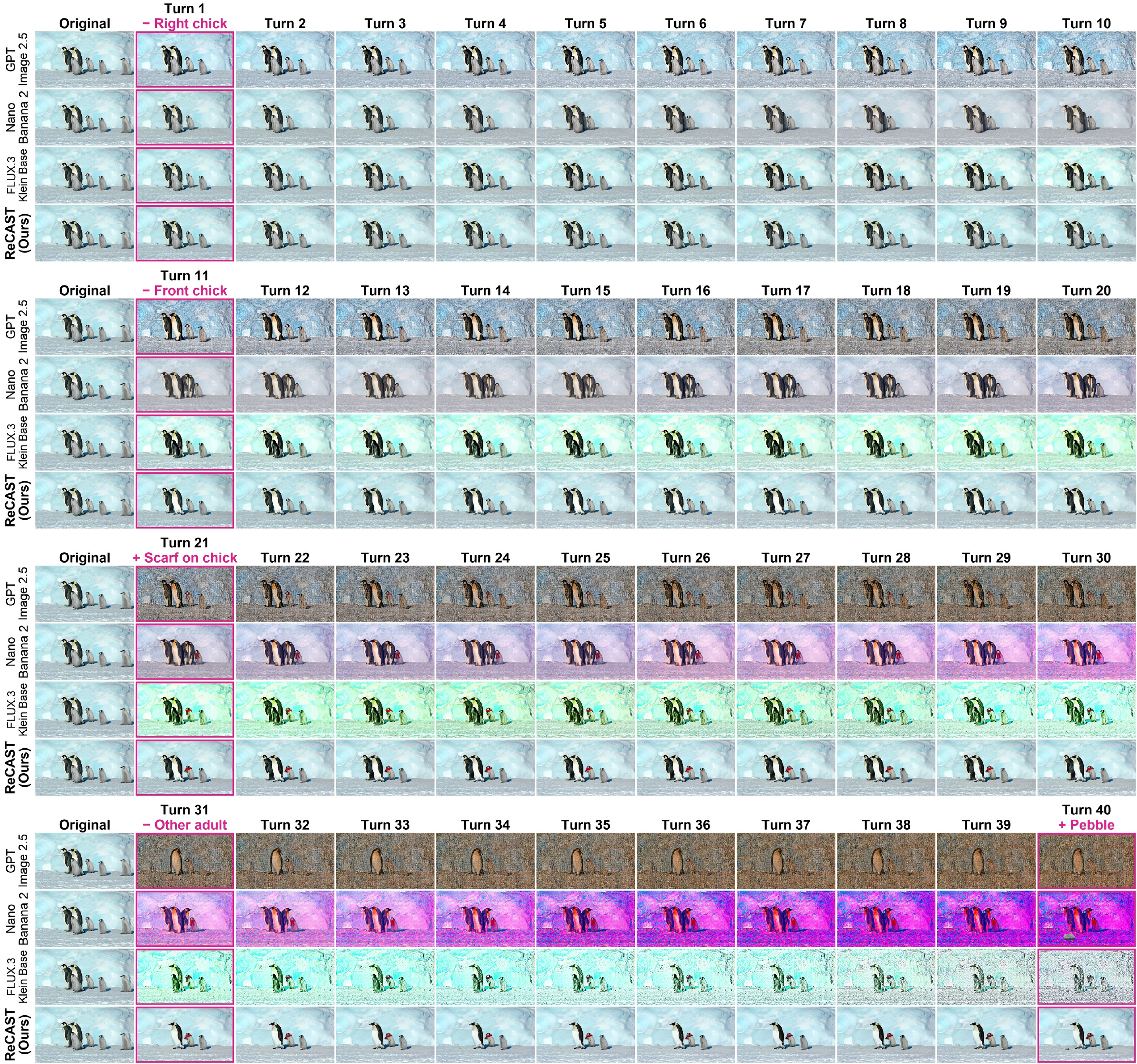}
    \caption{\small \textbf{Complete 40-turn editing sequence of Fig.~\ref{fig:teaser}.} All 40 turns of GPT Image 2.5~\cite{openai2026gptimage25}, Nano Banana 2~\cite{google2026nanobanana2}, FLUX.3 Klein Base~\cite{bfl2026flux3klein}, and \ourmethod\ (Ours). Editing instructions are applied at T1 (``Remove the penguin chick on the far right.''), T11 (``Remove the penguin chick in the front.''), T21 (``Put a tiny red scarf on the chick next to the adults.''), T31 (``Remove the other adult penguin.''), and T40 (``Add a small grey pebble on the snow in front of the adult penguin on the left.''), while all other turns request no changes (``Keep the image unchanged''). While existing models accumulate severe color drift and structural distortions, \ourmethod{} preserves visual consistency and fine-grained details throughout the sequence. \textcolor{magenta}{Pink boxes} indicate turns with editing instructions.}
    \label{fig:teaser_suppl_penguin}
\end{figure}

%% file: fig_latex/qual_flux2_edival20_suppl.tex
\begin{figure*}[p]
  \centering
  \includegraphics[width=\linewidth,height=0.84\textheight,keepaspectratio]{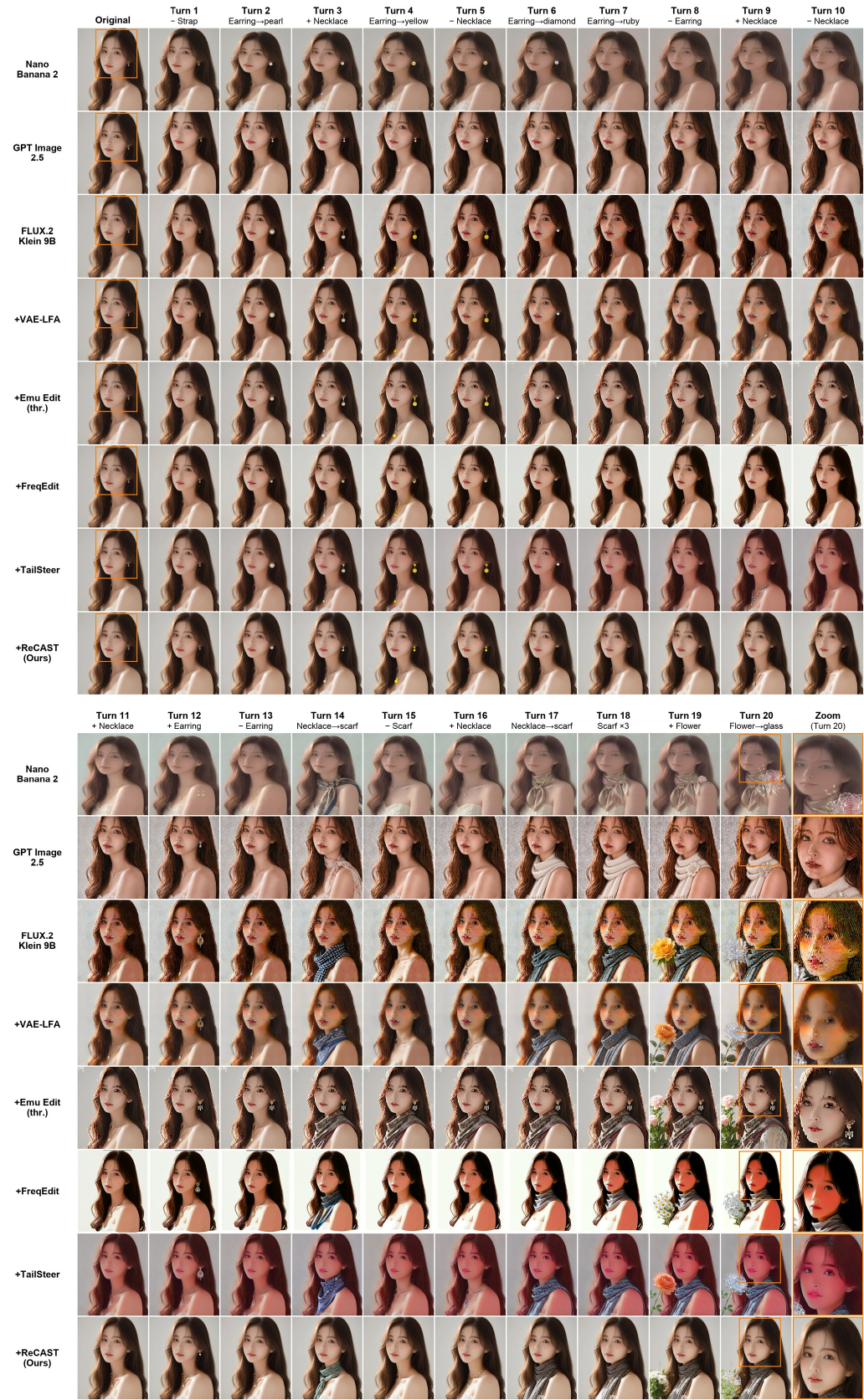}\vspace{-0.1in}
  \caption{\footnotesize \textbf{Complete 20-turn editing sequence of Fig.~\ref{fig:qualitative_20turn}.} Qualitative comparison of Nano Banana 2, GPT Image 2.5, FLUX.2 Klein 9B, and existing multi-turn editing methods over all 20 turns. Editing instructions are T1 (``Remove white strap.''), T2 (``Change the material of silver earring to pearl.''), T3 (``Add necklace on the below of pearl silver earring.''), T4 (``Change the color of pearl silver earring to yellow.''), T5 (``Remove necklace.''), T6 (``Replace yellow pearl silver earring with diamond stud earring.''), T7 (``Change the material of diamond stud earring to ruby.''), T8 (``Remove ruby diamond stud earring.''), T9 (``Add necklace.''), T10 (``Remove necklace.''), T11 (``Add necklace.''), T12 (``Add earring on the right of necklace.''), T13 (``Remove earring.''), T14 (``Replace necklace with scarf.''), T15 (``Remove scarf.''), T16 (``Add necklace.''), T17 (``Replace necklace with scarf.''), T18 (``Change the count of scarf to 3.''), T19 (``Add flower on the left of scarf.''), and T20 (``Change the material of flower to glass.''). While existing models accumulate texture artifacts and color shifts, \ourmethod{} better preserves the face, skin tone, and background across successive edits. The last column of the bottom half enlarges the \textcolor{orange}{orange box} at turn 20.}
  \label{fig:flux2_qual_all20}
\end{figure*}

%% file: main.bib
@String(IJCV = {Int. J. Comput. Vis.})

@String(CVPR= {IEEE Conf. Comput. Vis. Pattern Recog.})

@String(ICCV= {Int. Conf. Comput. Vis.})

@String(ECCV= {Eur. Conf. Comput. Vis.})

@String(NIPS= {Adv. Neural Inform. Process. Syst.})

@String(TIP  = {IEEE Trans. Image Process.})

@String(ICLR = {Int. Conf. Learn. Represent.})

@String(AAAI = {AAAI})

@String(IJCV  = {IJCV})

@String(CVPR  = {CVPR})

@String(ICCV  = {ICCV})

@String(ECCV  = {ECCV})

@String(NIPS  = {NeurIPS})

@String(TIP   = {IEEE TIP})

@String(ICLR  = {ICLR})

@String(ICML= {ICML})

@inproceedings{brooks2023instructpix2pix,
  title={{InstructPix2Pix}: Learning to follow image editing instructions},
  author={Brooks, Tim and Holynski, Aleksander and Efros, Alexei A},
  booktitle=CVPR,
  year={2023},
}

@inproceedings{yu2025anyedit,
  title={{AnyEdit}: Mastering unified high-quality image editing for any idea},
  author={Yu, Qifan and Chow, Wei and Yue, Zhongqi and Pan, Kaihang and Wu, Yang and Wan, Xiaoyang and Li, Juncheng and Tang, Siliang and Zhang, Hanwang and Zhuang, Yueting},
  booktitle=CVPR,
  year={2025},
}

@article{labs2025fluxkontext,
  title={{FLUX.1 Kontext}: Flow matching for in-context image generation and editing in latent space},
  author={{Black Forest Labs} and Batifol, Stephen and Blattmann, Andreas and Boesel, Frederic and Consul, Saksham and Diagne, Cyril and Dockhorn, Tim and English, Jack and English, Zion and Esser, Patrick and others},
  journal={arXiv preprint arXiv:2506.15742},
  year={2025}
}

@inproceedings{liao2026freqedit,
  title={{FreqEdit}: Preserving high-frequency features for robust multi-turn image editing},
  author={Liao, Yucheng and Liang, Jiajun and Cui, Kaiqian and Zhao, Baoquan and Xie, Haoran and Liu, Wei and Li, Qing and Mao, Xudong},
  booktitle=CVPR,
  year={2026}
}

@article{tang2026banana100,
  title={{Banana100}: Breaking {NR-IQA} Metrics by 100 Iterative Image Replications with {Nano Banana Pro}},
  author={Tang, Kenan and Arunshankar, Praveen and Hua, Andong and Yang, Anthony and Qin, Yao},
  journal={arXiv preprint arXiv:2604.03400},
  year={2026}
}

@inproceedings{huang2025selfforcing,
  title={{Self Forcing}: Bridging the train-test gap in autoregressive video diffusion},
  author={Huang, Xun and Li, Zhengqi and He, Guande and Zhou, Mingyuan and Shechtman, Eli},
  booktitle=NIPS,
  year={2025}
}

@article{zhao2026mtopsd,
  title={On-Policy Self-Distillation for Multi-Turn Image Editing},
  author={Zhao, Liangbing and Zhuo, Le and Elhoseiny, Mohamed},
  journal={arXiv preprint arXiv:2609.35611},
  year={2026}
}

@article{dorfman2026acedit,
  title={{ACEdit}: Stable Multi-Turn Image Editing via Asymmetric Conditioning},
  author={Dorfman, Sara and Goren, Nir and Barak, Gal and Cohen-Or, Daniel and Patashnik, Or},
  journal={arXiv preprint arXiv:2610.22328},
  year={2026}
}

@article{chen2026mtforcing,
  title={{MT Forcing}: Towards Stable and Consistent Multi-Turn Image Editing with Autoregressive Diffusion},
  author={Chen, Houyuan and Wang, Fanzhou and Fan, Xiangyu and Qiu, Zesong and Wei, Yukun and Yang, Songlin and Yang, Zhitao and Zhang, Lvmin and Yang, Pei and Zhao, Hao and others},
  journal={arXiv preprint arXiv:2610.25404},
  year={2026}
}

@inproceedings{zhang2023magicbrush,
  title={{MagicBrush}: A manually annotated dataset for instruction-guided image editing},
  author={Zhang, Kai and Mo, Lingbo and Chen, Wenhu and Sun, Huan and Su, Yu},
  booktitle=NIPS,
  year={2023}
}

@article{ge2024seeddataedit,
  title={{SEED-Data-Edit} technical report: A hybrid dataset for instructional image editing},
  author={Ge, Yuying and Zhao, Sijie and Li, Chen and Ge, Yixiao and Shan, Ying},
  journal={arXiv preprint arXiv:2405.04007},
  year={2024}
}

@inproceedings{qian2025picobanana,
  title={{Pico-Banana-400K}: A large-scale dataset for text-guided image editing},
  author={Qian, Yusu and Bocek-Rivele, Eli and Song, Liangchen and Tong, Jialing and Yang, Yinfei and Lu, Jiasen and Hu, Wenze and Gan, Zhe},
  booktitle=CVPR,
  year={2026}
}

@article{chen2026mtedit,
  title={{MTEdit}: Packed Trajectories Beat Rollouts for Multi-Turn Image Editing},
  author={Houyuan Chen and Fanzhou Wang and Xiangyu Fan and Songlin Yang and Zhitao Yang and Lvmin Zhang and Pei Yang and Hao Zhao and Dahua Lin and Lei Yang and Anyi Rao},
  journal={arXiv preprint arXiv:2610.23751},
  year={2026}
}

@inproceedings{lipman2023flowmatching,
  title={Flow matching for generative modeling},
  author={Lipman, Yaron and Chen, Ricky TQ and Ben-Hamu, Heli and Nickel, Maximilian and Le, Matt},
  booktitle=ICLR,
  year={2023}
}

@inproceedings{zhou2025multiturnconsistent,
  title={Multi-turn consistent image editing},
  author={Zhou, Zijun and Deng, Yingying and He, Xiangyu and Dong, Weiming and Tang, Fan},
  booktitle=ICCV,
  year={2025},
}

@inproceedings{ye2025imgedit,
  title={{ImgEdit}: A unified image editing dataset and benchmark},
  author={Yang Ye and Xianyi He and Zongjian Li and Bin Lin and Shenghai Yuan and Zhiyuan Yan and Bohan Hou and Li Yuan},
  booktitle=NIPS,
  year={2025}
}

@inproceedings{qu2026vincie,
  title={{VINCIE}: Unlocking in-context image editing from video},
  author={Qu, Leigang and Cheng, Feng and Yang, Ziyan and Zhao, Qi and Lin, Shanchuan and Shi, Yichun and Li, Yicong and Wang, Wenjie and Chua, Tat-Seng and Jiang, Lu},
  booktitle=ICLR,
  year={2026}
}

@article{wang2026vaelfa,
  title={Why Do {DiT} Editors Drift? {P}lug-and-Play Low Frequency Alignment in {VAE} Latent Space},
  author={Wang, Xiaoce and Zhou, Sifan and Wang, Kaifei and Xu, Leli and Qiu, Xuerui and He, Tao and Li, Ming},
  journal={arXiv preprint arXiv:2605.08250},
  year={2026}
}

@article{shen2026imagagent,
  title={{IMAGAgent}: Orchestrating Multi-Turn Image Editing via Constraint-Aware Planning and Reflection},
        author={Fei Shen and Chengyu Xie and Lihong Wang and Zhanyi Zhang and Xin Jiang and Xiaoyu Du and Jinhui Tang and Tat-Seng Chua},
  journal={arXiv preprint arXiv:2603.29602},
  year={2026}
}

@article{ye2026agentbanana,
  title={{Agent Banana}: High-fidelity image editing with agentic thinking and tooling},
  author={Ye, Ruijie and Zhang, Jiayi and Liu, Zhuoxin and Zhu, Zihao and Yang, Siyuan and Li, Li and Fu, Tianfu and Dernoncourt, Franck and Zhao, Yue and Zhu, Jiacheng and others},
  journal={arXiv preprint arXiv:2602.09084},
  year={2026}
}

@article{xu2026anchoredit,
  title={{AnchorEdit}: Maintaining Temporal Consistency in Multi-turn Image Editing via Causal Memory},
  author={Xu, Hang and Ma, Xiaoxiao and Zhang, Guohui and Hu, Yu and Fu, Siming and Huang, Jie and Song, Lin and Huang, Haoyang and Duan, Nan and Zhao, Feng},
  journal={arXiv preprint arXiv:2606.11751},
  year={2026}
}

@article{huang2026mteditflow,
  title={{MT-EditFlow}: Reinforcement Learning for Multi-Turn Image Editing with Flow Matching},
  author={Huang, Jiahui and Zhang, Yasi and Chen, Tianyu and Wang, Shu and Xie, Jianwen and Leong, Oscar and Zhou, Mingyuan and Wang, Nanzhu and Wu, Ying Nian},
  journal={arXiv preprint arXiv:2606.01985},
  year={2026}
}

@article{ye2026editr2,
  title={{Edit-R2}: Context-Aware Reinforcement Learning for Multi-Turn Image Editing},
  author={Ye, Yuxiao and He, Haoran and Kong, Fangyuan and Wang, Xintao and Wan, Pengfei and Gai, Kun and Pan, Ling},
  journal={arXiv preprint arXiv:2606.05950},
  year={2026}
}

@inproceedings{liu2025rollingforcing,
  title={{Rolling Forcing}: Autoregressive long video diffusion in real time},
  author={Liu, Kunhao and Hu, Wenbo and Xu, Jiale and Shan, Ying and Lu, Shijian},
  booktitle=ICLR,
  year={2026}
}

@inproceedings{guo2025resamplingforcing,
  title={End-to-end training for autoregressive video diffusion via self-resampling},
  author={Guo, Yuwei and Yang, Ceyuan and He, Hao and Zhao, Yang and Wei, Meng and Yang, Zhenheng and Huang, Weilin and Lin, Dahua},
  booktitle=ECCV,
  year={2026},
}

@misc{krasin2017openimages,
  title={{OpenImages}: A public dataset for large-scale multi-label and multi-class image classification.},
  author={Krasin, Ivan and Duerig, Tom and Alldrin, Neil and Ferrari, Vittorio and Abu-El-Haija, Sami and Kuznetsova, Alina and Rom, Hassan and Uijlings, Jasper and Popov, Stefan and Kamali, Shahab and Malloci, Matteo and Pont-Tuset, Jordi and Veit, Andreas and Belongie, Serge and Gomes, Victor and Gupta, Abhinav and Sun, Chen and Chechik, Gal and Cai, David and Feng, Zheyun and Narayanan, Dhyanesh and Murphy, Kevin},
  howpublished={\url{https://storage.googleapis.com/openimages/web/index.html}},
  year={2017}
}

@misc{qwen3.8flashnext,
  title={{Qwen3.8-Flash-Next}: A New Architecture, Towards Ultimate Cost-Efficiency},
  author={{Qwen Team}},
  month = aug,
  year = {2026},
  howpublished = {\url{https://qwen.ai/blog?id=qwen3.8-flash-next}}
}

@inproceedings{carion2025sam3segmentconcepts,
  title={{SAM 3}: Segment anything with concepts},
  author={Carion, Nicolas and Gustafson, Laura and Hu, Yuan-Ting and Debnath, Shoubhik and Hu, Ronghang and Suris Coll-Vinent, Didac and Ryali, Chaitanya and Alwala, Kalyan Vasudev and Khedr, Haitham and Huang, Andrew and others},
  booktitle=ICLR,
  year={2026}
}

@inproceedings{wu2025editreward,
  title={{EditReward}: A human-aligned reward model for instruction-guided image editing},
  author={Wu, Keming and Jiang, Sicong and Ku, Max and Nie, Ping and Liu, Minghao and Chen, Wenhu},
  booktitle=ICLR,
  year={2026}
}

@inproceedings{teed2020raft,
  title={{RAFT}: Recurrent all-pairs field transforms for optical flow},
  author={Teed, Zachary and Deng, Jia},
  booktitle=ECCV,
  year={2020},
}

@article{lowe2004distinctive,
  title={Distinctive image features from scale-invariant keypoints},
  author={Lowe, David G},
  journal=IJCV,
  year={2004},
}

@misc{wikimediaCommons,
  author = {{Wikimedia Foundation}},
  title = {{Wikimedia Commons}},
  howpublished = {\url{https://commons.wikimedia.org/}},
  note = {Accessed: Nov. 14, 2026}
}

@misc{nappy,
  author = {{Nappy}},
  title = {{Nappy}: Beautifully Diverse Stock Photos},
  howpublished = {\url{https://nappy.co/}},
  note = {Accessed: Nov. 14, 2026}
}

@misc{inaturalist,
  author = {{iNaturalist}},
  title = {{iNaturalist}},
  howpublished = {\url{https://www.inaturalist.org/}},
  note = {Accessed: Nov. 14, 2026}
}

@misc{shopifyBurst,
  author = {{Shopify}},
  title = {{Burst by Shopify}: Free Stock Photos},
  howpublished = {\url{https://www.shopify.com/stock-photos/}},
  note = {Accessed: Nov. 14, 2026}
}

@misc{articOpenAccess,
  author = {{Art Institute of Chicago}},
  title = {{Art Institute of Chicago API Documentation}},
  howpublished = {\url{https://api.artic.edu/docs/}},
  note = {Accessed: Nov. 14, 2026}
}

@misc{smithsonianOpenAccess,
  author = {{Smithsonian Institution}},
  title = {{Smithsonian Open Access}},
  howpublished = {\url{https://www.si.edu/openaccess}},
  note = {Accessed: Nov. 14, 2026}
}

@misc{metOpenAccess,
  author = {{The Metropolitan Museum of Art}},
  title = {{Open Access at The Met}},
  howpublished = {\url{https://www.metmuseum.org/hubs/open-access}},
  note = {Accessed: Nov. 14, 2026}
}

@misc{google2025nanobanana,
  author       = {{Google}},
  title        = {Introducing {Gemini 2.5 Flash Image}, Our State-of-the-Art Image Model},
  year         = {2025},
  month        = aug,
  howpublished = {Google Developers Blog, \url{https://developers.googleblog.com/introducing-gemini-2-5-flash-image/}}
}

@inproceedings{rombach2022highresolution,
  title={High-resolution image synthesis with latent diffusion models},
  author={Rombach, Robin and Blattmann, Andreas and Lorenz, Dominik and Esser, Patrick and Ommer, Bj{\"o}rn},
  booktitle=CVPR,
  year={2022},
}

@misc{bfl2026flux3klein,
  author       = {{Black Forest Labs}},
  title        = {{FLUX 3 Image Klein}},
  year         = {2026},
  month        = oct,
  howpublished = {Black Forest Labs Blog, \url{https://bfl.ai/blog/flux-3-image-klein}}
}

@misc{bfl2025flux2,
  author       = {{Black Forest Labs}},
  title        = {{FLUX.2}: Next Generation Image Generation and Editing},
  year         = {2025},
  howpublished = {Black Forest Labs, \url{https://bfl.ai/models/flux-2}}
}

@misc{qwen2025imageedit2511,
  author       = {{Qwen Team}},
  title        = {{Qwen-Image-Edit-2511}: Improve Consistency},
  year         = {2025},
  month        = dec,
  howpublished = {Qwen Blog, \url{https://qwen.ai/blog?id=qwen-image-edit-2511}}
}

@article{qwen2025imageedit,
  title={{Qwen-Image} technical report},
  author={Wu, Chenfei and Li, Jiahao and Zhou, Jingren and Lin, Junyang and Gao, Kaiyuan and Yan, Kun and Yin, Sheng-ming and Bai, Shuai and Xu, Xiao and Chen, Yilei and others},
  journal={arXiv preprint arXiv:2508.02324},
  year={2025}
}

@article{liu2025step1xedit,
  title={{Step1X-Edit}: A practical framework for general image editing},
  author={Liu, Shiyu and Han, Yucheng and Xing, Peng and Yin, Fukun and Wang, Rui and Cheng, Wei and Liao, Jiaqi and Wang, Yingming and Fu, Honghao and Han, Chunrui and others},
  journal={arXiv preprint arXiv:2504.17761},
  year={2025}
}

@inproceedings{xiao2024omnigen,
  title={{OmniGen}: Unified image generation},
  author={Xiao, Shitao and Wang, Yueze and Zhou, Junjie and Yuan, Huaying and Xing, Xingrun and Yan, Ruiran and Li, Chaofan and Wang, Shuting and Huang, Tiejun and Liu, Zheng},
  booktitle=CVPR,
  year={2025},
}

@misc{openai2025gptimage,
  author       = {{OpenAI}},
  title        = {Introducing Our Latest Image Generation Model in the {API}},
  year         = {2025},
  month        = apr,
  howpublished = {OpenAI, \url{https://openai.com/index/image-generation-api/}}
}

@misc{openai2025gptimage15,
  author       = {{OpenAI}},
  title={The New {ChatGPT Images} Is Here},
  year         = {2025},
  month        = dec,
  howpublished = {OpenAI, \url{https://openai.com/index/new-chatgpt-images-is-here/}}
}

@misc{google2026nanobanana2,
  author       = {{Google}},
  title        = {{Nano Banana 2}: Combining Pro Capabilities with Lightning-Fast Speed},
  year         = {2026},
  month        = feb,
  howpublished = {\url{https://blog.google/innovation-and-ai/technology/ai/nano-banana-2/}}
}

@inproceedings{chen2025edival,
  title={{EdiVal-Agent}: An object-centric framework for automated, fine-grained evaluation of multi-turn editing},
  author={Chen, Tianyu and Zhang, Yasi and Zhang, Zhi and Yu, Peiyu and Wang, Shu and Wang, Zhendong and Lin, Kevin and Wang, Xiaofei and Yang, Zhengyuan and Li, Linjie and others},
  booktitle=ICLR,
  year={2026}
}

@article{meyer2024publicdomain12mhighly,
  title={{Public Domain 12M}: A highly aesthetic image-text dataset with novel governance mechanisms},
  author={Meyer, Jordan and Padgett, Nick and Miller, Cullen and Exline, Laura},
  journal={arXiv preprint arXiv:2410.23144},
  year={2024}
}

@article{fischler1981random,
  title={Random sample consensus: a paradigm for model fitting with applications to image analysis and automated cartography},
  author={Fischler, Martin A and Bolles, Robert C},
  journal={Communications of the ACM},
  year={1981},
}

@inproceedings{zhang2018unreasonable,
  title={The unreasonable effectiveness of deep features as a perceptual metric},
  author={Zhang, Richard and Isola, Phillip and Efros, Alexei A and Shechtman, Eli and Wang, Oliver},
  booktitle=CVPR,
  year={2018},
}

@article{chen2025seedream4,
  author={{Team Seedream} and Chen, Yunpeng and Gao, Yu and others},
  title={{Seedream} 4.0: Toward Next-generation Multimodal Image Generation},
  year={2025},
  journal={arXiv preprint arXiv:2509.20427}
}

@misc{google2025gemini2flashimage,
  author={{Google}},
  title={Create and Edit Images with {Gemini} 2.0 in Preview},
  year={2025},
  howpublished = {\url{https://developers.googleblog.com/en/generate-images-gemini-2-0-flash-preview/}}
}

@misc{openai2026gptimage25,
  author = {{OpenAI}},
  title = {Introducing {ChatGPT Images 2.5}},
  year = {2026},
  howpublished = {\url{https://openai.com/index/introducing-chatgpt-images-2-5/}}
}

@misc{qwen2026qwenimage21,
  author={{Qwen Team}},
  title={{Qwen-Image-2.1}},
  year={2026},
  howpublished = {\url{https://huggingface.co/Qwen/Qwen-Image-2.1}},
  note={Model card}
}

@inproceedings{zhao2024ultraedit,
  title={{UltraEdit}: Instruction-based fine-grained image editing at scale},
  author={Zhao, Haozhe and Ma, Xiaojian and Chen, Liang and Si, Shuzheng and Wu, Rujie and An, Kaikai and Yu, Peiyu and Zhang, Minjia and Li, Qing and Chang, Baobao},
  booktitle=NIPS,
  year={2024}
}

@inproceedings{wu2025visualquality,
  title={{VisualQuality-R1}: Reasoning-induced image quality assessment via reinforcement learning to rank},
  author={Wu, Tianhe and Zou, Jian and Liang, Jie and Zhang, Lei and Ma, Kede},
  booktitle=NIPS,
  year={2025}
}

@inproceedings{zhao2026reasoning,
  title={Reasoning as representation: Rethinking visual reinforcement learning in image quality assessment},
  author={Shijie Zhao and Xuanyu Zhang and Weiqi Li and Junlin Li and Li Zhang and Tianfan Xue and Jian Zhang}, 
  booktitle=ICLR,
  year={2026}
}

@inproceedings{sheynin2024emuedit,
  title={{Emu Edit}: Precise image editing via recognition and generation tasks},
  author={Sheynin, Shelly and Polyak, Adam and Singer, Uriel and Kirstain, Yuval and Zohar, Amit and Ashual, Oron and Parikh, Devi and Taigman, Yaniv},
  booktitle=CVPR,
  year={2024},
}

@article{wang2026cleanforcing,
  title={{Clean Forcing}: Drift-Resistant Autoregressive Video Diffusion with a Frozen Base},
  author={Wang, Wenqing and Shin, Joonghyuk and Tremblay, Jonathan and Song, Chan Hee and Fu, Yun},
  journal={arXiv preprint arXiv:2610.25634},
  year={2026}
}

@misc{adobe2026firefly5,
  author = {{Adobe}},
  title = {{Adobe Firefly} Delivers Groundbreaking {AI} Audio, Video and Imaging Innovations and New Models in All-In-One Creative {AI} Studio},
  year = {2025},
  month = oct,
  howpublished = {\url{https://news.adobe.com/news/2025/10/adobe-max-2025-firefly}}
}

@inproceedings{hu2022lora,
  title={{LoRA}: Low-rank adaptation of large language models},
  author={Hu, Edward J and Shen, Yelong and Wallis, Phillip and Allen-Zhu, Zeyuan and Li, Yuanzhi and Wang, Shean and Wang, Lu and Chen, Weizhu},
  booktitle=ICLR,
  year={2022}
}

@inproceedings{loshchilov2019decoupled,
  title={Decoupled weight decay regularization},
  author={Loshchilov, Ilya and Hutter, Frank},
  booktitle=ICLR,
  year={2019}
}

@article{li2026triangularresampling,
  title={Triangular Resampling for Long-Horizon Motion Generation},
  author={Li, Kunhang and Cai, Yiyi and Zhang, Xiangyue and Tu, Fangyuan and Wu, Yuhan and Wang, Zhixiang and Zhang, Kaipeng and Liu, Haiyang},
  journal={arXiv preprint arXiv:2609.34697},
  year={2026}
}

@inproceedings{esser2024scaling,
  title={Scaling rectified flow transformers for high-resolution image synthesis},
  author={Esser, Patrick and Kulal, Sumith and Blattmann, Andreas and Entezari, Rahim and M{\"u}ller, Jonas and Saini, Harry and Levi, Yam and Lorenz, Dominik and Sauer, Axel and Boesel, Frederic and others},
  booktitle=ICML,
  year={2024}
}

@article{li2026tailsteer,
  title={{TailSteer}: Trajectory-Tail Steering for Drift-Resistant Multi-turn Image Editing},
  author={Li, Ruikang and Chen, Zixuan and Wu, Jiarui and Yao, Mingde and Zhang, Yiyuan and Wang, Yujin and Deng, Hanming and Lu, Lewei and Xue, Tianfan},
  journal={arXiv preprint arXiv:2611.06741},
  year={2026}
}

@misc{anthropic2026opus55,
  author = {{Anthropic}},
  title = {{Claude Opus 5.5}},
  year = {2026},
  month = sep,
  howpublished = {\url{https://www.anthropic.com/claude-opus-5-5}}
}

@misc{anthropic2026sonnet55,
  author = {{Anthropic}},
  title = {{Claude Sonnet 5.5}},
  year = {2026},
  month = sep,
  howpublished = {\url{https://www.anthropic.com/claude-sonnet-5-5}}
}

@inproceedings{yu2026cacheedit,
  title={{CacheEdit}: Efficient Multi-round Image Editing via Adaptive Token-wise Reuse},
  author={Jinxin Yu and Xueqing Chen and Yudong Pan and Lian Liu and Shengwen Liang and Huawei Li and Xiaowei Li and Ying Wang},
  booktitle=ICML,
  year = {2026},
}

@inproceedings{zeng2026mira,
  title={{MIRA}: Multimodal iterative reasoning agent for image editing},
  author={Zeng, Ziyun and Hua, Hang and Luo, Jiebo},
  booktitle={CVPR Findings},
  year={2026}
}

@inproceedings{ma2026talk2image,
  title={{Talk2Image}: A multi-agent system for multi-turn image generation and editing},
  author={Ma, Shichao and Guo, Yunhe and Su, Jiahao and Huang, Qihe and Zhou, Zhengyang and Wang, Yang},
  booktitle=AAAI,
  year={2026}
}

@inproceedings{gupta2026costa,
  title={{CoSTA*}: Cost-Sensitive Toolpath Agent for Multi-turn Image Editing},
  author={Gupta, Advait and Velaga, NandaKiran and Nguyen, Dang and Zhou, Tianyi},
  booktitle={EMNLP Findings},
  year={2026}
}

@article{bai2025qwen25vl,
      title={{Qwen2.5-VL} Technical Report}, 
      author={Shuai Bai and Keqin Chen and Xuejing Liu and Jialin Wang and Wenbin Ge and Sibo Song and Kai Dang and Peng Wang and Shijie Wang and Jun Tang and Humen Zhong and Yuanzhi Zhu and Mingkun Yang and Zhaohai Li and Jianqiang Wan and Pengfei Wang and Wei Ding and Zheren Fu and Yiheng Xu and Jiabo Ye and Xi Zhang and Tianbao Xie and Zesen Cheng and Hang Zhang and Zhibo Yang and Haiyang Xu and Junyang Lin},
      year={2025},
      journal={arXiv preprint arXiv:2502.13923},
}

@article{wang2004image,
  title={Image quality assessment: From error visibility to structural similarity},
  author={Zhou Wang and Bovik, A.C. and Sheikh, H.R. and Simoncelli, E.P.},
  journal=TIP,
  year={2004}
}
